\documentclass[10pt]{article} % For LaTeX2e
\usepackage[preprint]{tmlr}
\usepackage{comment}

\usepackage{hyperref}
\usepackage{url}
\usepackage{setspace}
\usepackage{amsmath}
\usepackage{amssymb} 
\usepackage{amsthm}
\usepackage{amsfonts, mathtools}
\usepackage{algorithm,algpseudocode}
\usepackage{bm}
\usepackage{bbm}
\usepackage{comment}
\usepackage{graphicx}
\usepackage{multirow, booktabs}
\usepackage{caption}
\usepackage{subcaption}
\usepackage{hyperref}
\hypersetup{colorlinks=true, allcolors=blue}
\usepackage{enumerate}
\usepackage{url}
\usepackage{framed}
\usepackage{multirow}
\usepackage{textgreek}
\usepackage{adjustbox}
\usepackage{tcolorbox}     % for the colored/text box
\usepackage{caption}       % for captions
\usepackage{longtable}
\usepackage{array}
\usepackage{mathrsfs}
\usepackage{accents}
\usepackage{tikz}
\usetikzlibrary{arrows.meta,positioning}

\usepackage{xcolor}
\definecolor{green}{rgb}{0.0, 0.5, 0.0}

\theoremstyle{plain}
\newtheorem{theorem}{Theorem}[section]
\newtheorem{proposition}[theorem]{Proposition}
\newtheorem{lemma}[theorem]{Lemma}
\newtheorem{corollary}[theorem]{Corollary}
\newtheorem{definition}[theorem]{Definition}
\newtheorem{assumption}[theorem]{Assumption}
\newtheorem{example}[theorem]{Example}
\newtheorem{setting}{Setting}
\newtheorem{remark}[theorem]{Remark}

\definecolor{rose}{rgb}{1.0, 0.33, 0.64}

\definecolor{violet}{rgb}{0.56, 0.0, 1.0}

\DeclareMathOperator*{\argmin}{arg\,min}

\newcommand{\bbC}{\mathbb{C}}
\newcommand{\bv}{ \mathbf{v}}

\newcommand{\bmu}{ \boldsymbol{\mu}}

\newcommand{\cS}{ \mathcal{S}}
\newcommand{\cC}{ \mathcal{C}}

\newcommand{\cA}{ \mathcal{A}}
\newcommand{\cH}{ \mathcal{H}}
\newcommand{\cT}{ \mathcal{T}}
\newcommand{\cP}{ \mathcal{P}}
\newcommand{\cR}{ \mathcal{R}}

\newcommand{\hcP}{ \widehat{\mathcal{P}}}

\newcommand{\rmax}{R_{\mathrm{max}}}
\newcommand{\E}{\mathbb{E}}
\newcommand{\rbound}{\widetilde{R}}
\newcommand{\cX}{ \mathcal{X}}

\newcommand{\cL}{ \mathcal{L}}
\newcommand{\cJ}{ \mathcal{J}}
\newcommand{\cI}{ \mathcal{I}}
\newcommand{\hcJ}{\widehat{\mathcal{J}}}
\newcommand{\td}{\mathrm{d}}
\newcommand{\iu}{\mathrm{i}}
\newcommand{\herm}{\mathsf{H}}
\newcommand{\btheta}{\boldsymbol{\theta}}
\newcommand{\tbtheta}{\widetilde{\boldsymbol{\theta}}}
\newcommand{\tL}{\widetilde{L}}
\newcommand{\bvarphi}{\boldsymbol{\varphi}}
\newcommand{\blambda}{\boldsymbol{\lambda}}

\newcommand{\triplenorm}[1]{\left|\!\left|\!\left| #1 \right|\!\right|\!\right|}
\newcommand{\Ltriplenorm}[1]{\left|\!\left|\!\left| #1 \right|\!\right|\!\right|_{\Lambda, \boldsymbol{\lambda}}}

\newcommand{\bbR}{\mathbb{R}}
\newcommand{\bbZ}{\mathbb{Z}}

\newcommand{\tTheta}{\widetilde{\Theta}}
\newcommand{\hTheta}{\widehat{\Theta}}
\newcommand{\hLambda}{\widehat{\Lambda}}
\newcommand{\longsim}{\mathrel{\scalebox{1.5}[1]{$\sim$}}}

\title{Spectral Distributional Reinforcement Learning: \\
A Statistical Analysis}

\author{\name Zhongze Cai\thanks{Equal contribution.}%\email kyunghyun.cho@nyu.edu 
\\
\addr Imperial College Business School, Imperial College London
\AND
\name Ziyi Wei\footnotemark[1] %\email raia@google.com 
\\
\addr Grado Department of Industrial and Systems Engineering, Virginia Tech
\AND
\name Huaiyang Zhong %\email hugolarochelle@google.com
\\
\addr Grado Department of Industrial and Systems Engineering, Virginia Tech}

\def\month{MM}  % Insert correct month for camera-ready version
\def\year{YYYY} % Insert correct year for camera-ready version
\def\openreview{\url{https://openreview.net/forum?id=XXXX}} % Insert correct link to OpenReview for camera-ready version

\begin{document}

\maketitle

\begin{abstract}
Spectral distributional reinforcement learning represents the
distribution of discounted cumulative rewards (i.e., returns)
at each state through its characteristic function. This representation
simplifies the distributional Bellman equation. Despite its advantages,
the statistical properties of spectral distributional reinforcement
learning remain largely unexplored. This paper provides one of the first
comprehensive statistical analyses of spectral distributional
reinforcement learning. We establish the contraction properties of
the Bellman operator under a class of weighted distances between
characteristic functions. By representing return distributions
as finite mixtures of reference distributions, we study how the choice
of mixture components affects the approximation accuracy. For offline
estimation, we derive finite-sample bounds that account for the errors
due to distribution approximation, estimation of the underlying
Markov decision process, and the use of a finite set of frequencies
in place of integration over the entire frequency domain. For online
estimation, we analyze spectral temporal-difference learning and show
that the stochastic error decreases at a rate of $O(T^{-1/2})$ under
both independent and trajectory sampling. Numerical experiments
illustrate our theoretical findings and demonstrate the benefits
of learning return distributions in the spectral domain.
\end{abstract}

\section{Introduction}
Reinforcement learning (RL) aims to understand and optimize the long-term consequences of sequential decisions. These consequences are typically measured by the return (i.e., the discounted sum of rewards over time) from each state. While conventional RL primarily focuses on the expected return, \textit{distributional reinforcement learning} considers its full probability distribution. Two primary goals of distributional reinforcement learning are policy evaluation and policy optimization. Policy evaluation characterizes the return distribution at each state under a \textit{fixed} policy in a Markov decision process (MDP), whereas policy optimization learns a policy that \textit{optimizes} the return distribution under certain criteria. Like most recent theoretical works \citep{zhang2025estimation, peng2026finite}, our work focuses primarily on the statistical analysis of the policy evaluation aspect.

A practical difficulty in distributional RL is the repeated manipulation of compound probability distributions. By definition, the return is a discounted sum of random rewards over future time steps, so directly characterizing its distribution generally involves convolution between random rewards from multiple time steps, which is hard to compute. The same difficulty remains under the Bellman representation, where the return is decomposed into the immediate random reward plus the discounted random return from the next state, and the distributions of these two sources of randomness must again be compounded. Repeated Bellman updates quickly become cumbersome due to the convolution between probability densities. One of the most studied approaches, \textit{categorical distributional RL} \citep{bellemare2017distributional}, circumvents this difficulty by representing each return distribution on a finite set of atoms. This simplification reduces convolutional computations to discrete summations. However, the approach is limited by the restricted approximation family and the approximation error induced by discretization. Alternatively, \citet{Farahmand19} proposed representing return distributions through their characteristic functions. In the frequency domain, or equivalently the \textit{spectral domain}, the addition of independent random variables becomes pointwise multiplication, and the resulting distributional Bellman equation therefore takes a simple multiplicative form that avoids convolution. %In this work we term this technique \textit{spectral distribution reinforcement learning}.  

Despite its computational advantages, the statistical
properties of spectral distributional RL remain largely
unexplored. When the underlying transition and reward
mechanisms of the MDP are unknown, how accurately can return
distributions be estimated from a finite amount of data?
How does the estimation accuracy improve as more data
become available or as learning proceeds?
Moreover, practical implementations of spectral
distributional RL involve various approximation and design
choices. For example, characteristic functions are defined
over a continuum of frequencies, but practical
implementations often rely on a finite set of frequencies.
How do these choices affect estimation accuracy?
We aim to answer these fundamental questions in this work.

To the best of our knowledge, this work provides the first
comprehensive statistical analysis of spectral distributional
RL. We develop a rigorous framework for characterizing and
quantifying estimation accuracy in the spectral setting. Our theoretical analysis studies the behavior of the estimator
under random sampling and successive iterations. We also
examine how different choices of algorithmic components
affect its statistical properties. Specifically, building on the formal problem setup in
Section~\ref{sec:problem_setup}, we develop a general
estimation framework in
Section~\ref{sec:estimation_framework_n_contract}. The contraction properties of the Bellman operator under
spectral metrics are established in Section~\ref{sec:contraction_o_Operator}. Next, Section~\ref{sec:offline_estimation} studies the
offline setting, where the transition and reward mechanisms
of the MDP are estimated from a given dataset.
We derive finite-sample error bounds of the
estimator as the sample size increases.
Finally, Section~\ref{sec:online_via_TD} studies the online
setting, where estimates of return distributions are updated
sequentially through temporal-difference (TD) learning. We establish the convergence of the spectral TD estimator, derive finite-sample guarantees, then in Section~\ref{sec:guarantee_trajectory_sampling} we further extend the analysis to sampling from Markov chains. Together, these results provide a unified statistical understanding of spectral distributional RL. Some of these results can offer theoretical guidance for
the future development of practical distributional RL algorithms.

\subsection{Related Work}\label{sec:related_work}

\paragraph{Distributional RL.}
Early studies of return distributions in MDPs were largely motivated
by risk-sensitive decision making
\citep{chung1987discounted,morimura2010nonparametric,morimura2010parametric}.
The work of \citet{bellemare2017distributional} demonstrated the
empirical benefits of learning return distributions in deep RL
and renewed interest in distributional approaches.
Since then, distributional RL has been studied both for
risk-sensitive policy optimization
\citep{chen2024risksensitive,moghimi2025beyond}
and for improving the performance of conventional RL with
expected-return objectives
\citep{rowland2023benefits,wang2023benefits,wang2024more}.
We refer to \citet{bdr2023} for a comprehensive treatment of
distributional RL.

A central issue in distributional RL is how to represent and
approximate return distributions.
Two of the most widely studied approaches are categorical
distributional RL \citep{bellemare2017distributional,rowland2018analysis}
and quantile distributional RL \citep{dabney2018quantile}.
Both approximate return distributions by discrete distributions.
The former learns the probabilities on a fixed set of atoms,
while the latter learns the locations of equally weighted atoms.
Subsequent works have developed more flexible quantile-based
representations \citep{dabney2018implicit,yang2019fully}.
From a statistical perspective, \citet{rowland2019statistics}
studied which statistics of the return distribution can be
updated through the Bellman equation.
Recent developments along this line include methods based on
mean embeddings and moments
\citep{wenliang2024embeddings,cho2025bellman,bringas2026bellman}.
Other works consider continuous families of distributions,
such as Gaussian mixtures
\citep{choi2019mixture,nam2021gmac,antonetti2025mixtures}
and flow-based models \citep{dong2026flows,xu2026path}.

\paragraph{Spectral distributional RL.}
The use of characteristic functions to study cumulative rewards
can be traced back to \citet{mandl1971variance}.
\citet{Farahmand19} formulated the distributional Bellman equation
in terms of characteristic functions and developed the characteristic
value iteration algorithm. One advantage of this formulation is
that it provides a unified way to work with different families
of return distributions.
More recently, \citet{wang2026spectral} studied the spectral
representation of the distributional Bellman operator under the
Cram\'er metric and extended the approach to entropy-regularized
policy evaluation \citep{wang2026soft}.
In concurrent work, \citet{mousseau2026varphi} developed a
distributional TD learning algorithm based on matching
characteristic functions at a finite set of frequencies.
Characteristic functions have also been used to learn state
representations \citep{yang2022cresp,wang2023cresp} and to optimize
policies towards a target return distribution
\citep{bauerle2026third}.

Spectral distributional RL is also closely related to the literature
on probability metrics in distributional RL.
The Cram\'er distance, commonly used in categorical distributional RL
\citep{bellemare2017distributional,rowland2018analysis},
can be expressed as a weighted $L^2$ distance between
characteristic functions.
A similar representation holds for the maximum mean discrepancy
(MMD) associated with bounded, continuous, translation-invariant
kernels \citep{sriperumbudur2010hilbert}.
Several works have studied distributional RL under different
choices of MMD kernels and their associated contraction properties
\citep{nguyentang2021moment,killingberg2023multiquadric,debes2026contraction}.
In this sense, the choice of frequency weights in spectral
distributional RL is closely related to the choice of kernels
in MMD-based methods.
Our work complements these studies by providing a statistical
analysis under a general class of spectral metrics.
In particular, we study how the estimation accuracy depends on
the choice of reference distributions, the amount of data,
and the discretization of frequencies.

\paragraph{Offline policy evaluation.}
A common approach to offline policy evaluation is the
certainty-equivalence approach, which first estimates the underlying
MDP from the available data and then evaluates the policy in the
estimated MDP \citep{pananjady2021instance}.
In the context of distributional RL, the computation of return
distributions through the distributional Bellman equation has been
studied in \citet{gerstenberg2023solutions,gerstenberg2024policy}.
From a statistical perspective, \citet{zhang2025estimation} studied
the certainty-equivalence estimator in distributional RL and
developed finite-sample guarantees and statistical inference procedures.
Recent works have also studied the sample complexity of distributional
policy evaluation under different representations, including
categorical \citep{rowland2024minimax}, quantile
\citep{cheng2026efficiency,cheng2026near}, and moment-based
representations \citep{bringas2026bellman}. A related line of work concerns distributional off-policy evaluation,
where the policy of interest differs from the policy that generates
the data
\citep{chandak2021universal,huang2022risk,wu2023distributional,qi2025distributional,kuang2026distributional}.
Of particular relevance to our work is \citet{hong2025residual},
who proposed estimating return distributions by minimizing the
Bellman residual under the energy distance.

\paragraph{Learning from a trajectory.}
TD learning is one of the most widely studied approaches to
sequential policy evaluation.
In distributional RL, the convergence properties of categorical
and quantile TD learning have been studied in
\citet{rowland2018analysis,rowland2024quantile}.
Recent theoretical developments include finite-sample guarantees
\citep{bock2022speedy,peng2024statistical,cheng2026finite}
and statistical inference based on TD iterates
\citep{kastner2025categorical,cheng2026online}.
Beyond the tabular setting, several works have studied
distributional TD learning with linear or nonlinear function
approximation
\citep{bellemare2019linear,qu2019nonlinear,peng2026finite,jin2025accelerated}. An important aspect of the theoretical analysis of TD learning
is the sampling scheme.
Much attention has been given to the Markovian sampling setting,
where observations are collected along a single trajectory and
are therefore dependent.
This setting has been studied in both conventional and
distributional RL
\citep{bhandari2021finite,samsonov2024improved,peng2026sharp,peng2026efficiency,kaya2026finite}.
More broadly, mixing conditions and blocking arguments are
commonly used in the statistical learning literature to derive
theoretical guarantees under dependent observations
\citep{yu1994rates,antos2008learning,oliveira2024split,cai2026stress}.
Our analysis in Section~\ref{sec:guarantee_trajectory_sampling}
follows a similar idea and extends the finite-sample guarantees
of spectral TD learning to trajectory sampling, with the
resulting bounds explicitly depending on the mixing time
of the underlying Markov chain.

\section{Problem Setup}\label{sec:problem_setup}

A discounted Markov decision process (MDP) is characterized by a tuple $(\cS,\cA,\cP,\cR,\gamma)$, where $\cS$ denotes the state space, $\cA$ denotes the action space, $\cP$ denotes the transition mechanism from the current state to the next state, $\cR$ denotes the distribution of the immediate reward, and $\gamma\in(0,1)$ is the discount factor. Throughout this work we assume that both $\cS$ and $\cA$ are finite, with cardinalities $|\cS|$ and $|\cA|$. $\cP$ and $\cR$ are unknown and can only be estimated from observations. At time $t$, the agent sees a state $S_t\in \cS$, chooses an action $A_t\in \cA$, receives a reward $R_t$, and moves to $S_{t+1}$. Formally, $S_{t+1}\mid(S_t,A_t)
\sim \cP(\cdot\mid S_t,A_t)$ and $R_{t}\mid(S_t,A_t)
\sim \cR(\cdot\mid S_t,A_t).$ Assume that $S_{t+1}\perp R_t \mid(S_t,A_t)$ and $R_t\in [0,\rmax]$. Consider a fixed policy $\pi$ under which actions are sampled according to $A_t \mid S_t \sim \pi(\cdot \mid S_t).$ %The corresponding transition kernel induced by the policy $\pi$ is $P^\pi(s'\mid s):=\sum_{a\in\cA}\pi(a\mid s)\cP(s'\mid s,a),$ and let $P^\pi$ also denote the corresponding row-stochastic matrix, with $P^\pi_{s,s'}=P^\pi(s'\mid s)$. 
Starting from any state $s \in \cS$, the policy $\pi$ induces a random trajectory which can be represented as $(S_0,A_0,R_0,S_1,A_1,R_1,\ldots)$ with $S_0 = s$. The discounted return along this trajectory is defined as
$G(s) := R_0+\gamma R_1+\gamma^2R_2+\cdots.$ Contrary to traditional RL that typically estimates and optimizes the expected return $\E_\pi[G(s)]$, distributional RL estimates the full distribution of $G(s)$, which we denote by $\eta^\pi[s]$. The scope of the theoretical results in this work focuses primarily on the estimation (rather than the optimization) of $\eta^\pi[s]$.

Analogous to the Bellman equation in standard RL, distributional RL admits a Bellman characterization. View $\eta^\pi \in \Delta([0,\rbound])^{|\cS|}$ as a vector of return distributions. Let $\Delta(\cX)$ denote the set of probability distributions on any measurable space $\cX$, and let $\cL(X)$ denote the probability law of any random variable $X$. For any distribution $\mu$, define $\Gamma_\gamma \mu := \cL(\gamma X)$ for $X\sim\mu$. Then $\eta^\pi$ satisfies
\begin{equation}\label{eq:ordinary_bellman}
\eta^\pi[s]
=
(\cT\eta^\pi)[s]
:=
\sum_{a\in\cA}\sum_{s'\in\cS}
\pi(a\mid s)\cP(s'\mid s,a)
\cdot \Big(
\cR(\cdot\mid s,a) * \Gamma_\gamma\eta^\pi[s']
\Big),
\qquad s\in\cS
\end{equation}
where $*$ denotes convolution. The operator $\cT:\Delta([0,\rbound])^{|\cS|}\to\Delta([0,\rbound])^{|\cS|}$ is the distributional Bellman operator, with $\rbound := \rmax/(1-\gamma)$. Equation \eqref{eq:ordinary_bellman} implies that $\eta^\pi$ is a fixed point of $\cT$.

The convolution term in \eqref{eq:ordinary_bellman} can be computationally cumbersome in practice, especially for continuous distributions. %Even for discretized distributions with $K$ support points each, direct convolution still requires considering $O(K^2)$ pairs of reward and return values. These computational burdens become particularly significant when convolutions are repeatedly evaluated across states and Bellman updates. 
Spectral distributional RL instead represents all distributions through their characteristic functions. For any probability distribution $\mu\in\Delta(\mathbb R)$, let
$\phi_\mu(\omega):=\int_{\mathbb R}e^{\iu\omega z}\mu(\td z)$ denote its characteristic function. For a vector of distributions $\eta \in \Delta(\mathbb{R})^{|\cS|}$, define
$\Phi_\eta(\omega)
:=
\big[
\Phi_\eta[1](\omega),\ldots,\Phi_\eta[|\cS|](\omega)
\big]^\top
\in \mathbb{C}^{|\cS|}$ where 
$\Phi_\eta[s](\omega)
:=
\phi_{\eta[s]}(\omega)$
is the characteristic function of $\eta[s]$. In particular, when $\eta=\eta^\pi$, write $\Phi^\pi := \Phi_{\eta^\pi}$. Then the spectral version of \eqref{eq:ordinary_bellman} is:
\begin{equation}\label{eq:spectral_Bellman_J}
    \Phi^\pi[s](\omega) = (\mathcal{J} \Phi^\pi)[s](\omega) := \sum_{a\in\cA}\sum_{s'\in\cS}
\pi(a\mid s)\cP(s'\mid s,a)
\psi_{s,a}(\omega)
\Phi^\pi[s'](\gamma\omega), \qquad \forall s\in \cS, \omega \in \mathbb{R}
\end{equation}
where $\psi_{s,a}(\omega):=\int_{r=0}^{\rmax}
e^{\iu\omega r}\cR(\td r\mid s,a)$ is the characteristic function of the immediate reward. Let $\mathfrak{C}$ denote the collection of characteristic functions associated with probability distributions supported on $[0,\rbound]$. The \emph{spectral Bellman operator} $\cJ: \mathfrak{C}^{|\cS|} \to \mathfrak{C}^{|\cS|}$
is an operator on vectors of complex-valued functions, and $\Phi^\pi$ is its fixed point. The goal of spectral distributional RL is to estimate
$\Phi^\pi$ by finding an approximate fixed point
$\widehat{\Phi}$ of $\cJ$, i.e.,
$\widehat{\Phi} \approx \cJ\widehat{\Phi}$.
The estimated return distributions can then be recovered
from $\widehat{\Phi}$ via Fourier inversion.

In traditional distributional RL, directly learning the
return distributions $\eta^\pi$ is typically intractable
because the space of return distributions is
infinite-dimensional. The same difficulty arises in the
spectral setting, where $\Phi^\pi$ also lies in an
infinite-dimensional space. As in many previous theoretical
studies, we use a \textit{finite mixture family} to
approximate the return distributions.
Given a collection of known and linearly independent
\textit{reference distributions}
$\nu_1,\ldots,\nu_M\in\Delta([0,\rbound])$,
define the probability simplex
$\Delta_M
:=
\left\{
\btheta\in\bbR_+^M:
\sum_{m=1}^M\theta_m=1
\right\}$
and the parameterized distribution
$\nu_{\btheta}:=\sum_{m=1}^M\theta_m\nu_m$ for any $\btheta:=(\theta_1, \ldots, \theta_M)\in \Delta_M$. The corresponding finite mixture family, or the
\textit{reference family}, consists of all convex
combinations of the reference distributions:
$\left\{
\nu_{\btheta}:\btheta\in\Delta_M
\right\}$.
Learning $\eta^\pi[s]$ within the reference family
thus reduces to finding a suitable parameter
$\btheta_s\in\Delta_M$ such that $\nu_{\btheta_s}$  approximates it well. In the spectral domain, let $\phi_{\btheta}(\omega)$ denote the characteristic function of $\nu_{\btheta}$, then $\phi_{\btheta}(\omega) = \btheta^\top\bvarphi_\nu(\omega)$, where $\bvarphi_\nu(\omega):= \big[\phi_{\nu_1}(\omega), \ldots, \phi_{\nu_M}(\omega)\big]^\top$ for all $\omega$. Accordingly, $\Phi^\pi$ is approximated by
$\Phi_\Theta
:=
\big[
\phi_{\btheta_1},\ldots,\phi_{\btheta_{|\cS|}}
\big]^\top,$ where
$\Theta
:=
\big[
\btheta_1,\ldots,\btheta_{|\cS|}
\big]
\in \Delta_M^{|\cS|}\subseteq\mathbb{R}^{M\times|\cS|}$.

%We next describe how such estimators are typically constructed.

\section{Estimation Framework and Contraction}\label{sec:estimation_framework_n_contract}

Given an estimate $\Phi_{\hTheta}$, we introduce the following metric
to quantify its estimation error relative to the true $\Phi^\pi$.
Let $\Lambda:(0,\infty)\to(0,\infty)$ be a measurable
\textit{frequency-weighting function}. For any two feasible
characteristic functions $\phi$ and $\phi'$, define
$$
\|\phi-\phi'\|_{\Lambda}
:=
\sqrt{\int_0^\infty
|\phi(\omega)-\phi'(\omega)|^2
\Lambda(\omega)\td\omega}.
$$
Intuitively, $\Lambda$ reflects the relative importance of errors
occurring at different frequencies.
Similarly, let
$\blambda:=(\lambda_1,\ldots,\lambda_{|\cS|})
\in(0,\infty)^{|\cS|}$
be a vector of state weights, with $\lambda_s$ reflecting the
relative importance of state $s$.
Combining these two sets of weights, we define the
\textit{weighted spectral distance} between any two vectors of
characteristic functions $\Phi$ and $\Phi'$ as
$$
\triplenorm{\Phi-\Phi'}_{\Lambda,\blambda}
:=
\sqrt{\sum_{s\in\cS}
\lambda_s\|\Phi[s]-\Phi'[s]\|_\Lambda^2}
=
\sqrt{\sum_{s\in\cS}\lambda_s
\int_0^\infty
|\Phi[s](\omega)-\Phi'[s](\omega)|^2
\Lambda(\omega)\td\omega}.
$$
When we choose $\Lambda$ as the \textit{Cram\'er weighting},
$\Lambda(\omega)=\frac{1}{\pi\omega^2}$, the spectral distance
has a direct interpretation in the distributional space.
Specifically, let $F$ and $F'$ be the cumulative distribution
functions corresponding to $\phi$ and $\phi'$.
By Plancherel's theorem, we have
\begin{equation}\label{eq:cramer_weight_plancherel}
\|\phi-\phi'\|_\Lambda
=
\sqrt{\frac{1}{\pi}\int_0^\infty
\frac{|\phi(\omega)-\phi'(\omega)|^2}{\omega^2}
\td\omega}
=
\sqrt{\int_{\mathbb R}|F(x)-F'(x)|^2\td x},
\end{equation}
which is exactly the Cram\'er distance between the two distributions. More generally, $\Lambda$ can be adjusted to meet the requirements
of downstream tasks. For example, suppose that a downstream task
requires an accurate estimate of $\E_{G\sim\eta}[U(G)]$, where $U$
can be viewed as a ``utility'' function of the realized return $G$.
Let $U^\dagger$ denote the Fourier transform of $U$. Assume that $U$ is real-valued, continuous and integrable,
with $\int_0^\infty |U^\dagger(\omega)|^2/\Lambda(\omega)
\,\td\omega<\infty$. Let
$\phi$ and $\phi'$ be the characteristic functions of
$\eta$ and $\eta'$.
By the Fourier inversion formula and the Cauchy--Schwarz inequality,
we have
$$
\left(
\E_{G\sim\eta}[U(G)]
-\E_{G\sim\eta'}[U(G)]
\right)^2\leq
\frac{1}{\pi^2}
\left(
\int_0^\infty
\frac{|U^\dagger(\omega)|^2}{\Lambda(\omega)}
\td\omega
\right)
\|\phi-\phi'\|_\Lambda^2.
$$
This bound suggests that we may assign larger weights to frequencies
at which $|U^\dagger(\omega)|$ is large, so that the spectral
distance better reflects the estimation error relevant to the downstream task. And when more than one downstream task is of interest, the above bound
can be averaged across tasks to reflect their combined requirements.

The discrepancy metric, as well as the set of reference distributions, is typically fixed before a distributional RL algorithm is deployed.
In the remainder of this section, we give conditions on $\Lambda$
and $\blambda$ under which the Bellman operator is a contraction with respect to $\triplenorm{\cdot}_{\Lambda,\blambda}$.
We also discuss how the choice of the reference family affects the estimation quality.

\subsection{Contraction of the Spectral Bellman Operator}\label{sec:contraction_o_Operator}

%The following assumption on $\Lambda$ and $\blambda$ is imposed throughout the paper. 
Let
$P^\pi(s'\mid s):=
\sum_{a\in\cA}
\pi(a\mid s)\cP(s'\mid s,a)$
denote the transition kernel induced by policy $\pi$, and $P^\pi$ denote the row-stochastic transition matrix whose $(s,s')$ entry is $P^\pi(s'\mid s)$. Define the diagonal matrix
$W_\lambda:=\operatorname{diag}(\lambda_1,\ldots,\lambda_{|\cS|})$, and let $\|\cdot\|_{\mathrm{op}}$ denote the Euclidean matrix operator norm. The following assumption on $\Lambda$ and $\blambda$ is imposed throughout the paper.

\begin{assumption}\label{assump:spectral_norm_requirements}
Assume that $\Lambda(\omega)$ takes the form
\begin{equation}\label{eq:special_power_law}
\Lambda(\omega)
=
\left\{
\begin{aligned}
c\omega^{-p},\quad
& 0<\omega<1,
&\qquad &\text{for some } 1<p<3,\\
c\omega^{-q},\quad
& \omega\geq 1,
&\qquad &\text{for some } q> 1,
\end{aligned}
\right.
\end{equation}
for some fixed constant $c>0$, and $\blambda$ satisfies $
\left\|
W_\lambda^{1/2}
P^\pi
W_\lambda^{-1/2}
\right\|_{\mathrm{op}} <\gamma^{(1-\min\{p, q\})/2}.$
\end{assumption}
Define $\gamma_\Lambda := \gamma^{(\min\{p, q\}-1)/2}$ and $\kappa
:=
\gamma_\Lambda
\left\|
W_\lambda^{1/2}
P^\pi
W_\lambda^{-1/2}
\right\|_{\mathrm{op}}$, the theorem below gives that the spectral Bellman operator $\cJ$ is a contraction mapping.
\begin{theorem}\label{thm:finiteness_and_contraction}
Under Assumption \ref{assump:spectral_norm_requirements}, for any probability distributions $\mu$ and $\nu$ supported on $[0,\rbound]$, their characteristic functions satisfy
$\|\phi_\mu-\phi_\nu\|_\Lambda<\infty.$ Moreover, $\kappa<1$, and for any $\Phi,\Phi'\in\mathfrak{C}^{|\cS|}$,
$$
\triplenorm{\cJ\Phi-\cJ\Phi'}_{\Lambda,\blambda}
\leq
\kappa\,
\triplenorm{\Phi-\Phi'}_{\Lambda,\blambda}.
$$
\end{theorem}
The proof of Theorem~\ref{thm:finiteness_and_contraction} is given in Appendix \ref{appdix:proof_of_finite_contraction}. We now discuss the role of each condition in Assumption \ref{assump:spectral_norm_requirements}. The constraints $p<3$ and $q>1$ ensure that $\|\cdot\|_\Lambda$ is
finite for all admissible characteristic-function differences. The frequency rescaling $\omega\mapsto\gamma\omega$ in $\cJ$
reduces the weighted norm by a factor of at most $\gamma_\Lambda$. In order to guarantee contraction, $\gamma_\Lambda$ should stay below one, thus $\min\{p,q\}>1$. The condition on $\blambda$ prevents the
redistribution of errors across states from offsetting this shrinkage effect. A useful interpretation of this condition follows from the upper bound
$\left\|W_\lambda^{1/2}P^\pi W_\lambda^{-1/2}
\right\|_{\mathrm{op}}^2
\leq
\max_{s'\in\cS}
\left\{
\big(\sum_{s\in\cS}\lambda_s P^\pi(s'\mid s)\big)
/ \lambda_{s'}
\right\}$. The right-hand side measures the largest relative amplification of
state weights after one transition. Keeping this amplification small is sufficient to ensure contraction.
See Lemma \ref{lemma:additional_op_details} for further details. When $P^\pi$ has a stationary distribution with full support,
the condition on $\blambda$ is readily satisfied: choosing $\blambda$ as the stationary distribution yields the smallest
possible contraction factor, $\kappa=\gamma_\Lambda$, which recovers
the familiar $\sqrt{\gamma}$-contraction under Cram\'er weighting
\citep{bdr2023}. Compared with \citet{Farahmand19} who
aggregates spectral discrepancies by a supremum over states, we adopt a weighted quadratic aggregation that is more closely aligned with practical estimation procedures and introduces additional flexibility in the choice of spectral and state weighting.

Together, Assumption~\ref{assump:spectral_norm_requirements} and
Theorem~\ref{thm:finiteness_and_contraction} ensure that the spectral Bellman
operator is well behaved. Since $\mathcal J$ is a $\kappa$-contraction and
$\mathcal J\Phi^\pi=\Phi^\pi$, it follows that $\Phi^\pi$ is the unique fixed
point of $\mathcal J$ in $\mathfrak C^{|\cS|}$ and that every $\Phi\in\mathfrak C^{|\cS|}$ satisfies
$\triplenorm{\Phi-\Phi^\pi}_{\Lambda,\blambda}
\le\frac{1}{1-\kappa}\,\triplenorm{\Phi-\mathcal J\Phi}_{\Lambda,\blambda}$. Hence, a small spectral Bellman residual implies a small estimation error relative to $\Phi^\pi$. 

\subsection{Reference Families}\label{sec:reference_families}

When using a finite mixture family to approximate return distributions,
traditional methods typically rely on the \textit{categorical family}
\citep{bellemare2017distributional,rowland2018analysis}.
This family uses point masses as its reference distributions.
As briefly mentioned in the Introduction section, the categorical family simplifies
convolution but can be suboptimal in approximating certain types
of return distributions.
Spectral distributional RL offers greater flexibility in the choice
of the reference family \citep{Farahmand19,mousseau2026varphi}.
In this section, we provide a brief but concrete example to
demonstrate the advantage that an alternative choice of the
reference family can bring.

Under a fixed reference family, define the \textit{projection error} as $C_{\mathrm{proj}}
:=\min_{\Theta\in\Delta_M^{|\cS|}}
\triplenorm{\Phi_\Theta-\Phi^\pi}_{\Lambda,\blambda}$. It measures how well the chosen reference family can
approximate the target $\Phi^\pi$. Denote the categorical family by
\begin{equation}\label{eq:categorical_family}
    \mathrm{CAT:}\quad \{\nu_m^{\mathrm D}\}_{m=1}^M,\quad \nu_m^{\mathrm D}
=\delta_{(m-1)h_{\mathrm D}},\quad h_{\mathrm D}=\frac{\rbound}{M-1}.
\end{equation}
Alternatively, consider the family of uniform distributions, which we term the \textit{uniform-bin family}
\begin{equation}\label{eq:uniform_family}
\mathrm{UNI:}\quad \{\nu_m^{\mathrm U}\}_{m=1}^M,\quad \nu_m^{\mathrm U}
=\operatorname{Unif}([(m-1)h_{\mathrm U},mh_{\mathrm U}]),\quad h_{\mathrm U}=\frac{\rbound}{M}.
\end{equation}
Here, $\operatorname{Unif}(\cI)$ denotes the uniform distribution on an interval $\cI$. Both families contain $M$ reference distributions. Adopt the Cram\'er weighting for $\triplenorm{\cdot}_{\Lambda,\blambda}$, with state weights $\blambda$ satisfying Assumption~\ref{assump:spectral_norm_requirements}. Let $L^2(\cI)$ denote the space of square-integrable functions on any interval $\cI$. The following proposition compares the projection errors of these two families, denoted by $C_{\mathrm{proj}}^{\mathrm D}$ and $C_{\mathrm{proj}}^{\mathrm U}$ respectively.

\begin{proposition}
\label{prop:s3:reference_accuracy}
Suppose that every return distribution $\eta^\pi[s]$ admits a density $f_s^\pi$ that is absolutely continuous on $[0,\rbound]$, with
$(f_s^\pi)'\in L^2((0,\rbound))$. Then
\begin{align}
C_{\mathrm{proj}}^{\mathrm D}
&=\frac{h_{\mathrm D}}{2\sqrt{3}}
\left(\sum_{s\in\cS}\lambda_s
\|f_s^\pi\|_{L^2((0,\rbound))}^2\right)^{1/2}
+o(h_{\mathrm D}),\qquad M\to\infty,
\label{eq:s3:categorical_asymptotic}\\
C_{\mathrm{proj}}^{\mathrm U}
&\leq\frac{h_{\mathrm U}^2}{\pi^2}
\left(\sum_{s\in\cS}\lambda_s
\|(f_s^\pi)'\|_{L^2((0,\rbound))}^2\right)^{1/2}.
\label{eq:s3:uniform_upper}
\end{align}
Consequently,
$C_{\mathrm{proj}}^{\mathrm D}=\Theta(M^{-1})$ and
$C_{\mathrm{proj}}^{\mathrm U}=O(M^{-2})$.
\end{proposition}
The proof is provided in Appendix~\ref{apxsec:proof_reference_family}.
The proposition shows that, when the return density is sufficiently 
regular, the piecewise-linear approximation given by the uniform-bin 
family \eqref{eq:uniform_family} captures the local variation of the 
return CDF more accurately than the piecewise-constant CDF generated from the categorical family \eqref{eq:categorical_family}.
%Consequently, the projection error decreases at the rate of $\Theta(M^{-1})$ for the categorical family, compared with the faster rate of $O(M^{-2})$ for the uniform-bin family. 
One caveat is that the regularity condition in
Proposition~\ref{prop:s3:reference_accuracy} is imposed on the return
densities, which are generally unknown. Corollary~\ref{cor:s3:reward_regularity}
provides two sufficient conditions directly on the immediate reward
distributions that guarantee the required regularity of the returns.

\section{Offline Estimation}\label{sec:offline_estimation}
The offline setting of distributional RL assumes that all observed
transition data are available at once. These data are used to construct
estimates $\widehat{\cP}$ and $\widehat{\cR}$ of the true $\cP$ and $\cR$. Substituting these
estimates into the spectral Bellman operator gives an estimated
operator $\widehat{\cJ}$. This plug-in procedure follows the principle
of certainty equivalence \citep{zhang2025estimation} and  provides a good starting point for theoretical analysis. 

For any $\Phi\in \mathfrak{C}^{|\cS|}$, define the empirical operator $\widehat{\cJ}$ as:
\begin{equation}\label{eq:cJ_hat}
(\widehat{\cJ} \Phi)[s](\omega) := \sum_{a\in\cA}\sum_{s'\in\cS}
\pi(a\mid s)\,\widehat{\cP}(s'\mid s,a)\,
\widehat{\psi}_{s,a}(\omega)\,
\Phi[s'](\gamma\omega), \quad \forall\, s\in \cS,\ \omega \in \mathbb{R},
\end{equation}
where
$\widehat{\psi}_{s,a}(\omega):=\int_{0}^{\rmax} e^{\iu\omega r}\,\widehat{\cR}(\td r\mid s,a)$. Let $\tTheta \in \argmin_{\Theta\in \Delta_M^{|\cS|}}
\triplenorm{\widehat{\cJ}\Phi_\Theta-\Phi_\Theta}_{\Lambda,\blambda}.$ When minimization under $\triplenorm{\cdot}_{\Lambda,\blambda}$ is computationally tractable, $\Phi_{\tTheta}$ can be obtained directly. In practice, however, the integral over $\int_{\omega=0}^\infty$ in $\|\cdot\|_\Lambda$ is not always available in closed form. A 
convenient alternative is to approximate the integral by a
weighted sum over a finite set of \textit{probing frequencies}
\citep{Farahmand19, mousseau2026varphi}. Let $\omega_1,\ldots,\omega_K > 0$ be the probing frequencies, and  $h_1,\dots,h_K>0$ their associated weights. $\|\cdot\|_\Lambda$ and $\triplenorm{\cdot}_{\Lambda, \blambda}$ can be approximated through $$
\|\phi - \phi'\|_{\widehat{\Lambda}} := \sqrt{\sum_{k=1}^K h_k\,|\phi(\omega_k) - \phi'(\omega_k)|^2}, \qquad \triplenorm{\Phi-\Phi'}_{\widehat{\Lambda},\blambda} := \sqrt{\sum_{s\in\cS}\lambda_s\,\|\Phi[s]-\Phi'[s]\|_{\widehat{\Lambda}}^2}.
$$
Equivalently, $\widehat{\Lambda}:=\sum_{k=1}^K h_k\delta_{\omega_k}$ replaces the weighting measure $\Lambda(\omega)\,\td\omega$ by a discrete measure supported on the probing frequencies, where $\delta_x$ denotes the Dirac probability measure at $x$. The \textit{offline estimator} is defined as 
$$
\Phi_{\hTheta} \,\, : \,\,\hTheta\in\argmin_{\Theta\in\Delta_M^{|\cS|}}
\triplenorm{\widehat{\cJ}\Phi_\Theta-\Phi_\Theta}
_{\widehat{\Lambda},\blambda}.
$$
Our primary interest is the \textit{estimation error}
$\triplenorm{\Phi_{\hTheta}-\Phi^\pi}_{\Lambda,\blambda}$.
To decompose this error, let
$\Theta^*\in\argmin_{\Theta\in\Delta_M^{|\cS|}}
\triplenorm{\cJ\Phi_\Theta-\Phi_\Theta}_{\Lambda,\blambda}$
so that $\Phi_{\Theta^*}$ minimizes the spectral Bellman residual
under the \textit{true model} $(\cP,\cR)$.
Together with $\Phi_{\tTheta}$ defined earlier, the following error decomposition holds by the triangle inequality:
\begin{equation}\label{eq:abstract_error_decomposition}
\underbrace{\triplenorm{\Phi_{\hTheta} - \Phi^\pi}_{\Lambda, \blambda}}_{\text{estimation error}}
\le
\underbrace{\triplenorm{\Phi_{\Theta^*} - \Phi^\pi}_{\Lambda, \blambda}}_{\text{approximation error}}
+
\underbrace{\triplenorm{\Phi_{\tTheta} - \Phi_{\Theta^*}}_{\Lambda, \blambda}}_{\text{stochastic error}}
+
\underbrace{\triplenorm{\Phi_{\hTheta} - \Phi_{\tTheta}}_{\Lambda, \blambda}}_{\text{discretization error}}.
\end{equation}
Among the three terms on the right-hand side (RHS) of \eqref{eq:abstract_error_decomposition}, the \textit{approximation error} reflects the limited expressiveness of the parametric class $\{\Phi_\Theta: \Theta\in\Delta_M^{|\cS|}\}$. It vanishes whenever $\Phi^\pi$ lies in this class. The \textit{stochastic error} is random through its dependence on the data and arises from replacing $(\cP,\cR)$ with their estimates $(\widehat{\cP},\widehat{\cR})$ in the Bellman residual. The \textit{discretization error} reflects how well $\widehat{\Lambda}$ approximates $\Lambda$ over the class of admissible characteristic-function differences. Note that our theoretical framework and algorithms throughout this work apply both with and without discretization. A notable example where $\|\cdot\|_\Lambda$ admits a closed form is the Cram\'er weighting, as given in \eqref{eq:cramer_weight_plancherel}. We focus on $\Phi_{\hTheta}$ rather than $\Phi_{\tTheta}$ because
all results for the former apply directly to the latter by
taking $\hLambda=\Lambda$, in which case the discretization
error vanishes.

The following theorem bounds the estimation error of $\Phi_{\hTheta}$. Let $\lambda_{\min} := \min_{s\in \cS} \lambda_s$,  $I$ denote the identity operator, and $\|\cdot\|_1$ denote the $\ell_1$ norm. Define 
\begin{equation}\label{eq:def_delta_nu}
\delta_\nu
:= \min \Bigg\{
\left\|\sum_{m=1}^M v_m\phi_{\nu_m}\right\|_{\Lambda}
:
\bv\in\bbR^M,\;
\sum_{m=1}^M v_m=0,\;
\|\bv\|_1=1
\Bigg\},
\end{equation}
\begin{equation}\label{eq:def_delta_phi_jLambda}
\delta_\phi := \max_{1\leq m,m'\leq M}\big\|\phi_{\nu_m}-\phi_{\nu_{m'}}\big\|_{\Lambda}, \qquad \delta_{\hcJ,\hLambda} := \sup_{\Theta\in \Delta_M^{|\cS|}} \Big|\,\triplenorm{(\hcJ - I)\Phi_\Theta}_{\hLambda, \blambda}^2 - \triplenorm{(\hcJ - I)\Phi_\Theta}_{\Lambda, \blambda}^2 \Big|.
\end{equation}
Here $\delta_\nu$ and $\delta_\phi$ characterize the spectral separation and the spectral diameter of the reference family. $\delta_{\hcJ,\hLambda}$ captures the
worst-case discretization error in the squared Bellman residual.
\begin{theorem}\label{thm:mainthm_offline_estimation}
    Under Assumption \ref{assump:spectral_norm_requirements}, we have
$$
\triplenorm{\Phi_{\hTheta}-\Phi_{\Theta^*}}_{\Lambda,\blambda}
\leq
\frac{\widehat C_{\mathrm{MDP}}}{1-\kappa}
\left(
3+\frac{C_{\mathrm{Bell}}}
{\left(1-\gamma_\Lambda\right)
\sqrt{\lambda_{\min}}\delta_\nu}
\right)
+
\frac{5\widehat{C}_{\mathrm{disc}}}
{2(1-\kappa)}.
$$
\begin{equation}\label{eq:neat_decomposition}
\triplenorm{\Phi_{\hTheta}-\Phi^\pi}_{\Lambda,\blambda}
\leq \frac{1}{1-\kappa}\Big(C_{\mathrm{Bell}} + 2\widehat C_{\mathrm{MDP}} + \frac{5}{2}\widehat{C}_{\mathrm{disc}}\Big).
\end{equation}
where
    $$
    C_{\mathrm{Bell}} := \min_{\Theta\in \Delta_M^{|\cS|}} \triplenorm{\cJ\Phi_{\Theta} - \Phi_{\Theta}}_{\Lambda, \blambda},\qquad \widehat{C}_{\mathrm{disc}} := \frac{\delta_{\hcJ, \hLambda}}{\left(1-\gamma_\Lambda\right)\sqrt{\lambda_{\min}}\delta_\nu},
    $$ $$\widehat{C}_{\mathrm{MDP}}:=\Bigg(\sum_{s\in\cS}\lambda_s\Bigg[
    \sum_{a\in\cA}\pi(a\mid s)\Bigg(
    \|\widehat\psi_{s,a}-\psi_{s,a}\|_\Lambda+\frac{\gamma_\Lambda\delta_\phi}{2}
    \|\hcP(\cdot\mid s,a)-\cP(\cdot\mid s,a)\|_1\Bigg)\Bigg]^2\Bigg)^{1/2}.
    $$
\end{theorem}

A detailed analysis of pairwise errors among
$\Phi^\pi$, $\Phi_{\Theta^*}$, $\Phi_{\tTheta}$,
and $\Phi_{\hTheta}$ is provided in
Appendix~\ref{apx:pairwise_error_analysis}, where a combination of Lemma \ref{apx_lemma:error_combined}
and  the first bound of Lemma~\ref{apx_lemma:error_practical_total} proves Theorem~\ref{thm:mainthm_offline_estimation}. The three terms on the RHS of \eqref{eq:neat_decomposition}
broadly correspond to the three sources of error in
\eqref{eq:abstract_error_decomposition}.
Among them, only
$\frac{1}{1-\kappa}C_{\mathrm{Bell}}$
is irreducible, as it cannot be eliminated by increasing the number of observations or refining the spectral
discretization $\hLambda$.
This term is determined by the smallest Bellman residual achievable within the fixed mixture family and reflects its intrinsic approximation limitations. By contrast, $\widehat C_{\mathrm{MDP}}$ and
$\widehat C_{\mathrm{disc}}$ vanish when
$\cP,\cR$ are estimated exactly and $\|\cdot\|_\Lambda$ is computed without discretization, and $\Phi_{\Theta^*}$ is the oracle target when both error terms vanish. More importantly, the explicit expressions of $\widehat C_{\mathrm{MDP}}$
and $\widehat C_{\mathrm{disc}}$ provide guidance on several aspects
of offline estimation.
First, the estimation errors in $\cP$ and $\cR$ affect the final
estimation error through
$\|\hcP(\cdot\mid s,a)-\cP(\cdot\mid s,a)\|_1$ and
$\|\widehat\psi_{s,a}-\psi_{s,a}\|_\Lambda$,
and these terms can be used (or approximated) to design the training loss when estimating
the MDP components.
Second, the probing rule $\hLambda$ should be chosen such that
$\triplenorm{(\hcJ-I)\Phi_\Theta}_{\hLambda,\blambda}^2$
closely approximates
$\triplenorm{(\hcJ-I)\Phi_\Theta}_{\Lambda,\blambda}^2$, uniformly over all feasible $\Theta$.
Third, the reference family should be both expressive and
well-conditioned.
By definition, for any $\theta,\theta'\in\Delta_M$,
$\|\phi_\theta-\phi_{\theta'}\|_\Lambda
\geq \delta_\nu\|\theta-\theta'\|_1$.
With a small $\delta_\nu$, substantially different mixture
weights can produce nearly indistinguishable characteristic
functions. The residual minimization is therefore sensitive to
perturbations introduced by frequency discretization.
This explains the inverse dependence of
$\widehat C_{\mathrm{disc}}$ on $\delta_\nu$, and a larger $\delta_\nu$ is preferable.

The proof of Theorem~\ref{thm:mainthm_offline_estimation} proceeds by decomposing the estimation error and bounding each error component separately. However, the decomposition used in the proof differs slightly from that in \eqref{eq:abstract_error_decomposition}. It proceeds by comparing Bellman residuals, and the resulting residual bound is converted into an estimation
error bound only at the final step through
$(1-\kappa)
\triplenorm{\Phi_{\hTheta}-\Phi^\pi}_{\Lambda,\blambda}
\leq
\triplenorm{\cJ\Phi_{\hTheta}-\Phi_{\hTheta}}_{\Lambda,\blambda}$.
The following decomposition is adopted:
\begin{equation}\label{eq:real_computing_decomposition}
\begin{aligned}
\triplenorm{\cJ\Phi_{\hTheta}-\Phi_{\hTheta}}_{\Lambda,\blambda}&\leq
\triplenorm{\cJ\Phi_{\Theta^*}-\Phi_{\Theta^*}}_{\Lambda,\blambda}
+\triplenorm{(\cJ-\hcJ)\Phi_{\Theta^*}}_{\Lambda,\blambda}\\
&\qquad+
\triplenorm{(\cJ-\hcJ)\Phi_{\hTheta}}_{\Lambda,\blambda}
+\triplenorm{(\hcJ-I)
(\Phi_{\hTheta}-\Phi_{\tTheta})}_{\Lambda,\blambda}.
\end{aligned}
\end{equation}
The first term on the RHS of \eqref{eq:real_computing_decomposition} is bounded by $C_{\mathrm{Bell}}$,
the second and third terms are bounded by
$\widehat C_{\mathrm{MDP}}$, and the fourth term is
bounded by $\frac{5}{2}\widehat C_{\mathrm{disc}}$.

\subsection{Finite-Sample Guarantees}\label{sec:offline_finite_sample}

Theorem~\ref{thm:mainthm_offline_estimation} provides a deterministic and data-dependent error bound that treats the estimated quantities
$\widehat{\psi}$, $\hcP$, $\hcJ$, and $\hLambda$ as fixed.
Below, we consider a practical setting that accounts for the randomness in the data and the resulting estimators.
The high-probability error bounds we derive show how quickly $\Phi_{\hTheta}$ converges to its limit as the sample size increases.
%This example serves as a tractable prototype following the finite-state settings commonly studied in the distributional reinforcement learning literature \citep{rowland2018analysis, Farahmand19, zhang2025estimation}.

\begin{setting}
\label{setting:categorical_importance_sampling}

Consider a finite-state MDP under a fixed policy $\pi$.
For each state-action pair $(s,a)$, observe $N_{s,a}\geq 1$ independent samples
$\{(R_{s,a}^{(i)},S_{s,a}^{'(i)})\}_{i=1}^{N_{s,a}}$
from $\cR(\cdot\mid s,a)\times\cP(\cdot\mid s,a)$.
The transition and reward distributions are estimated by their empirical counterparts:
$$\widehat{\cP}(s'\mid s,a):=\frac{1}{N_{s,a}}\sum_{i=1}^{N_{s,a}}\mathbf{1}\{S_{s,a}^{'(i)}=s'\},\qquad \widehat{\cR}(\cdot\mid s,a):=\frac{1}{N_{s,a}}\sum_{i=1}^{N_{s,a}}\delta_{R_{s,a}^{(i)}}(\cdot).
$$
Here $\mathbf{1}\{\cdot\}$ denotes the indicator function. For the reference distributions, consider a categorical family on $[0,\rbound]$ with
$\nu_m=\delta_{z_m}$ for $0\leq z_1<\cdots< z_M\leq \rbound$.
Let $\Lambda(\omega)$ and $\blambda$ satisfy Assumption \ref{assump:spectral_norm_requirements}.
Independently of the MDP observations, draw $K$ probing frequencies
$\omega_1,\ldots,\omega_K\overset{\mathrm{i.i.d.}}{\longsim}q_\Lambda$
from a probability density $q_\Lambda$ on $(0,\infty)$ that satisfies $q_\Lambda(\omega)>0$  and
$\sup_{\omega>0}
\frac{\min\{\omega^2,1\}\Lambda(\omega)}{q_\Lambda(\omega)}
<\infty.$ The importance weights are
$h_k=\frac{\Lambda(\omega_k)}{Kq_\Lambda(\omega_k)}$
for $k=1,\ldots,K$.

\end{setting}

The following proposition provides a high-probability bound on the estimation error in this setting. Write $A\lesssim B$ to denote $A\leq CB$ for some constant $C>0$ that is independent of
$N_{s,a}$, $K$, $\delta$, and $q_\Lambda$. Define $$
h_{\max}:=\max\left\{
2z_1,\,2(\rbound-z_M),\,
\max_{1\le j<M}(z_{j+1}-z_j)
\right\},
$$
\begin{equation}\label{eq:H_Lambda_def}
H_\Lambda(h):=\left(\int_0^\infty
\min\{h^2\omega^2,4\}\Lambda(\omega)\,\td\omega\right)^{1/2}.
\end{equation}
$H_\Lambda(h)$ serves as a spectral ``envelope function'' that uniformly
bounds the spectral distance between any two distributions supported
on an interval of length $h$\footnote{For any $|z_1-z_2|\leq h$, we have $|e^{\iu \omega z_1}-e^{\iu \omega z_2}|\leq \min\{h\omega, 2\}$ and $\|e^{\iu (\cdot)z_1}-e^{\iu (\cdot)z_2}\|_\Lambda
\leq H_\Lambda(h)$.}.
\begin{proposition}
\label{prop:statistical_bound_main_example}
Under Setting ~\ref{setting:categorical_importance_sampling},
for any $\delta\in(0,1)$, with probability
at least $1-\delta$,
$$
\begin{aligned}
\triplenorm{\Phi_{\hTheta}-\Phi^\pi}_{\Lambda,\blambda}\lesssim & \frac{1+\kappa}{1-\kappa}
\sqrt{\|\blambda\|_1}\,
H_\Lambda(h_{\max}/2) \\
&+\sqrt{1+\log(1/\delta)}
\Bigg[
H_\Lambda(\widetilde R)
\sqrt{\sum_{s\in\cS}\sum_{a\in\cA}
\frac{\lambda_s\pi(a\mid s)^2}{N_{s,a}}
} +
\frac{1}{\sqrt K}
\sup_{\omega>0}
\frac{\Lambda(\omega)
\min\{\widetilde R^2\omega^2,4\}}
{q_\Lambda(\omega)}
\Bigg].
\end{aligned}
$$
\end{proposition}

A fully explicit version of the proposition is provided in Proposition \ref{prop:statistical_bound_main_example_full_version} of Appendix \ref{subapx:proof_for_statistical_bound}, where Corollary~\ref{apx_cor:cramer_specification} further specializes
the bound to the Cram\'er weighting. Several insights follow from
Proposition~\ref{prop:statistical_bound_main_example}.
First, compared with Theorem~\ref{thm:mainthm_offline_estimation},
the irreducible approximation error now admits a more explicit
upper bound
$\frac{1+\kappa}{1-\kappa}
\sqrt{\|\blambda\|_1}\,H_\Lambda(h_{\max}/2)$.
As expected, this bound vanishes with the reference family becoming
more expressive, at the rate of $H_\Lambda(h_{\max}/2)$.
When the support points $z_i$ are evenly spaced over
$[0,\rbound]$, this rate can be expressed approximately as
$$
H_\Lambda(h_{\max}/2) \approx H_\Lambda(\rbound/(2M))
=\left\{
\begin{aligned}
&O\left(M^{-(q-1)/2}\right), &  &1<q<3,\\
&O\left(M^{-1}\sqrt{\log M}\right), & &q=3,\\
&O\left(M^{-1}\right), & &q>3.
\end{aligned}\right.
$$
Second, apart from the irreducible approximation error,
the remaining terms have the standard confidence dependence
$O(\sqrt{\log(1/\delta)})$ as $\delta\to 0$. For a fixed reference family, the error terms associated with MDP components estimation and spectral discretization vanish at the rates of
$O(1/\sqrt{\min_{s\in\cS,a\in\cA}N_{s,a}})$
and $O(1/\sqrt{K})$ respectively. 

The form of the bound also provides guidance for allocating observations across states when data collection can be actively designed, as well as for selecting probing frequencies. When the total observation budget $N=\sum_{s,a}N_{s,a}$ is fixed,
minimizing the sample-dependent term yields
$N_{s,a}=\frac{N\sqrt{\lambda_s}\pi(a\mid s)}
{\sum_{s'\in\cS}\sqrt{\lambda_{s'}}}$, which suggests allocating across states proportionally
to $\sqrt{\lambda_s}$. The stochastic error term achieves
the convergence rate $O(N^{-1/2})$ under this allocation. And for the discretization term, its leading constant depends on the probing-frequency density $q_\Lambda$
and is minimized by choosing
$q_\Lambda(\omega)\propto
\Lambda(\omega)\min\{\widetilde R^2\omega^2,4\}$.
When the Cram\'er weighting is adopted,
this sampling density takes the explicit form $q_\Lambda(\omega)=\left\{
\begin{aligned}
&\widetilde R/4, & & 0<\omega\leq 2/\widetilde R,\\
&1/(\widetilde R\omega^2), & &\omega>2/\widetilde R.
\end{aligned}\right.$. This sampling rule allocates uniform density in the low-frequency region and a quadratically decaying tail in the high-frequency region.

\section{Online Estimation via TD Learning}\label{sec:online_via_TD}

Compared with the offline approach discussed in the previous section, temporal-difference (TD) learning is more commonly used in distributional RL. One major reason is that online learning is more suitable for observations that arrive sequentially. In this section, we study a direct spectral counterpart of conventional distributional TD learning \citep{rowland2018analysis,peng2026finite} and analyze its statistical properties. A closely related approach termed ``$\varphi$TD'' is studied in concurrent work by \citet{mousseau2026varphi}.

The spectral distributional TD algorithm is described in Algorithm \ref{alg:direct_spectral_td}. At each iteration $t$, a transition
$(s_t,a_t,r_t,s'_t)$ from the fixed policy $\pi$ is observed, and Steps \ref{step:frozen_target} and \ref{step:update_theta} are performed sequentially. In Step \ref{step:frozen_target} a
spectral ``TD target'' $y_{t,k}$ is constructed for each probing frequency $\omega_k$. This target provides a one-step prediction (in the spectral domain) of the return distribution at the current state $s_t$. It is held fixed, or frozen, when updating the mixture weights. This standard TD learning principle avoids the \textit{double-sampling} problem (Appendix \ref{apxsec:TD_Learning_Frozen_Target}). Next, in Step \ref{step:update_theta} the algorithm forms a weighted average of the estimated return characteristic function $(\btheta^{(t)}_{s_t})^\top \bvarphi_\nu$ and the frozen TD target from \eqref{eq:y_frozen_target}. Since the resulting characteristic function may not belong
to the finite mixture family, it is projected back onto the feasible family. Notably, the algorithm performs the TD update \textit{before} projection, rather than updating after projecting the one-step target. For the categorical family with the exact Cram\'er projection
\citep{rowland2018analysis}, these two approaches are equivalent because the projection is affine with respect to mixtures. However, this equivalence need not hold for general reference families we consider here, and a more detailed comparison of these two approaches is provided
in Appendix \ref{apxsec:proj_or_relax}. Algorithm~\ref{alg:direct_spectral_td} is stated in terms of $\hLambda$. When $\|\cdot\|_\Lambda$ admits a closed-form expression (e.g., for the Cram\'er weighting), discretization can be avoided, and all subsequent analysis carries over by simply replacing $\hLambda$ with $\Lambda$. See Algorithm \ref{alg:direct_spectral_td_exact} in Appendix \ref{apxsec:avoid_discretize} for details.

%In some settings, the minimization in Step \ref{step:update_theta} of Algorithm \ref{alg:direct_spectral_td} can be carried out directly under the continuous spectral weighting $\Lambda$, without approximating it by $\hLambda$. This is possible when the corresponding integral over frequencies can be evaluated analytically. Further discussion is provided in Appendix \zz{SOMEWHERE}.

\begin{algorithm}[t]
\caption{Spectral distributional TD}
\label{alg:direct_spectral_td}
\begin{algorithmic}[1]
\Require Fixed policy $\pi$, discount factor $\gamma$, reference
 distributions $\{\nu_m\}_{m=1}^M$, probing rule
 $\hLambda=\sum_{k=1}^K h_k\delta_{\omega_k}$,
 deterministic learning rates $\alpha_t\in(0,1]$, and number of updates $T$.
\State Initialize $\Theta^{(0)} = \big[\btheta_{1}^{(0)}, \cdots, \btheta_{|\cS|}^{(0)}\big]\in\Delta_M^{|\cS|}$. Let $\bvarphi_\nu(\omega) := \big[\phi_{\nu_1}(\omega), \ldots, \phi_{\nu_M}(\omega)\big]^\top$.
\For{$t=0,\ldots,T-1$}
  \State Observe $(s_t,a_t,r_t,s'_t)$ with $a_t\sim\pi(\cdot\mid s_t)$.
  \State\label{step:frozen_target} For $k=1,\ldots,K$, compute the \textbf{frozen target:}
  \begin{equation}\label{eq:y_frozen_target}
      y_{t,k} = e^{\iu\omega_k r_t} (\btheta^{(t)}_{s_t'})^\top \bvarphi_\nu(\gamma \omega_k).
  \end{equation}
  \State\label{step:update_theta} Update at the observed state:
  \begin{equation}\label{eq:online_TD_proj_update}
  \displaystyle \btheta^{(t+1)}_{s_t}\in
  \argmin_{\btheta\in\Delta_M}
  \sum_{k=1}^K h_k
  \left|\btheta^\top \bvarphi_\nu(\omega_k)-\big(\alpha_t y_{t,k} +(1-\alpha_t)(\btheta^{(t)}_{s_t})^\top \bvarphi_\nu( \omega_k) \big)\right|^2.
  \end{equation}
    \Statex \hspace{\algorithmicindent}Set $\btheta_{s}^{(t+1)}=\btheta_{s}^{(t)}$ for every $s\ne s_t$.
\EndFor
\State \Return $\widehat{\eta}_T[s]=\nu_{\btheta_{s}^{(T)}}$
 and $\Phi_{\Theta^{(T)}}[s]=\phi_{\btheta_{s}^{(T)}}$ for $s\in\cS$.
\end{algorithmic}
\end{algorithm}

Similar to the offline analysis in Section~\ref{sec:offline_estimation},
the estimation error of the TD estimator $\Phi_{\Theta^{(T)}}$
can be attributed to three main sources:
the \textit{approximation error} arising from the finite reference family, the \textit{stochastic error} induced by the randomness of incoming observations and propagated through the TD learning process,
and the \textit{discretization error} introduced by replacing the
continuous spectral weighting $\Lambda$ with its finite probing
counterpart $\hLambda$. In the remainder of this section, we first bound the approximation and discretization errors, and then focus on the stochastic error. The following notations will be used. For any characteristic function $\phi\in\mathfrak C$, define the projection operators
$$
\Pi_\nu^\Lambda : \Pi_\nu^\Lambda\phi
=\argmin_{\phi_{\btheta}:\,\btheta\in\Delta_M}
\|\phi_{\btheta}-\phi\|_\Lambda^2,\qquad \Pi_\nu^{\hLambda}: \Pi_\nu^{\hLambda}\phi
\in\argmin_{\phi_{\btheta}:\,\btheta\in\Delta_M}
\|\phi_{\btheta}-\phi\|_{\hLambda}^2.
$$
The same notation is used for statewise projections of vectors
of characteristic functions.\\

\noindent \textbf{Approximation error:} Recall from Section~\ref{sec:offline_estimation} that the oracle target of the offline approach is the minimizer of the spectral Bellman residual $\triplenorm{\cJ\Phi-\Phi}_{\Lambda,\blambda}$. For the online approach considered here, classical TD learning theory suggests that the oracle target is the fixed point of the projected Bellman operator $\Pi_\nu^\Lambda\cJ$. The following lemma shows that this is indeed the case.
\begin{lemma}\label{lemma:online_approximation_gap}
Under Assumption~\ref{assump:spectral_norm_requirements},
$\Pi_\nu^\Lambda\cJ$ is a $\kappa$-contraction under
$\triplenorm{\cdot}_{\Lambda,\blambda}$ and has a unique fixed point
$\Phi_{\Theta_{\mathrm{TD}}}$ with $\Theta_{\mathrm{TD}}\in \Delta_M^{|\cS|}$ that satisfies
\begin{equation}\label{eq:a_fixed_point}
    \Phi_{\Theta_{\mathrm{TD}}} = \Pi_\nu^\Lambda\bigl((1-\alpha)\Phi_{\Theta_{\mathrm{TD}}}
+\alpha\cJ\Phi_{\Theta_{\mathrm{TD}}}\bigr), \qquad \forall \alpha \in [0, 1].
\end{equation}
Moreover, $\triplenorm{\Phi_{\Theta_{\mathrm{TD}}}-\Phi^\pi}_{\Lambda,\blambda}
\leq
\frac{1}{\sqrt{1-\kappa^2}}
\min_{\Theta\in\Delta_M^{|\cS|}}
\triplenorm{\Phi_\Theta-\Phi^\pi}_{\Lambda,\blambda}$.
\end{lemma}
The proofs for all the theoretical results in this section are provided in Appendix~\ref{subapx:proofs_for_online_subsec}.
Taking $\alpha=1$ in \eqref{eq:a_fixed_point} gives that
$\Phi_{\Theta_{\mathrm{TD}}} = \Pi_\nu^\Lambda\cJ \Phi_{\Theta_{\mathrm{TD}}}$, and by the Banach fixed-point theorem, the deterministic iteration
$\Phi_{t+1}=\Pi_\nu^\Lambda\cJ\Phi_t$
converges to this fixed point from any feasible
initialization.
Algorithm~\ref{alg:direct_spectral_td} can be viewed as a stochastic and
relaxed implementation of this iteration. %An interesting question is to compare $\Phi_{\Theta_{\mathrm{TD}}}$ with the offline oracle $\Phi_{\Theta^*}$ from Section~\ref{subsec:offline_estimation}. Although neither is guaranteed to be closer to $\Phi^\pi$ in general, Lemma~\ref{apx_lemma:error_theta_star} does show that $\triplenorm{\Phi_{\Theta^*}-\Phi^\pi}_{\Lambda,\blambda}\leq\frac{1+\kappa^2}{1-\kappa^2}\min_{\Theta\in\Delta_M^{|\cS|}}\triplenorm{\Phi_\Theta-\Phi^\pi}_{\Lambda,\blambda}$, thus the offline oracle has a tighter approximation bound than the projected Bellman fixed point.

\medskip
\noindent \textbf{Discretization error:} We use a coupling argument to show that the discretization error can be controlled
uniformly over iterations. The constructed coupled sequence will be the key to studying the stochastic error. Alongside the iterates
$\{\Theta^{(t)}\}_{t\geq 0}$ generated by Algorithm \ref{alg:direct_spectral_td}, consider a coupled sequence
$\{\tTheta^{(t)}\}_{t\geq 0}$ initialized at
$\tTheta^{(0)}=\Theta^{(0)}$.
The two sequences use the same observed transitions
$(s_t,a_t,r_t,s'_t)$ and learning rates $\alpha_t$.
The only difference is that the coupled sequence uses
the continuous spectral weighting $\Lambda$ instead of
$\hLambda$ in the projection step.
Specifically, the update of the coupled sequence replaces \eqref{eq:online_TD_proj_update} with
\begin{equation}\label{eq:non_discretized_update}
\tbtheta^{(t+1)}_{s_t}
=\argmin_{\btheta\in\Delta_M}
\int_{\omega = 0}^\infty
\Big|\btheta^\top\bvarphi_\nu(\omega)-\Big(
(1-\alpha_t)
(\tbtheta^{(t)}_{s_t})^\top
\bvarphi_\nu(\omega)+\alpha_t e^{\iu\omega r_t}
(\tbtheta^{(t)}_{s'_t})^\top
\bvarphi_\nu(\gamma\omega)
\Big)
\Big|^2
\Lambda(\omega)\,\td\omega,
\end{equation}
while $\tbtheta_s^{(t+1)}=\tbtheta_s^{(t)}$
for every $s\ne s_t$. The gap between $\Phi_{\Theta^{(t)}}$ and $\Phi_{\tTheta^{(t)}}$
captures the discretization error, and the following lemma shows that this gap is uniformly bounded over all iterations. 
We reuse the notation $\delta_\nu$ from \eqref{eq:def_delta_nu}, $H_\Lambda(\cdot)$
from \eqref{eq:H_Lambda_def}, and additionally define
\begin{equation}\label{eq:def_delta_Lambda_infty}
\delta_{\hLambda,\infty}
:=\sup_{\substack{
r\in[0,\rmax], \btheta,\btheta'\in\Delta_M}}
\Big|
\|\phi_{\btheta'}(\cdot)
-e^{\iu(\cdot)r}\phi_{\btheta}(\gamma\cdot)\|_{\hLambda}^2
-
\|\phi_{\btheta'}(\cdot)
-e^{\iu(\cdot)r}\phi_{\btheta}(\gamma\cdot)\|_\Lambda^2
\Big|.
\end{equation}
Compared to $\delta_{\hcJ,\hLambda}$ in \eqref{eq:def_delta_phi_jLambda} which measures
the discretization error in the squared Bellman
residual,
$\delta_{\hLambda,\infty}$ measures the worst-case discretization error in the single-transition TD
fitting loss.

\begin{lemma}
\label{lem:std:frequency_perturbation}
Assume that $2\delta_{\hLambda,\infty}<\delta_\nu^2$, then
\begin{equation}\label{eq:bounding_online_discretization}
\sup_{t\geq0}
\triplenorm{
\Phi_{\Theta^{(t)}}-
\Phi_{\tTheta^{(t)}}
}_{\Lambda,\blambda}
\leq
\frac{
\sqrt{\|\blambda\|_1} \delta_{\hLambda,\infty}
\left(\frac52\delta_\nu+2H_\Lambda(\rbound)\right)
}{
(1-\gamma_\Lambda)(\delta_\nu^2-2\delta_{\hLambda,\infty})
}.
\end{equation}
\end{lemma}
The RHS of \eqref{eq:bounding_online_discretization} decreases linearly to zero as $\delta_{\hLambda,\infty}\to 0$. The uniform control of the discretization error relies on the nonexpansiveness of the projection $\Pi_\nu^\Lambda$,
the contraction induced by frequency rescaling,
and a uniform bound on the one-step discrepancy
between $\Pi_\nu^\Lambda$ and $\Pi_\nu^{\hLambda}$. The condition $2\delta_{\hLambda,\infty}<\delta_\nu^2$ imposes a minimum accuracy requirement on how well $\hLambda$ must approximate $\Lambda$, as a more accurate approximation leads to a smaller $\delta_{\hLambda,\infty}$.

\medskip
\noindent \textbf{Stochastic error:} Since the coupled sequence $\{\tTheta^{(t)}\}_{t\geq0}$ characterizes how TD learning evolves in the absence of discretization, we define the stochastic error of TD learning as $\triplenorm{
\Phi_{\tTheta^{(T)}}-\Phi_{\Theta_{\mathrm{TD}}}
}_{\Lambda,\blambda}$. We will show that under suitable conditions, the stochastic error converges to zero as $T\to\infty$. Consider the following sampling schemes:
\begin{setting}[\textbf{Independent sampling}]\label{setting:independent_sampling}
The transitions observed by Algorithm~\ref{alg:direct_spectral_td} are independent across iterations.
Let $\bmu := [\mu_1,\ldots,\mu_{|\cS|}]^\top > 0$ be a sampling distribution over $\cS$.
At each iteration $t \geq 0$, the state $s_t$ is drawn independently from $\bmu$.
\end{setting}

The following lemma holds under Setting \ref{setting:independent_sampling}. In presenting it we reuse the notation $\delta_\phi = \max_{1\leq m,m'\leq M}\big\|\phi_{\nu_m}-\phi_{\nu_{m'}}\big\|_{\Lambda}$ from \eqref{eq:def_delta_phi_jLambda} and additionally define $\mu_{\min}:=\min_{s\in\cS}\mu_s$ and  $\mu_{\max}:=\max_{s\in\cS}\mu_s$.

%Define $\delta_{\bmu} := \sum_{s\in\cS}\frac{\lambda_s}{\mu_s} \max_{1\leq m\leq M} \left\| \Phi_{\Theta^{(0)}}[s]-\phi_{\nu_m} \right\|_\Lambda^2.$

\begin{lemma}\label{lem:std:stochastic_iid}
Under Assumption~\ref{assump:spectral_norm_requirements} and Setting \ref{setting:independent_sampling}, if the learning rates $\alpha_t$ satisfy
$\sum_t\alpha_t=\infty$ and $\sum_t\alpha_t^2<\infty$, then
$\Phi_{\tTheta^{(t)}}\to\Phi_{\Theta_{\mathrm{TD}}}$ almost surely.

Specifically, for any $b\geq \frac{2}{\mu_{\min}(1-\kappa^2)}$, taking $\alpha_t=\frac{2}{\mu_{\min}(1-\kappa^2)(t+b)}$ gives
$$
\E\left[
\triplenorm{
\Phi_{\tTheta^{(T)}}-\Phi_{\Theta_{\mathrm{TD}}}
}_{\Lambda,\blambda}^2
\right]\leq
\frac{\mu_{\max}}{T+b}
\max\left\{
b \delta_\phi^2 \sum_{s\in\cS}\frac{\lambda_s}{\mu_s},\,
\frac{2 \|\blambda\|_1H_\Lambda(\rbound)^2}{\mu_{\min}^2(1-\kappa^2)^2}
\right\},
$$
and for every $\delta\in(0,1)$, with probability at least $1-\delta$,
$$
\triplenorm{
\Phi_{\tTheta^{(T)}}-\Phi_{\Theta_{\mathrm{TD}}}
}_{\Lambda,\blambda}
\leq
\sqrt{
\frac{\mu_{\max}\{1+\log(1/\delta)\}}{T+b}\max\left\{
b \delta_\phi^2 \sum_{s\in\cS}\frac{\lambda_s}{\mu_s},\,
\frac{8}{\mu_{\min}^2(1-\kappa^2)^2}H_\Lambda(\rbound)^2
\max_{s\in\cS}\frac{\lambda_s}{\mu_s}
\right\}
}.
$$
\end{lemma}

The proof is provided in Appendix \ref{subapx:proofs_for_online_subsec} and the key technical step for proving it is summarized in Lemma \ref{lem:stochastic_lyapunov}. The proof constructs a Lyapunov function $V_t$ by weighting the squared
statewise spectral errors by $\lambda_s/\mu_s$ (so that the sampling
probabilities cancel when averaging over the randomly updated state), and 
the nonexpansiveness of the projection and the contraction of the Bellman operator yield a negative drift of order $\alpha_t V_t$.
This gives almost-sure convergence and the mean-square bound. Several insights follow from Lemma \ref{lem:std:stochastic_iid}. First, the TD iterates of $\tTheta^{(T)}$ converge almost surely to the projected Bellman fixed point $\Theta_{\mathrm{TD}}$. With the specified learning rate $\alpha_t$, the expected squared stochastic error decreases at rate $O(1/T)$, while the high-probability error decreases at rate $O(\sqrt{(1+\log(1/\delta))/T})$. Second, the convergence bounds depend on the sampling distribution $\mu$ through $\mu_{\max}$, $\mu_{\min}$, and the ratios $\lambda_s/\mu_s$. Allocating higher sampling probabilities to states with larger weights $\lambda_s$ helps control the $\sum_s \frac{\lambda_s}{\mu_s}$ term.

%The trajectory-sampling scheme in Example~\ref{ex:sampling_scheme_TD}(II) gives almost the same bound as Lemma~\ref{lem:std:stochastic_iid}, which we analyze in detail in Lemma~\ref{lem:std:stochastic_trajectory} of Appendix~\ref{subapx:mixing-time-for-TrajSamp}. The only additional factors account for the mixing time of the underlying Markov chain. Given the similarity in the results and proof techniques of these two schemes, we focus on Example \ref{ex:sampling_scheme_TD}(I) in the remainder of the paper for simplicity. 
The following theorem summarizes the main theoretical guarantees of this section. In presenting it, we reuse the previous definitions $\delta_\nu$ \eqref{eq:def_delta_nu}, $\delta_\phi$ \eqref{eq:def_delta_phi_jLambda}, $H_\Lambda(h)$ \eqref{eq:H_Lambda_def}, and $\delta_{\hLambda,\infty}$ \eqref{eq:def_delta_Lambda_infty}.

\begin{theorem}\label{thm:mainthm_online_estimation}
Under Assumption~\ref{assump:spectral_norm_requirements}, fix a probing
rule $\hLambda$ satisfying $2\delta_{\hLambda,\infty}<\delta_\nu^2$.
Consider Algorithm~\ref{alg:direct_spectral_td} under
Setting~\ref{setting:independent_sampling}, with $\alpha_t=\frac{2}{\mu_{\min}(1-\kappa^2)(t+b)}$ for some $b\geq\frac{2}{\mu_{\min}(1-\kappa^2)}.$ Then, for every fixed $T\geq0$ and $\delta\in(0,1)$, with probability
at least $1-\delta$,
$$
\begin{aligned}
\triplenorm{\Phi_{\Theta^{(T)}}-\Phi^\pi}_{\Lambda,\blambda}
&\leq
\frac{1}{\sqrt{1-\kappa^2}}
\min_{\Theta\in\Delta_M^{|\cS|}}
\triplenorm{\Phi_\Theta-\Phi^\pi}_{\Lambda,\blambda}+
\frac{\sqrt{\|\blambda\|_1}\,\delta_{\hLambda,\infty}
\left(\frac52\delta_\nu+2H_\Lambda(\rbound)\right)}
{(1-\gamma_\Lambda)(\delta_\nu^2-2\delta_{\hLambda,\infty})}\\
&\qquad+
\left[
\frac{\mu_{\max}\{1+\log(1/\delta)\}}{T+b}
\max\left\{
 b\delta_\phi^2\sum_{s\in\cS}\frac{\lambda_s}{\mu_s},\,
 \frac{8H_\Lambda(\rbound)^2}
 {\mu_{\min}^2(1-\kappa^2)^2}
 \max_{s\in\cS}\frac{\lambda_s}{\mu_s}
\right\}
\right]^{1/2}.
\end{aligned}
$$
\end{theorem}
The RHS of the high-probability bound combines the results of Lemmas~\ref{lemma:online_approximation_gap}, \ref{lem:std:frequency_perturbation}, and \ref{lem:std:stochastic_iid}, and its interpretation similarly follows from those of each lemma. To summarize, as $T\to\infty$ and $\hLambda\to\Lambda$, the sequence $\Theta^{(T)}$ converges to $\Theta_{\mathrm{TD}}$, the fixed point of the projected Bellman operator. The stochastic error decreases at the rate $O(1/\sqrt{T})$, while the discretization error scales linearly with $\delta_{\hLambda,\infty}$. For a fixed reference family and evaluation metric $\triplenorm{\cdot}_{\Lambda,\blambda}$, a natural algorithmic choice is to select a sampling distribution $\bmu$ aligned with $\blambda$ and a discretization scheme $\hLambda$ designed to minimize the corresponding $\delta_{\hLambda,\infty}$.

\subsection{Theoretical Guarantees under Trajectory Sampling}\label{sec:guarantee_trajectory_sampling}

Independent sampling in
Setting~\ref{setting:independent_sampling}
is a common simplifying assumption in recent
finite-sample analyses of TD learning
\citep{samsonov2024improved,peng2026finite,kaya2026finite}. In some practical settings, however, the agent must
collect transitions along a single trajectory under
the fixed policy $\pi$. In this case, $s_{t+1}=s_t'$
for all $t\geq 0$, and successive transitions are
generally dependent. In this section, we extend the theoretical results obtained under Setting~\ref{setting:independent_sampling} (specifically Lemma~\ref{lem:std:stochastic_iid}) to the trajectory-sampling setting.

\begin{setting}[\textbf{Trajectory sampling}]\label{setting:trajectory_sampling}
The transitions observed by Algorithm~\ref{alg:direct_spectral_td} follow a single trajectory under policy $\pi$, with $s_t=s_{t-1}'$ for all $t\geq1$.
\end{setting}
Unlike independent sampling,
consecutive states along a trajectory are dependent, so the conditional
expectation of a single TD update need not equal its stationary average. The key to understanding why TD learning can still converge
under trajectory sampling is the \textit{mixing} property
of the Markov chain induced by the policy $\pi$.
Under suitable regularity conditions, the conditional
distribution of $s_{t+k}$ given $s_t=s$ approaches the
stationary distribution as $k$ increases, regardless of
the initial state $s$. In other words, the dependence
between observations weakens as the time interval
between them increases. Thus, an argument similar to that in the proof of Lemma~\ref{lem:std:stochastic_iid} still works, as observations sufficiently far apart are ``almost independent''.

We first recall the mixing property of a finite-state Markov chain. Assume that the Markov chain $P^\pi$ is irreducible and aperiodic, and let $\bmu$ denote the unique stationary distribution of $P^\pi$ satisfying $\bmu^\top P^\pi=\bmu^\top$, with $\mu_{\min}$ and $\mu_{\max}$ denoting the minimum and maximum entries of $\bmu$. Define $$d(j):=\max_{s\in\cS}\big\|(P^\pi)^j(s,\cdot)-\bmu\big\|_{\mathrm{TV}}, \qquad t_{\mathrm{mix}}:=\min\{j\geq1:d(j)\leq1/4\},
$$ 
where for any two probability distributions $\rho$ and $\rho'$ on $\cS$, $\|\rho-\rho'\|_{\mathrm{TV}}$ denotes their total variation (TV) distance,
\[
\|\rho-\rho'\|_{\mathrm{TV}}
:= \sup_{A\subseteq\cS}|\rho(A)-\rho'(A)|
= \frac{1}{2}\sum_{s\in\cS}|\rho(s)-\rho'(s)|.
\]
Intuitively, $d(j)$ measures how much the Markov chain
still remembers its starting state after $j$ steps,
and $t_{\mathrm{mix}}$ indicates how many steps it takes
for the distribution of the current state to become
close to $\bmu$, regardless of where the chain starts. The following lemma quantifies the rate of convergence to the
stationary distribution.

\begin{lemma}
\label{lem:trajectory_mixing}
Suppose $P^\pi$ is irreducible and aperiodic on the finite state space
$\cS$, with stationary distribution $\bmu$. Then $t_{\mathrm{mix}}<\infty$ and, for all integers $q\geq0$ and $0\leq r<t_{\mathrm{mix}}$,
\begin{equation}\label{eq:trajectory_geometric_mixing}
 d(q \,t_{\mathrm{mix}}+r)\leq 2^{-q}.
\end{equation}
\end{lemma}
Lemma~\ref{lem:trajectory_mixing} gives a geometric rate of
convergence to stationarity. Further, consider
partitioning the sequence of observations into \textit{consecutive blocks}, then for a block of length $\tau$ the average deviation
from stationarity satisfies $\frac{1}{\tau}\sum_{j=0}^{\tau-1}d(j)
\leq \frac{2t_{\mathrm{mix}}}{\tau}$. Thus, by taking $\tau$ sufficiently large, the deviation from
stationarity can be controlled at the block level. The following proposition gives the convergence of $\Phi_{\tTheta^{(T)}}$ under Setting \ref{setting:trajectory_sampling}.

\begin{proposition}\label{prop:std:stochastic_trajectory}
Under Assumption~\ref{assump:spectral_norm_requirements} and
the trajectory sampling scheme in Setting~\ref{setting:trajectory_sampling}, suppose $P^\pi$ is irreducible
and aperiodic, and define $\tau:=\left\lceil
\frac{8(1+\kappa)t_{\mathrm{mix}}}
{\mu_{\min}(1-\kappa)^2}
\right\rceil.$ For any $b\geq\frac{2\tau}{\mu_{\min}(1-\kappa^2)}$, take $\alpha_t=\frac{2}{\mu_{\min}(1-\kappa^2)(t+b)}$, 
we have
$$
\E\Big[\triplenorm{\Phi_{\tTheta^{(T)}}-
\Phi_{\Theta_{\mathrm{TD}}}}_{\Lambda,\blambda}^2\Big]\leq\frac{\mu_{\max}}{T+b}
\max\Bigg\{
(b+\tau)\delta_\phi^2\sum_{s\in\cS}\frac{\lambda_s}{\mu_s},\ 
\frac{24\tau H_\Lambda(\rbound)^2}
{\mu_{\min}^2(1-\kappa^2)^2}
\max_{s\in\cS}\frac{\lambda_s}{\mu_s}
\Bigg\}.
$$
For every $\delta\in(0,1)$, with probability at
least $1-\delta$,
$$
\triplenorm{\Phi_{\tTheta^{(T)}}-
\Phi_{\Theta_{\mathrm{TD}}}}_{\Lambda,\blambda}\leq\sqrt{
\frac{\mu_{\max}\{1+\log(1/\delta)\}}{T+b}
\max\Bigg\{
(b+\tau)\delta_\phi^2\sum_{s\in\cS}\frac{\lambda_s}{\mu_s},\ 
\frac{48\tau H_\Lambda(\rbound)^2}
{\mu_{\min}^2(1-\kappa^2)^2}
\max_{s\in\cS}\frac{\lambda_s}{\mu_s}
\Bigg\}}.
$$
\end{proposition}

Compared with Lemma~\ref{lem:std:stochastic_iid}, the theoretical bounds in Proposition \ref{prop:std:stochastic_trajectory} take almost the same form. The only additional factors account for the mixing time of the underlying Markov chain. A smaller mixing-time term $\tau$ allows us to take larger step sizes and improves the constants in the $O(1/\sqrt{T})$ convergence rate.

\section{Numerical Experiments}

The previous sections identify several sources of estimation
error in spectral distributional RL and characterize their
dependence on the sample size, the reference family, and the sampling process.
However, it is less clear from the theoretical bounds alone
how much each of these factors affects the estimated return
distributions in practice. In this section, we use a simple MDP example to illustrate
these effects. 

\begin{example}
Consider a random walk on $\cS=\{0,1,2,3,4\}$ with actions
$\cA=\{0,1\}$. At state $s$, the policy chooses action $1$ with
probability $\pi(1\mid s)=0.1+0.2s$. Given action $a$, draw an increment $\zeta_a$ and set the next state to
$s'=\min\{4,\max\{0,s+\zeta_a\}\}$, where
\[
\zeta_0=
\begin{cases}
    -1, & \text{with probability }0.6,\\
     0, & \text{with probability }0.3,\\
    +1, & \text{with probability }0.1,
\end{cases}
\qquad
\zeta_1=
\begin{cases}
    -1, & \text{with probability }0.1,\\
     0, & \text{with probability }0.3,\\
    +1, & \text{with probability }0.6.
\end{cases}
\]
Given $(s,a)$, the immediate reward $R$ is drawn independently of
$\zeta_a$ according to
\[
R=3a+
\begin{cases}
    0,   & \text{with probability }0.25,\\
    0.5, & \text{with probability }0.50,\\
    1,   & \text{with probability }0.25.
\end{cases}
\]
Take $\gamma=1/2$, so the return lies in $[0,8]$.
The following diagram shows the transition probabilities. 

\begin{center}
\begin{tikzpicture}[
    >=Latex,
    state/.style={
        circle, draw, fill=black!4,
        minimum size=8mm, inner sep=0pt
    },
    prob/.style={font=\footnotesize, inner sep=1.5pt},
    every edge/.style={draw, ->, semithick}
]
    % States
    \foreach \i in {0,...,4}
        \node[state] (s\i) at (2.5*\i,0) {$\i$};

    % Transitions between adjacent states
    \foreach \i/\j/\p/\q in {
        0/1/0.15/0.45,
        1/2/0.25/0.35,
        2/3/0.35/0.25,
        3/4/0.45/0.15
    }{
        \path (s\i) edge[bend left=16]
            node[prob,above] {$\p$} (s\j)
              (s\j) edge[bend left=16]
            node[prob,below] {$\q$} (s\i);
    }

    % Self-transitions
    \foreach \i/\p in {
        0/0.85, 1/0.30, 2/0.30, 3/0.30, 4/0.85
    }
        \path (s\i) edge[loop above,looseness=7]
            node[prob,above] {$\p$} (s\i);
\end{tikzpicture}
\end{center}
\end{example}

\begin{figure}[htbp]
    \centering
    \includegraphics[width=0.32\linewidth]{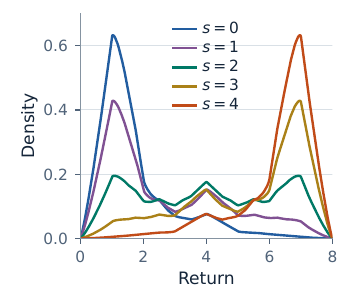}
    \hfill
    \includegraphics[width=0.32\linewidth]{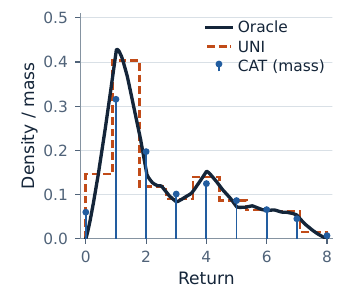}
    \hfill
    \includegraphics[width=0.32\linewidth]{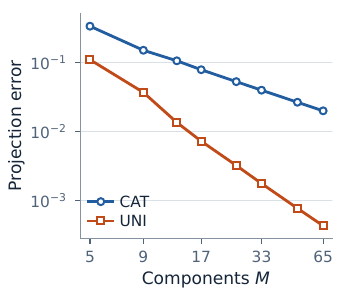}
    \caption{
    \textbf{Left:} Oracle return densities at all five states.
    \textbf{Middle:} The projection of the return density at $s=1$ to the CAT and UNI reference families, each with $M=9$. \textbf{Right:} Projection errors under the Cram\'er distance
    for different values of $M$. The projection errors of UNI decrease much faster than CAT.
    }\label{fig:reference_comparison}
\end{figure}

The walk tends to stay near either endpoint. Near state $0$, the policy
usually chooses the action with the smaller reward. Near state $4$, it
usually chooses the one with the larger reward.
This explains the peaks near $1$ and $7$ in the return densities shown
in the first panel of Figure~\ref{fig:reference_comparison}. Throughout the experiments, we use the Cram\'er weighting for $\Lambda$
and take the state weights to be the stationary probabilities
$\boldsymbol{\lambda}=(21,7,5,7,21)^\top/61$. The second panel of Figure~\ref{fig:reference_comparison} shows the
best approximations of the return distribution at $s=1$ under the
categorical family (CAT, \eqref{eq:categorical_family}) and the
uniform-bin family (UNI, \eqref{eq:uniform_family}), both with $M=9$
components. Although the immediate reward distributions are discrete, the
discounted sum of the reward noise is distributed as the sum of two
independent uniform random variables on $[0,1]$. The return densities are therefore  Lipschitz continuous and satisfy the conditions of Proposition~\ref{prop:s3:reference_accuracy}.
The third panel of Figure~\ref{fig:reference_comparison} shows how
the projection error $C_{\mathrm{proj}}$ decreases with $M$.
The slopes on the log-log plot are close to $-1$ for CAT and $-2$
for UNI, consistent with the theoretical rates.

\begin{figure}[htbp]
    \centering
    \includegraphics[width=0.30\linewidth]{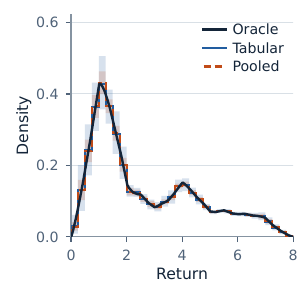}
    \hfill
    \includegraphics[width=0.34\linewidth]{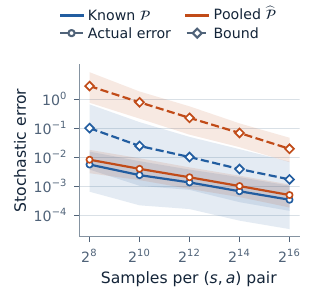}
    \hfill
    \includegraphics[width=0.34\linewidth]{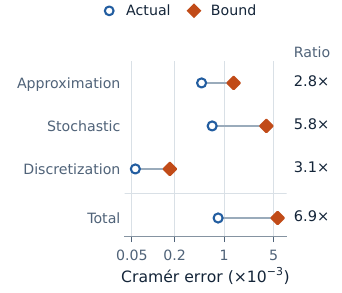}
    \caption{Offline estimation with the UNI reference family.
\textbf{Left:} Estimated return densities at $s=1$ with
$M=32$.
The black curve shows the true density (Oracle), while the
blue and orange curves show the mean densities estimated by
the tabular and pooled estimators.
Shaded regions show the pointwise 5th--95th percentiles
across $400$ repetitions.
\textbf{Middle:} Stochastic errors and their bounds with
$M=64$ and varying sample sizes $n$ per state-action pair.
Blue indicates known $\cP$ and orange indicates pooled estimation
of $\cP$. Solid lines show median actual errors, dashed lines show median
bounds, and shaded regions show the 5th--95th percentiles
across $200$ repetitions.
\textbf{Right:} Approximation, stochastic, discretization
and total errors with $M=64$.
Blue circles indicate actual errors and orange diamonds
indicate their bounds. The rightmost column reports the ratios of the median bounds
to the median errors. }
    \label{fig:offline_comparison}
\end{figure}

In Figure \ref{fig:offline_comparison} we evaluate the offline estimator. We draw $n$ independent samples from each
state-action pair and approximate the return distributions using
the UNI family with $M=32$. Besides estimating the reward and
transition laws separately for each state-action pair, we also
consider a \textit{pooled estimator} that makes use of the known structure
of the MDP: Since the distribution of $R-3a$ is common to all
state-action pairs, we can estimate it by pooling all the reward
samples. Similarly, for each action, we can estimate the distribution
of $\zeta_a$ using the $3n$ transition samples from states 1, 2 and 3,
where the increments are directly observable.
The first panel of Figure~\ref{fig:offline_comparison} compares
the return densities estimated by the two approaches at $s=1$
with the true density. Both estimators capture the main features
of the density with as few as 64 samples per state-action pair,
though the estimates are less variable under pooling.
In the second panel, we use $M=64$ and fit a parametric reward model
$R=3a+X/2$, where $X\sim\operatorname{Binomial}(2,p)$ with unknown $p$.
Knowing $\cP$ leads to smaller stochastic errors than estimating it
by pooling. This improvement is also reflected in the theoretical
bounds, although the bounds are more conservative when $\cP$ is
unknown. The third panel gives a more detailed comparison of the
approximation, stochastic, discretization and total errors with
their bounds at $n=16{,}384$, with known $\cP$ and 256 probing
frequencies. For the discretization error, we use a local bound
obtained from the proof of Lemma~\ref{apx_lemma:error_discretization}.
The median bounds are between 2.8 and 6.9 times the corresponding
median errors.

\begin{figure}[htbp]
    \centering
    \begingroup
    % Local saveboxes measure the actual heights at the manuscript width.
    \newsavebox{\onlinetablebox}
    \newsavebox{\onlinefigurebox}
    \newlength{\onlinepanelheight}
    \sbox{\onlinetablebox}{%
        \fontsize{7.4}{9.3}\selectfont
        \setlength{\tabcolsep}{1.05pt}%
        \renewcommand{\arraystretch}{1.58}%
\begin{tabular}{@{}l*{6}{c}@{}}
\toprule
& \multicolumn{3}{c}{i.i.d.} & \multicolumn{3}{c}{Trajectory} \\
\cmidrule(lr){2-4}\cmidrule(l){5-7}
Method & 16 & 32 & 64 & 16 & 32 & 64 \\
\midrule
CTD/CAT & $8.51\!\pm\!{\scriptstyle 0.04}$ & $4.27\!\pm\!{\scriptstyle 0.09}$ & $2.31\!\pm\!{\scriptstyle 0.16}$ & $8.50\!\pm\!{\scriptstyle 0.04}$ & $4.26\!\pm\!{\scriptstyle 0.08}$ & $2.28\!\pm\!{\scriptstyle 0.15}$ \\
QTD & $4.97\!\pm\!{\scriptstyle 0.09}$ & $2.73\!\pm\!{\scriptstyle 0.12}$ & $1.75\!\pm\!{\scriptstyle 0.20}$ & $4.97\!\pm\!{\scriptstyle 0.11}$ & $2.75\!\pm\!{\scriptstyle 0.16}$ & $1.76\!\pm\!{\scriptstyle 0.25}$ \\
QR-H & $5.03\!\pm\!{\scriptstyle 0.10}$ & $2.89\!\pm\!{\scriptstyle 0.14}$ & $1.99\!\pm\!{\scriptstyle 0.20}$ & $5.03\!\pm\!{\scriptstyle 0.12}$ & $2.89\!\pm\!{\scriptstyle 0.18}$ & $1.98\!\pm\!{\scriptstyle 0.25}$ \\
QTD-1 & $5.10\!\pm\!{\scriptstyle 0.15}$ & $2.99\!\pm\!{\scriptstyle 0.22}$ & $2.12\!\pm\!{\scriptstyle 0.27}$ & $5.10\!\pm\!{\scriptstyle 0.15}$ & $2.94\!\pm\!{\scriptstyle 0.28}$ & $2.08\!\pm\!{\scriptstyle 0.38}$ \\
\midrule
S-TD UNI & $1.42\!\pm\!{\scriptstyle 0.25}$ & $1.07\!\pm\!{\scriptstyle 0.32}$ & $\mathbf{1.05}\!\pm\!{\scriptstyle 0.33}$ & $1.38\!\pm\!{\scriptstyle 0.24}$ & $1.02\!\pm\!{\scriptstyle 0.32}$ & $1.00\!\pm\!{\scriptstyle 0.33}$ \\
S-TD TRI & $\mathbf{1.08}\!\pm\!{\scriptstyle 0.32}$ & $\mathbf{1.05}\!\pm\!{\scriptstyle 0.33}$ & $\mathbf{1.05}\!\pm\!{\scriptstyle 0.33}$ & $\mathbf{1.02}\!\pm\!{\scriptstyle 0.32}$ & $\mathbf{0.99}\!\pm\!{\scriptstyle 0.33}$ & $\mathbf{0.99}\!\pm\!{\scriptstyle 0.33}$ \\
\bottomrule
\end{tabular}
    }
    \sbox{\onlinefigurebox}{\includegraphics[width=0.43\linewidth]{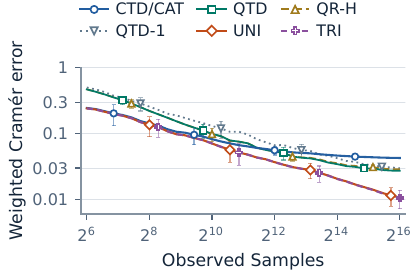}}
    \setlength{\onlinepanelheight}{\dimexpr\ht\onlinetablebox+\dp\onlinetablebox\relax}
    \ifdim\dimexpr\ht\onlinefigurebox+\dp\onlinefigurebox\relax>\onlinepanelheight
        \setlength{\onlinepanelheight}{\dimexpr\ht\onlinefigurebox+\dp\onlinefigurebox\relax}
    \fi
    \begin{minipage}[t]{0.55\linewidth}
        \centering
        \vspace{0pt}
        \parbox[c][\onlinepanelheight][c]{\linewidth}{\centering
            \resizebox{\linewidth}{!}{\usebox{\onlinetablebox}}}\\[-1pt]
        \captionsetup{skip=5pt}
        \captionof{table}{Online estimation error after
        $2^{16}$ observed transitions. Columns give the number of
        components or quantiles $M$ under i.i.d. sampling
        (Setting \ref{setting:independent_sampling}) or trajectory
        sampling (Setting \ref{setting:trajectory_sampling}). Each entry reports the
        mean weighted Cram\'er error to the true return distributions
        $\pm$ one standard deviation over $40$ test runs, in units of
        $10^{-2}$.
        CTD/CAT is categorical TD (equivalently S-TD with CAT).
        QTD uses all target quantiles, QR-H uses quantile-Huber
        regression, and QTD-1 samples one target quantile. Spectral TD
        (S-TD) uses uniform bins (UNI) or triangular kernels (TRI),
        the latter centered at equally spaced points with bandwidth
        equal to their spacing.
        Boldface marks the smallest displayed mean in each column.
        }
        \label{tab:online_benchmark}
    \end{minipage}
    \hfill
    \begin{minipage}[t]{0.43\linewidth}
        \centering
        \vspace{0pt}
        \parbox[c][\onlinepanelheight][c]{\linewidth}{\centering
            \usebox{\onlinefigurebox}}\\[-1pt]
        \captionsetup{skip=5pt}
        \caption{Learning curves for various distributional RL methods
under i.i.d. sampling with $M=32$.
The horizontal axis is the number of observed transitions;
the vertical axis is the weighted Cram\'er error to the true
return distributions. Both axes are logarithmic.
The methods are identified in the legend and described in
Table~\ref{tab:online_benchmark}.
The curves show the means over 40 test runs, and error bars at
staggered checkpoints show $\pm$ one standard deviation across runs.
The errors of UNI and TRI continue to decrease after
the error of CTD has nearly stabilized.}
        \label{fig:online_learning}
    \end{minipage}
    \endgroup
\end{figure}

For online estimation, we consider both independent sampling
(Setting~\ref{setting:independent_sampling}) and trajectory sampling
(Setting~\ref{setting:trajectory_sampling}), with
$\boldsymbol{\mu}=\boldsymbol{\lambda}$ in both settings
and the trajectory initialized from the stationary distribution.
In addition to CAT and UNI, we consider a family of triangular
distributions (TRI) centered at equally spaced points on $[0,8]$,
with bandwidth equal to the spacing between adjacent centers. We use Algorithm~\ref{alg:direct_spectral_td_exact} throughout to
avoid frequency discretization. With the Cram\'er weighting,
spectral distributional TD (S-TD) with CAT coincides with categorical TD (CTD) using the
mixture update of \citet{rowland2018analysis}.
We also include quantile TD (QTD) \citep{rowland2024quantile}
which approximates the return distribution by $M$ equally weighted
point masses at the estimated quantiles, with levels $(m-1/2)/M$,
$m=1,\ldots,M$. Two variants of QTD are considered: QR-H, which uses
the quantile-Huber loss of \citet{dabney2018quantile}, and QTD-1,
which uses a single randomly sampled target quantile instead
of all $M$ targets. All methods update only the observed state
and use a learning rate of the form $\alpha_t=c/(t+2c)$, with
$c$ chosen from $\{8,16,32,64,128,256\}$.
Table~\ref{tab:online_benchmark} shows the estimation errors
after $2^{16}$ updates. The error of CTD roughly halves as $M$
doubles, which is consistent with the approximation accuracy
of the CAT family. With UNI and TRI, much smaller errors can be
achieved even with fewer reference distributions. Interestingly,
increasing $M$ from 32 to 64 makes little difference for either
family, suggesting that the errors at this point are mostly
stochastic. This can also be seen from Figure~\ref{fig:online_learning},
where the learning curves for UNI and TRI continue to decrease after the error of CTD has
nearly stabilized.

\section{Conclusion}

In this paper, we provide a statistical analysis of spectral
distributional RL under both offline and online
settings. Our analysis helps understand how different design choices
affect the accuracy of the estimated return distributions.
We hope these results provide theoretical guidance for the development
of future distributional reinforcement learning algorithms.

Several directions remain open for future work. First, it would be
interesting to study how the reference distributions and probing
frequencies can be selected or adapted as learning proceeds.
Another direction is to explore the choice of spectral weighting
for specific downstream tasks. The statistical analysis can also
be extended beyond the tabular setting to accommodate more general
function approximation. Finally, while this paper focuses on policy
evaluation, an interesting question is how the spectral representation
can facilitate policy optimization when the objective depends on the
full return distribution.

\begin{comment}
\subsubsection*{Broader Impact Statement}
In this optional section, TMLR encourages authors to discuss possible repercussions of their work,
notably any potential negative impact that a user of this research should be aware of. 
Authors should consult the TMLR Ethics Guidelines available on the TMLR website
for guidance on how to approach this subject.

\subsubsection*{Author Contributions}
If you'd like to, you may include a section for author contributions as is done
in many journals. This is optional and at the discretion of the authors. Only add
this information once your submission is accepted and deanonymized. 

\subsubsection*{Acknowledgments}
Use unnumbered third level headings for the acknowledgments. All
acknowledgments, including those to funding agencies, go at the end of the paper.
Only add this information once your submission is accepted and deanonymized. 
\end{comment}

\bibliography{main}
\bibliographystyle{tmlr}

\newpage
\appendix
\section{Notation Summary}
\label{app:notation_summary}
Table~\ref{tab:notation_summary} summarizes the main notation used throughout the paper. The Section column records where each symbol is first used or defined in the main text.

\begingroup
\small
\singlespacing
\setlength{\tabcolsep}{4pt}
\setlength{\emergencystretch}{1em}
\renewcommand{\arraystretch}{1.06}

\begin{longtable}{
@{}
>{\raggedright\arraybackslash}p{0.11\textwidth}
>{\raggedright\arraybackslash}p{0.07\textwidth}
>{\raggedright\arraybackslash}p{0.16\textwidth}
>{\raggedright\arraybackslash}p{\dimexpr0.56\textwidth-6\tabcolsep\relax}
@{}
}
\caption{Notation summary.}
\label{tab:notation_summary}\\
\toprule
Symbol & Section & Value space & Meaning\\
\midrule
\endfirsthead
\multicolumn{4}{@{}l}{\textit{Table \thetable\ (continued)}}\\
\toprule
Symbol & Section & Value space & Meaning\\
\midrule
\endhead
\midrule
\multicolumn{4}{r@{}}{\textit{Continued on next page}}\\
\endfoot
\bottomrule
\endlastfoot

% Section 2: Problem setup and spectral representation
$\cS,\,\cA$
& \ref{sec:problem_setup} & --
& State and action spaces; $s,s^\prime\in\cS$ and $a\in\cA$. Their cardinalities are $|\cS|$ and $|\cA|$.\\

$\cP(\cdot\mid s,a)$
& \ref{sec:problem_setup} & $\Delta(\cS)$
& Distribution of the next state.\\

$\cR(\cdot\mid s,a)$
& \ref{sec:problem_setup} & $\Delta([0,\rmax])$
& Distribution of the immediate reward.\\

$\gamma$
& \ref{sec:problem_setup} & $(0,1)$
& Discount factor.\\

$S_t,\,S_{t+1}$
& \ref{sec:problem_setup} & $\cS$
& Current state and next state along a trajectory.\\

$A_t$
& \ref{sec:problem_setup} & $\cA$
& Action taken at trajectory time $t$.\\

$R_t$
& \ref{sec:problem_setup} & $[0,\rmax]$
& Immediate reward at trajectory time $t$.\\

$\rmax,\,\rbound$
& \ref{sec:problem_setup} & $\bbR_{++}$
& Bounds on immediate rewards and discounted returns, $\rbound=\rmax/(1-\gamma)$.\\

$\pi(\cdot\mid s)$
& \ref{sec:problem_setup} & $\Delta(\cA)$
& Fixed policy, $A_t\mid S_t\sim \pi(\cdot\mid S_t)$.\\

$G(s)$
& \ref{sec:problem_setup} & $[0,\rbound]$
& Discounted return $\sum_{t=0}^\infty\gamma^tR_t$ from $S_0=s$.\\

$\eta^\pi[s]$
& \ref{sec:problem_setup} & $\Delta([0,\rbound])$
& Probability law of $G(s)$ under $\pi$.\\

$\eta^\pi$
& \ref{sec:problem_setup} & $\Delta([0,\rbound])^{|\cS|}$
& Vector of return distributions  $(\eta^\pi[1], \ldots, \eta^\pi[|\cS|])$.\\

$\Delta(\cX)$
& \ref{sec:problem_setup} & --
& Probability distributions supported on $\cX$.\\

$\cL(X)$
& \ref{sec:problem_setup} & $\Delta(\bbR)$
& Probability law of a random variable $X$.\\

$\Gamma_\gamma$
& \ref{sec:problem_setup} & --
& Scaling map, $\Gamma_\gamma\mu=\cL(\gamma X)$ for $X\sim\mu$.\\

$*$
& \ref{sec:problem_setup} & --
& Convolution of probability distributions.\\

$\cT$
& \ref{sec:problem_setup} & --
& Distributional Bellman operator in \eqref{eq:ordinary_bellman}.\\

$\omega$
& \ref{sec:problem_setup} & $\bbR$
& Frequency variable.\\

$\phi_\mu(\omega)$
& \ref{sec:problem_setup} & $\bbC$
& Characteristic function of a distribution $\mu$.\\

$\Phi_\eta[s](\omega)$
& \ref{sec:problem_setup} & $\bbC$
& Characteristic function at state $s$: $\Phi_\eta[s]=\phi_{\eta[s]}$.\\

$\Phi_\eta(\omega)$
& \ref{sec:problem_setup} & $\bbC^{|\cS|}$
& Vector with components $\Phi_\eta[s](\omega)$.\\

$\Phi^\pi$
& \ref{sec:problem_setup} & $\mathfrak C^{|\cS|}$
& True return characteristic-function vector, $\Phi^\pi=\Phi_{\eta^\pi}$.\\

$\psi_{s,a}(\omega)$
& \ref{sec:problem_setup} & $\bbC$
& Immediate-reward characteristic function: $\psi_{s,a}(\omega) = \int_0^{\rmax}e^{\iu\omega r}\cR(\td r\mid s,a)$.\\

$\mathfrak C$
& \ref{sec:problem_setup} & --
& Characteristic functions of probability distributions supported on $[0,\rbound]$.\\

$\cJ$
& \ref{sec:problem_setup} & --
& Spectral Bellman operator in \eqref{eq:spectral_Bellman_J}.\\

$\widehat{\Phi}$
& \ref{sec:problem_setup} & $\mathfrak C^{|\cS|}$
& Approximate fixed point of the spectral Bellman operator.\\

$\nu_1,\ldots,\nu_M$
& \ref{sec:problem_setup} & $\Delta([0, \rbound])$
& Reference distributions of the mixture family.\\

$M$
& \ref{sec:problem_setup} & $\bbZ_{++}$
& Number of reference distributions.\\

$\Delta_M$
& \ref{sec:problem_setup} & $\subset[0,1]^M$
& Probability simplex $\{\btheta\in \bbR_+^M:\sum_{m=1}^M\theta_m=1\}$.\\

$\nu_{\btheta}$
& \ref{sec:problem_setup} & $\Delta([0,\rbound])$
& Mixture distribution $\nu_{\btheta} = \sum_{m=1}^M\theta_m\nu_m$.\\

$\btheta_s$
& \ref{sec:problem_setup} & $\Delta_M$
& Mixture-weight vector at state $s$.\\

$\phi_{\btheta}(\omega)$
& \ref{sec:problem_setup} & $\bbC$
& Characteristic function of $\nu_{\btheta}$, $\phi_{\btheta}(\omega) = \sum_m\theta_m\phi_{\nu_m}(\omega)$.\\

$\bvarphi_\nu(\omega)$
& \ref{sec:problem_setup} & $\bbC^M$
& Reference characteristic-function vector $\bvarphi_\nu(\omega) = [\phi_{\nu_1}(\omega),\ldots,\phi_{\nu_M}(\omega)]^\top$.\\

$\Theta$
& \ref{sec:problem_setup} & $\Delta_M^{|\cS|}$
& Parameter matrix $[\btheta_1,\ldots,\btheta_{|\cS|}]\in\bbR^{M\times|\cS|}$.\\

$\Phi_\Theta$
& \ref{sec:problem_setup} & $\mathfrak C^{|\cS|}$
& Mixture-family characteristic-function vector; $\Phi_\Theta[s]=\phi_{\btheta_s}$.\\

% Section 3: Estimation framework and spectral metrics
$\Lambda(\omega)$
& \ref{sec:estimation_framework_n_contract} & $(0, +\infty)$
& Frequency weighting function.\\

$\|\cdot\|_\Lambda$
& \ref{sec:estimation_framework_n_contract} & $[0,\infty]$
& Weighted spectral norm, $\|f\|_\Lambda^2=\int_0^\infty |f(\omega)|^2\Lambda(\omega)\td\omega$.\\

$\blambda$
& \ref{sec:estimation_framework_n_contract} & $(0,\infty)^{|\cS|}$
& Positive state weights $\blambda = [\lambda_1,\ldots, \lambda_{|\cS|}]^\top$.\\

$\triplenorm{\cdot}_{\Lambda,\blambda}$
& \ref{sec:estimation_framework_n_contract} & $[0,\infty]$
& State-weighted spectral norm, $\triplenorm{F}_{\Lambda,\blambda}^2=\sum_{s\in\cS}\lambda_s\|F[s]\|_\Lambda^2$.\\

$U$
& \ref{sec:estimation_framework_n_contract} & $[0,\rbound]\to\bbR$
& Utility function of the return for a downstream task.\\

$U^\dagger(\omega)$
& \ref{sec:estimation_framework_n_contract} & $\bbC$
& Fourier transform of the utility function $U$.\\

% Section 3.1: Contraction of the spectral Bellman operator
$P^\pi(s^\prime\mid s)$
& \ref{sec:contraction_o_Operator} & $[0,1]$
& Policy-induced transition probability,  $P^\pi(s^\prime\mid s) = \sum_{a\in\cA}\pi(a\mid s)\cP(s^\prime\mid s,a)$.\\

$P^\pi$
& \ref{sec:contraction_o_Operator} & $\bbR^{|\cS|\times|\cS|}$
& Row-stochastic matrix with $(s,s')$ entry $P^\pi(s'|s)$.\\

$W_\lambda$
& \ref{sec:contraction_o_Operator} & $\bbR^{|\cS|\times|\cS|}$
& Diagonal matrix $W_\lambda = \operatorname{diag}(\lambda_1,\ldots,\lambda_{|\cS|})$.\\

$\|\cdot\|_{\mathrm{op}}$
& \ref{sec:contraction_o_Operator} & $[0,\infty)$
& Euclidean matrix operator norm.\\

$c,p,q$
& \ref{sec:contraction_o_Operator} & $c>0$, $1<p<3$, $q>1$
& Parameters of $\Lambda(\omega)$'s form in \eqref{eq:special_power_law}.\\

$\gamma_\Lambda$
& \ref{sec:contraction_o_Operator} & $(0,1)$
& Frequency-rescaling bound, $\gamma_\Lambda = \gamma^{(\min\{p,q\}-1)/2}$.\\

$\kappa$
& \ref{sec:contraction_o_Operator} & $(0,1)$
& Bellman contraction bound $\kappa = \gamma_\Lambda\|W_\lambda^{1/2}P^\pi W_\lambda^{-1/2}\|_{\mathrm{op}}$.\\

% Section 3.2: Reference families
$C_{\mathrm{proj}}$
& \ref{sec:reference_families} & $[0,\infty)$
& Projection error, $C_{\mathrm{proj}}=\min_{\Theta\in\Delta_M^{|\cS|}}\triplenorm{\Phi_\Theta-\Phi^\pi}_{\Lambda,\blambda}$.\\

$\delta_x$ & \ref{sec:reference_families} & -- &Dirac probability measure at $x$. \\

$\nu_m^{\mathrm D},\,\nu_m^{\mathrm U}$
& \ref{sec:reference_families} & $\Delta([0,\rbound])$
& The $m$-th reference distributions in the categorical and uniform-bin reference families.\\

$h_{\mathrm D},\,h_{\mathrm U}$
& \ref{sec:reference_families} & $(0,\infty)$
& Grid spacing $h_{\mathrm D}=\rbound/(M-1)$ and bin width $h_{\mathrm U}=\rbound/M$.\\

$\operatorname{Unif}(\cI)$
& \ref{sec:reference_families} & $\Delta(\cI)$
& Uniform distribution on a bounded interval $\cI$.\\

$L^2(\cI)$
& \ref{sec:reference_families} & --
& Space of square-integrable functions on an interval $\cI$.\\

$f_s^\pi$
& \ref{sec:reference_families} & $L^2((0,\rbound))$
& Density of the return distribution $\eta^\pi[s]$.\\

% Section 4: Offline estimation
$\widehat{\cP}(\cdot\mid s,a)$
& \ref{sec:offline_estimation} & $\Delta(\cS)$
& Estimated transition law.\\

$\widehat{\cR}(\cdot\mid s,a)$
& \ref{sec:offline_estimation} & $\Delta([0,\rmax])$
& Estimated reward law.\\

$\widehat\psi_{s,a}(\omega)$
& \ref{sec:offline_estimation} & $\bbC$
& Characteristic function of $\widehat{\cR}(\cdot\mid s,a)$.\\

$\hcJ$
& \ref{sec:offline_estimation} & --
& Estimated spectral Bellman operator in \eqref{eq:cJ_hat}.\\

$\tTheta$
& \ref{sec:offline_estimation} & $\Delta_M^{|\cS|}$
& Minimizer of $\triplenorm{\hcJ\Phi_\Theta-\Phi_\Theta}_{\Lambda,\blambda}$.\\

$\omega_1,\ldots, \omega_K$
& \ref{sec:offline_estimation} & $\bbR_{++}$
& Probing frequencies.\\

$K$
& \ref{sec:offline_estimation} & $\bbZ_{++}$
& Number of probing frequencies.\\

$h_1, \ldots, h_K$
& \ref{sec:offline_estimation} & $\bbR_{++}$
& Weights at frequencies $\omega_1,\ldots, \omega_K$.\\

$\hLambda$
& \ref{sec:offline_estimation} & --
& Probing measure, $\hLambda = \sum_{k=1}^K h_k\delta_{\omega_k}$.\\

$\|\cdot\|_{\hLambda}$
& \ref{sec:offline_estimation} & $[0,\infty)$
& Discrete version of $\|\cdot\|_\Lambda$, $\|f\|_{\hLambda}^2=\sum_{k=1}^K h_k|f(\omega_k)|^2$.\\

$\triplenorm{\cdot}_{\hLambda,\blambda}$
& \ref{sec:offline_estimation} & $[0,\infty)$
& State-weighted discrete seminorm: $\triplenorm{F}_{\hLambda,\blambda}^2=\sum_s\lambda_s\|F[s]\|_{\hLambda}^2$.\\

$\hTheta$
& \ref{sec:offline_estimation} & $\Delta_M^{|\cS|}$
& Minimizer of $\triplenorm{\hcJ\Phi_\Theta-\Phi_\Theta}_{\hLambda,\blambda}$.\\

$\Theta^*$
& \ref{sec:offline_estimation} & $\Delta_M^{|\cS|}$
& Minimizer of $\triplenorm{\cJ\Phi_\Theta-\Phi_\Theta}_{\Lambda,\blambda}$.\\

$\lambda_{\min}$
& \ref{sec:offline_estimation} & $(0,\infty)$
&  $\min_{s\in\cS}\lambda_s$.\\

$\|\cdot\|_1$
& \ref{sec:offline_estimation} & $[0,\infty)$
& Vector $\ell_1$ norm.\\

$\delta_\nu$
& \ref{sec:offline_estimation} & $(0,\infty)$
& Spectral separation of the reference family, defined in \eqref{eq:def_delta_nu}.\\

$\delta_\phi$
& \ref{sec:offline_estimation} & $[0,\infty)$
& Spectral diameter of the reference family, defined in \eqref{eq:def_delta_phi_jLambda}.\\

$\delta_{\hcJ,\hLambda}$
& \ref{sec:offline_estimation} & $[0,\infty)$
& Worst-case discretization error in the squared Bellman residual; see \eqref{eq:def_delta_phi_jLambda}.\\

$C_{\mathrm{Bell}}$
& \ref{sec:offline_estimation} & $[0,\infty)$
& Minimum population Bellman residual, $\min_{\Theta\in\Delta_M^{|\cS|}}\triplenorm{\cJ\Phi_\Theta-\Phi_\Theta}_{\Lambda,\blambda}$.\\

$\widehat C_{\mathrm{MDP}}$
& \ref{sec:offline_estimation} & $[0,\infty)$
& MDP component estimation error bound in Theorem~\ref{thm:mainthm_offline_estimation}.\\

$\widehat C_{\mathrm{disc}}$
& \ref{sec:offline_estimation} & $[0,\infty)$
& Discretization term in Theorem~\ref{thm:mainthm_offline_estimation}.\\

% Section 4.1: Finite-sample guarantees
$N_{s,a}, N$
& \ref{sec:offline_finite_sample} & $\bbZ_{+}$
& Number of observations at $(s,a)$, and total observations, in Setting~\ref{setting:categorical_importance_sampling}.\\

$R_{s,a}^{(i)}$, $S_{s,a}^{\prime(i)}$
& \ref{sec:offline_finite_sample} & $[0,\rmax]\times\cS$
& $i$-th observed reward and next state sampled at $(s,a)$ in Setting~\ref{setting:categorical_importance_sampling}, for $i=1,\ldots,N_{s,a}$.\\

$z_1,\ldots,z_M$
& \ref{sec:offline_finite_sample} & $[0,\rbound]$
& Ordered categorical support points $z_1<\cdots<z_M$ in Setting~\ref{setting:categorical_importance_sampling}, with $\nu_m=\delta_{z_m}$.\\

$q_\Lambda$
& \ref{sec:offline_finite_sample} & --
& Probing-frequency sampling density in Setting~\ref{setting:categorical_importance_sampling}.\\

$h_{\max}$
& \ref{sec:offline_finite_sample} & $(0,\infty)$
& $\max\left\{
2z_1,\,2(\rbound-z_M),\,
\max_{1\le j<M}(z_{j+1}-z_j)
\right\}$.\\

$H_\Lambda(h)$
& \ref{sec:offline_finite_sample} & $[0,\infty)$
& Spectral envelope, $H_\Lambda(h) = \bigl(\int_0^\infty\min\{h^2\omega^2,4\}\Lambda(\omega)\td\omega\bigr)^{1/2}$.\\

% Section 5: Online estimation via TD learning
$t, T$
& \ref{sec:online_via_TD} & $\bbZ_+$
& Online update index $t=0,\ldots,T-1$, and number of updates $T$.\\

$s_t,\,a_t$, $r_t,\,s_t^\prime$
& \ref{sec:online_via_TD} & $\cS$, $\cA$, $[0,\rmax]$, $\cS$
& Observed state, action, reward and next state at TD iteration $t$.\\

$\Theta^{(t)}$, $\btheta_s^{(t)}$
& \ref{sec:online_via_TD} & $\Delta_M^{|\cS|}$; $\Delta_M$
& TD parameter at step $t$, and its $s$-th column.\\

$y_{t,k}$
& \ref{sec:online_via_TD} & $\bbC$
& Frozen target at frequency $\omega_k$ in \eqref{eq:y_frozen_target}.\\

$\alpha_t$ & \ref{sec:online_via_TD} & $(0,1]$ & Learning rate at step $t$. \\

$\widehat\eta_T[s]$
& \ref{sec:online_via_TD} & $\Delta([0,\rbound])$
& Online return-distribution estimate $\nu_{\btheta_s^{(T)}}$.\\

$\Pi_\nu^\Lambda$, $\Pi_\nu^{\hLambda}$
& \ref{sec:online_via_TD} & --
& Spectral projection of $\phi\in\mathfrak C$ onto $\{\phi_{\btheta}:\btheta\in\Delta_M\}$ under $\|\cdot\|_\Lambda$ and $\|\cdot\|_{\hLambda}$. Also applied statewise.\\

$\Theta_{\mathrm{TD}}$
& \ref{sec:online_via_TD} & $\Delta_M^{|\cS|}$
& Mixture parameter of the unique projected Bellman fixed point, satisfying $\Phi_{\Theta_{\mathrm{TD}}}=\Pi_\nu^\Lambda\cJ\Phi_{\Theta_{\mathrm{TD}}}$.\\

$\tTheta^{(t)}$,  $\tbtheta_s^{(t)}$
& \ref{sec:online_via_TD} & $\Delta_M^{|\cS|}$; $\Delta_M$
& Coupled TD iterate using continuous projection, with the same transitions and rates as $\Theta^{(t)}$.\\

$\delta_{\hLambda,\infty}$
& \ref{sec:online_via_TD} & $[0,\infty)$
& Worst-case discretization error in the squared single-transition TD fitting loss; see \eqref{eq:def_delta_Lambda_infty}.\\

$\bmu$
& \ref{sec:online_via_TD} & $\Delta(\cS)$
& Sampling distribution $[\mu_1,\ldots,\mu_{|\cS|}]^\top$ in Setting~\ref{setting:independent_sampling}; denotes the stationary distribution of $P^\pi$ in Setting~\ref{setting:trajectory_sampling}.\\

$\mu_{\min},\,\mu_{\max}$
& \ref{sec:online_via_TD} & $(0,1]$
& $\mu_{\min}=\min_{s\in\cS}\mu_s$ and
$\mu_{\max}=\max_{s\in\cS}\mu_s$.\\

$b$
& \ref{sec:online_via_TD} & $(0,\infty)$
& Offset in the learning rate $\alpha_t=2/[\mu_{\min}(1-\kappa^2)(t+b)]$.\\

$V_t$
& \ref{sec:online_via_TD} & $[0,\infty)$
& Lyapunov function for the stochastic TD analysis, $\sum_{s\in\cS}(\lambda_s/\mu_s)\|\Phi_{\tTheta^{(t)}}[s]-\Phi_{\Theta_{\mathrm{TD}}}[s]\|_\Lambda^2$.\\

% Section 5.1: Trajectory sampling
$\|\cdot\|_{\mathrm{TV}}$
& \ref{sec:guarantee_trajectory_sampling} & $[0,1]$
& Total variation distance between probability distributions on $\cS$.\\

$d(j)$
& \ref{sec:guarantee_trajectory_sampling} & $[0,1]$
& Maximum total variation distance from stationarity after $j$ transitions, $\max_{s\in\cS}\|(P^\pi)^j(s,\cdot)-\bmu\|_{\mathrm{TV}}$.\\

$t_{\mathrm{mix}}$
& \ref{sec:guarantee_trajectory_sampling} & $\bbZ_{++}$
& Mixing time, $\min\{j\geq1:d(j)\leq1/4\}$.\\

$\tau$
& \ref{sec:guarantee_trajectory_sampling} & $\bbZ_{++}$
& Block length $\lceil 8(1+\kappa)t_{\mathrm{mix}}/[\mu_{\min}(1-\kappa)^2]\rceil$ used in Proposition~\ref{prop:std:stochastic_trajectory}.\\

\addlinespace[4pt]
\end{longtable}
\endgroup

\section{Additional Discussions}

\subsection{TD Learning and Frozen Target}\label{apxsec:TD_Learning_Frozen_Target}
Temporal-difference (TD) learning approximates Bellman fixed points using sampled transitions and bootstrapped targets. Consider a parametrized function $f_\theta$ where $f_\theta[s]$ denotes its value at state $s\in\cS$, and let $\cJ$ be a Bellman operator. The goal is to approximate a fixed point $f^*$ satisfying
$f^*[s]=(\cJ f^*)[s]$ for every $s\in\cS$. The temporal structure is captured by the one-step Bellman recursion under which $\cJ$ admits the representation
$$
(\cJ f)[s]
=
\E_{R_t,S_{t+1}}\left[
g(R_t,f[S_{t+1}])
\mid S_t=s
\right],
$$
where $(S_t,R_t,S_{t+1})$ denotes a one-step transition, and $g(r,f[s'])$ maps the immediate reward $r$ and the next-state estimate $f[s']$ to a one-step target. In conventional TD learning, $f[s]=V(s)$ represents the expected return starting from state $s$, with $g(r,V(s'))=r+\gamma V(s')$. In our spectral distributional TD learning (Algorithm~\ref{alg:direct_spectral_td}), $f[s]=\Phi[s]$ represents the characteristic function of the return distribution, with
$g(r,\Phi[s'])(\omega)
=
e^{i\omega r}\Phi[s'](\gamma\omega).$ Given a sampled transition $(s_t,r_t,s'_t)$, a TD update seeks to fit the current-state estimate to a one-step bootstrapped target. One approach is to move toward a minimizer of the corresponding fitting loss:
\begin{equation}\label{eq:TD_minimization}
\widetilde\theta_t \in \argmin_{\theta}
\Big\|f_\theta[s_t]-g(r_t,f_{\theta_t}[s'_t])\Big\|^2,\qquad
\theta_{t+1} = (1-\alpha_t)\theta_t+\alpha_t\widetilde\theta_t,
\end{equation}
where $\|\cdot\|$ denotes an appropriate norm and $\alpha_t\in(0,1]$ is the learning rate. The term $g(r_t,f_{\theta_t}[s'_t])$ is the bootstrapped target, constructed using the current parameter $\theta_t$. Importantly, this target is held fixed during the minimization in \eqref{eq:TD_minimization}: although it depends on $\theta_t$, it does not vary with the candidate parameter $\theta$ being optimized. This is known as the \textit{frozen-target principle}. Alternative implementations include directly minimizing a relaxed fitting loss, as in Algorithm~\ref{alg:direct_spectral_td}, with
$\theta_{t+1}\in\argmin_{\theta}
\Big\|f_\theta[s_t]-(1-\alpha_t)f_{\theta_t}[s_t]
-\alpha_t g(r_t,f_{\theta_t}[s'_t])\Big\|^2,$
or taking a gradient step:
$\theta_{t+1}
=
\theta_t-\alpha_t
\left.
\nabla_\theta
\frac12
\Big\|f_\theta[s_t]-g(r_t,f_{\theta_t}[s'_t])\Big\|^2
\right|_{\theta=\theta_t}$.

Despite their different parameter update rules, all three approaches listed above follow the same frozen-target principle. The role of freezing the bootstrapped target can be understood through the following decomposition. Let $Y_t:=g(r_t,f_{\theta_t}[s'_t])$, and let $\E_t$ denote the conditional expectation over the sampled transition. For a norm induced by an inner product, we have
$$
\E_t\Big[\|f_\theta[s_t]-Y_t\|^2\Big]
=
\Big\|f_\theta[s_t]-(\cJ f_{\theta_t})[s_t]\Big\|^2+
\E_t\Big[\|Y_t-\E_t[Y_t]\|^2\Big].
$$
The second term does not depend on the candidate parameter $\theta$, since $Y_t$ is constructed using the fixed parameter $\theta_t$. Consequently, minimizing the expected single-transition fitting loss is equivalent to minimizing the squared discrepancy from the conditional mean Bellman target, and the gradient of the sampled fitting loss is an unbiased estimate of its population counterpart. In contrast, when the bootstrapped target is allowed to vary with the candidate parameter, the decomposition becomes
$$
\E_t\Big[
\|f_\theta[s_t]-g(r_t,f_\theta[s'_t])\|^2
\Big]=
\Big\|f_\theta[s_t]-(\cJ f_\theta)[s_t]\Big\|^2+
\E_t\Big[
\|g(r_t,f_\theta[s'_t])-(\cJ f_\theta)[s_t]\|^2
\Big].
$$
Here, the variance term generally depends on $\theta$, so minimizing the expected single-transition squared residual is no longer equivalent to minimizing the squared Bellman residual. Similarly, the gradient computed from a single transition is generally a biased estimate of the full Bellman-residual gradient. Constructing an unbiased estimate of the latter typically requires two conditionally independent transitions from the same state, which gives rise to the \textit{double sampling problem} \citep{baird1995residual}.

Although frozen-target fitting avoids the double-sampling problem,
it fits a target constructed from the previous estimate rather than
directly minimizing the full Bellman residual. Consequently, the
resulting population solution generally differs from the
Bellman-residual minimizer. Nevertheless, for a fixed contraction
factor, both approximation errors can be bounded by constant
multiples of the best approximation error within the chosen family.
To see this, consider the parametrized family
$\mathcal F=\{f_\theta\}$, assumed to be closed and convex under the
underlying Hilbert-space norm, and let $\Pi_{\mathcal F}$ denote the
metric projection onto $\mathcal F$. At the population level,
frozen-target fitting seeks $f_{\mathrm{TD}}$ that satisfies
$f_{\mathrm{TD}}=\Pi_{\mathcal F}(\cJ f_{\mathrm{TD}})$.
Suppose that $\cJ$ is a $\kappa$-contraction with $\kappa<1$, and define
$C_{\mathrm{proj}}:=\min_{f\in\mathcal F}\|f-f^*\|$.
The projection variational inequality and the contraction property give
\[
\|f_{\mathrm{TD}}-f^*\|^2
\leq C_{\mathrm{proj}}^2+\|\cJ f_{\mathrm{TD}}-f^*\|^2
\leq C_{\mathrm{proj}}^2+\kappa^2\|f_{\mathrm{TD}}-f^*\|^2,
\]
by the same argument as in the proof of
Lemma~\ref{lemma:online_approximation_gap}. Hence,
\[
\|f_{\mathrm{TD}}-f^*\|
\leq
\frac{1}{\sqrt{1-\kappa^2}}C_{\mathrm{proj}}.
\]
On the other hand, direct Bellman-residual minimization seeks
$f_{\mathrm{Bell}}\in\argmin_{f\in\mathcal F}\|f-\cJ f\|^2$.
Then,
\[
(1-\kappa)\|f_{\mathrm{Bell}}-f^*\|
\leq \|f_{\mathrm{Bell}}-\cJ f_{\mathrm{Bell}}\|
\leq (1+\kappa)C_{\mathrm{proj}},
\]
which gives
\[
\|f_{\mathrm{Bell}}-f^*\|
\leq
\frac{1+\kappa}{1-\kappa}C_{\mathrm{proj}}.
\]
Thus, for a fixed $\kappa<1$, both approximation errors are
$O(C_{\mathrm{proj}})$. In particular, both solutions equal $f^*$
when $f^*\in\mathcal F$.
\begin{comment}
Furthermore, the difference between the two population solutions can be bounded directly. By the projected Bellman equation and nonexpansiveness of projection,
$$
\begin{aligned}
\|f_{\mathrm{TD}}-f_{\mathrm R}\|
&\leq
\|\Pi_{\mathcal F}\cJ f_{\mathrm{TD}}
-\Pi_{\mathcal F}\cJ f_{\mathrm R}\|\\
&\quad+
\|\Pi_{\mathcal F}\cJ f_{\mathrm R}-f_{\mathrm R}\|\\
&\leq
\kappa\|f_{\mathrm{TD}}-f_{\mathrm R}\|
+\|\cJ f_{\mathrm R}-f_{\mathrm R}\|.
\end{aligned}
$$
Combining this with the preceding residual bound yields
$$
\|f_{\mathrm{TD}}-f_{\mathrm R}\|
\leq
\frac{1+\kappa}{1-\kappa}
\min_{f\in\mathcal F}\|f-f^*\|.
$$
Thus, for a fixed contraction factor $\kappa<1$, 
\end{comment}

\subsection{Projection First or Relaxation First?}\label{apxsec:proj_or_relax}
In Step \ref{step:update_theta} of Algorithm \ref{alg:direct_spectral_td}, we first form a relaxed update by taking a convex combination of the current estimate and the frozen target, and then project the result onto the feasible mixture family. At an abstract level, this update can be expressed as
\begin{equation}\label{eq:re_then_proj}
    \phi_{t+1}
    = \Pi_{\cC}\bigl((1-\alpha_t)\phi_t+\alpha_t Y_t\bigr),
\end{equation}
where $\phi_t$ denotes the current estimate, $Y_t$ is the frozen TD target, and $\Pi_{\cC}$ denotes the metric projection onto the mixture family under $\|\cdot\|_{\hLambda}$. Alternatively, we may reverse the order by first projecting the frozen target onto the feasible mixture family and then applying relaxation. This yields the update
\begin{equation}\label{eq:proj_then_re}
    \phi_{t+1}'
    = (1-\alpha_t)\phi_t' + \alpha_t\Pi_{\cC}Y_t.
\end{equation}
We refer to \eqref{eq:re_then_proj} as the \emph{relaxation-then-projection} (Re-Proj) update and \eqref{eq:proj_then_re} as the \emph{projection-then-relaxation} (Proj-Re) update. The two rules coincide whenever the projection preserves convex mixtures, in the sense that
$\Pi_{\cC}\bigl((1-\alpha)\phi+\alpha\phi'\bigr)
= (1-\alpha)\Pi_{\cC}\phi+\alpha\Pi_{\cC}\phi'$ for any $\alpha\in[0,1]$ and admissible $\phi, \phi'$. This property holds for the exact Cram\'er projection onto the categorical family considered by \citet{rowland2018analysis}. However, it does not hold for general projection operators. In this section, we provide a detailed comparison of the two update rules.

Consider the following proximal objectives associated with the two update rules:
$$
Q_{\mathrm{Re-Proj}}(\phi)= \frac12\|\phi-Y_t\|^2
+ \frac{1-\alpha_t}{2\alpha_t}
\|\phi-\phi_t\|^2,
$$
$$
Q_{\mathrm{Proj-Re}}(\phi)
= \frac12\|\phi-\Pi_{\cC}Y_t\|^2
+ \frac{1-\alpha_t}{2\alpha_t}
\|\phi-\phi_t'\|^2,
$$
where $\|\cdot\|$ denotes the spectral discrepancy used to define the projection $\Pi_{\cC}$. The two updates can then be characterized as
$$
\phi_{t+1}\in\arg\min_{\phi\in\cC}
Q_{\mathrm{Re-Proj}}(\phi),
\qquad
\phi_{t+1}'\in\arg\min_{\phi\in\cC}
Q_{\mathrm{Proj-Re}}(\phi).
$$
We consider their one-step estimation accuracy relative to the population target
$\Pi_{\cC}\mathbb E_t[Y_t]$,
where $\mathbb E_t$ denotes the conditional expectation of the random observation $Y_t$. Suppose that both methods start from the same feasible estimate $\phi_t=\phi_t'$, and use the same frozen target $Y_t$. We evaluate their estimation errors through
$$
L_{\mathrm{Re-Proj}}(Y_t):= \|\phi_{t+1}-\Pi_{\cC}\mathbb E_t[Y_t]\|^2,\qquad
L_{\mathrm{Proj-Re}}(Y_t):= \|\phi_{t+1}'-\Pi_{\cC}\mathbb E_t[Y_t]\|^2.
$$
Define $e_t := \phi_t-\Pi_{\cC}\mathbb E_t[Y_t]$ and $b_t := \E_t[\Pi_{\cC}Y_t]-\Pi_{\cC}\mathbb E_t[Y_t]$, let $\langle\cdot, \cdot\rangle$ denote the inner product associated with $\|\cdot\|$, the following decomposition holds for $L_{\mathrm{Proj-Re}}(Y_t)$:
$$
\E_t[L_{\mathrm{Proj-Re}}(Y_t)]
=(1-\alpha_t)^2\|e_t\|^2
+2\alpha_t(1-\alpha_t)\langle e_t,b_t\rangle
+\alpha_t^2\E_t\|\Pi_{\cC}Y_t-\Pi_{\cC}\mathbb E_t[Y_t]\|^2.
$$
For $\E_t[L_{\mathrm{Re-Proj}}(Y_t)]$ there are typically no closed form bias--variance expressions, but through the nonexpansiveness of projection we have 
$\|\phi_{t+1}-\Pi_{\cC}\E_t[Y_t]\|
\leq
\bigl\|(1-\alpha_t)(\phi_t-\Pi_{\cC}\E_t[Y_t])
+\alpha_t(Y_t-\E_t[Y_t])\bigr\|$, and consequently
\begin{equation}\label{eq:re_proj_eq}
\E_t[L_{\mathrm{Re-Proj}}(Y_t)]
\leq
(1-\alpha_t)^2\|e_t\|^2
+\alpha_t^2\E_t\|Y_t-\E_t[Y_t]\|^2.
\end{equation}
The difference between the conditional MSEs of $\phi_{t+1}$ and $\phi_{t+1}'$ is expressed as follows:
\begin{equation}\label{eq:projection_order_mse_comparison}
\begin{aligned}
&\E_t[L_{\mathrm{Re-Proj}}(Y_t)]
-\E_t[L_{\mathrm{Proj-Re}}(Y_t)]\\
&=
\alpha_t^2\Bigl(
\E_t\|Y_t-\Pi_\cC\E_t[Y_t]\|^2
-\E_t\|\Pi_{\cC}Y_t-\Pi_{\cC}\E_t[Y_t]\|^2
\Bigr) \\
&\quad +2\alpha_t(1-\alpha_t)\langle e_t,\E_t[Y_t] - \E_t[\Pi_\cC Y_t]\rangle\\
&\quad
-\E_t\|(1-\alpha_t)\phi_t+\alpha_tY_t-\phi_{t+1}\|^2
\\
&\quad
-2\E_t\Bigl[
\bigl\langle
(1-\alpha_t)\phi_t+\alpha_tY_t-\phi_{t+1},
\phi_{t+1}-\Pi_{\cC}\E_t[Y_t]
\bigr\rangle
\Bigr].
\end{aligned}
\end{equation}
The first term on the RHS of \eqref{eq:projection_order_mse_comparison} is nonnegative by the nonexpansiveness of projection. The remaining cross term depends on the alignment between the current estimation error $e_t$ and the expected projection residual $\E_t[Y_t-\Pi_{\cC}Y_t]$.  Thus, the relative performance of the two update rules depends not only on the sampling variability but also on the accuracy and direction of the current estimate $\phi_t$.

Two special cases are worth noting. When $\alpha_t=1$, the two
updates coincide exactly. When $Y_t$ is conditionally
deterministic, $b_t=0$ and the conditional variance term
in \eqref{eq:re_proj_eq}
vanishes. Consequently,
\[
\E_t[L_{\mathrm{Re-Proj}}(Y_t)]
\leq (1-\alpha_t)^2\|e_t\|^2=\E_t[L_{\mathrm{Proj-Re}}(Y_t)].
\]
In general stochastic settings, however, no uniform MSE ordering
between $\phi_{t+1}$ and $\phi'_{t+1}$ follows without additional
assumptions.

Despite the absence of a uniform MSE advantage, Re-Proj has an important benefit in preserving the original frozen-target fitting objective. Since $\phi_t-Y_t$ is an unbiased stochastic gradient of the population loss $\frac12\E_t\|\phi-Y_t\|^2$ evaluated at $\phi=\phi_t$, Re-Proj can be interpreted as a projected stochastic gradient update for the original frozen-target objective. In contrast, Proj-Re replaces $Y_t$ with $\Pi_{\cC}Y_t$, whose conditional expectation generally differs from $\Pi_{\cC}\E_t[Y_t]$.

\subsection{Avoiding Discretization}\label{apxsec:avoid_discretize}

When the spectral distance $\|\phi_\mu-\phi_\nu\|_\Lambda$
admits a closed form for the distributions involved, the
frequency discretization in Algorithms
\ref{alg:direct_spectral_td} can be avoided. Recall that
$\phi_{\btheta}=\sum_{m=1}^M\theta_m\phi_{\nu_m}$.
For any $\btheta\in\Delta_M$ and $\phi\in\mathfrak C$,
we have the following decomposition:
\begin{equation}\label{eq:exact_spectral_decomposition}
\|\phi_{\btheta}-\phi\|_\Lambda^2
=\sum_{m=1}^M\theta_m
\|\phi_{\nu_m}-\phi\|_\Lambda^2-\frac12\sum_{m,m'=1}^M
\theta_m\theta_{m'}
\|\phi_{\nu_m}-\phi_{\nu_{m'}}\|_\Lambda^2.
\end{equation}
Consequently, the projection step in Algorithm \ref{alg:direct_spectral_td} can be formulated as a convex quadratic program over $\Delta_M$,
whose coefficients depend only on pairwise spectral
distances between the reference distributions and their
shifted and discounted counterparts. In particular, computing the quantities of the form $\|\phi_{\nu_m}-\phi_{\nu_{m'}}\|_\Lambda^2$ and $\|\phi_{\nu_m}(\cdot)
-e^{\iu(\cdot)r}\phi_{\nu_{m'}}(\gamma\cdot)\|_\Lambda^2$
are sufficient for implementing the updates. And under the Cram\'er weighting, the two quantities
can be computed as
$$
\|\phi_{\nu_m}
-\phi_{\nu_{m'}}\|_\Lambda^2
=
\int_0^{\rbound}
\left\{
F_{\nu_m}(x)
-F_{\nu_{m'}}\left(x\right)
\right\}^2\,\td x,
$$
\[
\|\phi_{\nu_m}(\cdot)
-e^{\iu(\cdot)r}\phi_{\nu_{m'}}(\gamma\cdot)\|_\Lambda^2
=
\int_0^{\rbound}
\left\{
F_{\nu_m}(x)
-F_{\nu_{m'}}\left(\frac{x-r}{\gamma}\right)
\right\}^2\,\td x.
\]

Algorithm~\ref{alg:direct_spectral_td_exact} below provides
an implementation of Algorithm~\ref{alg:direct_spectral_td}
without frequency discretization.

\begin{algorithm}[t]
\caption{Spectral distributional TD without discretization}
\label{alg:direct_spectral_td_exact}
\begin{algorithmic}[1]
\Require Fixed policy $\pi$, discount factor $\gamma$,
reference distributions $\{\nu_m\}_{m=1}^M$,
spectral weighting $\Lambda$,
learning rates $\alpha_t\in(0,1]$,
and number of updates $T$.

\State Initialize $\Theta^{(0)}\in\Delta_M^{|\cS|}$.

\State Precompute
$\|\phi_{\nu_m}-\phi_{\nu_{m'}}\|_\Lambda^2$
for all $m,m'=1,\ldots,M$.

\For{$t=0,\ldots,T-1$}

    \State Observe $(s_t,a_t,r_t,s'_t)$
    with $a_t\sim\pi(\cdot\mid s_t)$.

    \State Update at the observed state:
    \begin{equation*}
    \begin{aligned}
    \btheta_{s_t}^{(t+1)}
    =\argmin_{\btheta\in\Delta_M}
    \Bigg\{
    &-\frac12
    \sum_{m,m'=1}^M
    \theta_m\theta_{m'}
    \|\phi_{\nu_m}-\phi_{\nu_{m'}}\|_\Lambda^2+(1-\alpha_t)
    \sum_{m,m'=1}^M
    \theta_m\theta_{s_t,m'}^{(t)}
    \|\phi_{\nu_m}-\phi_{\nu_{m'}}\|_\Lambda^2\\
    &\quad +\alpha_t
    \sum_{m,m'=1}^M
    \theta_m\theta_{s'_t,m'}^{(t)}
    \|\phi_{\nu_m}(\cdot)
    -e^{\iu(\cdot)r_t}
    \phi_{\nu_{m'}}(\gamma\cdot)\|_\Lambda^2
    \Bigg\}.
    \end{aligned}
    \end{equation*}

    \Statex \hspace{\algorithmicindent}
    Set $\btheta_s^{(t+1)}=\btheta_s^{(t)}$
    for every $s\ne s_t$.

\EndFor

\State \Return
$\widehat{\eta}_T[s]=\nu_{\btheta_s^{(T)}}$
and $\Phi_{\Theta^{(T)}}[s]=\phi_{\btheta_s^{(T)}}$
for $s\in\cS$.

\end{algorithmic}
\end{algorithm}

\section{Proofs}

\subsection{Proof of Theorem \ref{thm:finiteness_and_contraction}}\label{appdix:proof_of_finite_contraction}
We first observe that the conditions on $\Lambda$ in Assumption \ref{assump:spectral_norm_requirements} ensure that $\|\phi_\mu - \phi_\nu\|_\Lambda < \infty$ for any distributions $\mu$ and $\nu$ on $[0, \rbound]$. The key is that the finiteness of $\|\cdot\|_\Lambda$ is governed by the integrability of the weighted characteristic-function differences near $\omega = 0$ and as $\omega \to \infty$. Then we show the contraction property of the spectral Bellman operator $\cJ$. Together, these results complete the proof of Theorem \ref{thm:finiteness_and_contraction}.

\begin{lemma}\label{apx_lemma:norm_finite}
    For any probability distributions $\mu$ and $\nu$ on $[0, \rbound]$, if $\Lambda(\omega)$ is continuous and satisfies 
    \begin{equation}\label{eq:tail_and_head_integral}
        \int_{\omega = 0}^{\epsilon} \omega^2\Lambda(\omega)\td\omega < \infty,\qquad \int_{\omega = N}^{\infty} \Lambda(\omega)\td\omega < \infty,
    \end{equation}
    for some $\epsilon>0, N >0$, then the characteristic functions $\phi_\mu,\phi_\nu$ satisfy
$\|\phi_\mu-\phi_\nu\|_\Lambda<\infty.$ 
\end{lemma}

\begin{proof}
For any $\omega > 0, x\geq 0$, we have $
|e^{\iu\omega x}-1|
\leq
\omega x.$ Therefore,
$$
\begin{aligned}
|\phi_\mu(\omega)-\phi_\nu(\omega)|
&\leq
|\phi_\mu(\omega)-1|
+
|\phi_\nu(\omega)-1|\\
&\leq
\omega
\left(
\E_\mu[X]+\E_\nu[X]
\right)\\
&\leq
2\rbound \omega.
\end{aligned}
$$
On the other hand, since characteristic functions have magnitude at most one,
$|\phi_\mu(\omega)-\phi_\nu(\omega)|
\leq
2$
for every $\omega$. Without loss of generality, let $\epsilon < N$, then the following decomposition holds:
$$
\begin{aligned}
\|\phi_\mu-\phi_\nu\|_\Lambda^2
&=
\int_{\omega = 0}^{\epsilon}
|\phi_\mu(\omega)-\phi_\nu(\omega)|^2
\Lambda(\omega)\td\omega + \int_{\omega = \epsilon}^{N}
|\phi_\mu(\omega)-\phi_\nu(\omega)|^2
\Lambda(\omega)\td\omega +
\int_{\omega = N}^{\infty}
|\phi_\mu(\omega)-\phi_\nu(\omega)|^2
\Lambda(\omega)\td\omega\\
&\leq
4\widetilde{R}^2
\int_{\omega = 0}^{\epsilon}
\omega^2\Lambda(\omega)\td\omega
+
4(N-\epsilon) \sup_{\omega\in [\epsilon, N]} \{\Lambda(\omega)\} + 4\int_{\omega = N}^{\infty}
\Lambda(\omega)\td\omega.
\end{aligned}
$$
By the assumptions on $\Lambda$, all three terms are finite. Hence $\|\phi_\mu - \phi_\nu\|_\Lambda < \infty$ for every pair of admissible return distributions.
\end{proof}
Specifically, under Assumption \ref{assump:spectral_norm_requirements}, \eqref{eq:tail_and_head_integral} holds since $p < 3$ and $q > 1$. The next lemma establishes that $\cJ$ is a contraction. Before stating it, we write $\cJ$ in matrix form. For each action $a \in \cA$, define the transition matrix $P_a \in \bbR^{|\cS| \times |\cS|}$ and the diagonal matrix $D_a(\omega) \in \mathbb{C}^{|\cS| \times |\cS|}$ by
\begin{equation}\label{eq:define_basic_matrix}
P_a
:= \begin{bmatrix} 
\cP(1\mid 1, a) & \cdots & \cP(|\cS|\mid 1, a)\\ 
\cP(1\mid 2, a) & \cdots & \cP(|\cS|\mid 2, a)\\ 
\vdots & \ddots & \vdots\\ 
\cP(1\mid |\cS|, a) & \cdots &  \cP(|\cS|\mid |\cS|, a) \end{bmatrix},\quad D_a(\omega) := \mathrm{diag}\begin{pmatrix} \pi(a\mid 1)\psi_{1, a}(\omega) \\ \pi(a\mid 2)\psi_{2, a}(\omega) \\ \vdots \\ \pi(a\mid |\cS|)\psi_{|\cS|, a}(\omega) \end{pmatrix}.
\end{equation}
The spectral Bellman operator $\cJ$ has the following matrix representation: for any $\Phi \in \mathfrak{C}^{|\cS|}$,
\begin{equation}\label{eq:cJ_matrix_form}
(\cJ\Phi)(\omega)
=
\left(\sum_{a \in \cA} D_a(\omega) P_a \right)\Phi(\gamma\omega).
\end{equation}
This representation provides a convenient starting point for characterizing the contraction behavior of $\cJ$, as given in the following lemma. 

\begin{lemma}\label{apx_lemma:contraction}
    Under Assumption \ref{assump:spectral_norm_requirements}, $\kappa<1$ and any $\Phi,\Phi'\in\mathfrak{C}^{|\cS|}$ satisfies 
    $$
\triplenorm{\cJ\Phi-\cJ\Phi'}_{\Lambda,\blambda}
\leq
\kappa\,
\triplenorm{\Phi-\Phi'}_{\Lambda,\blambda}.
$$
\end{lemma}
\begin{proof}
By \eqref{eq:cJ_matrix_form}, define $A(\omega) := \sum_{a \in \cA} D_a(\omega) P_a $, then
$(\cJ\Phi-\cJ\Phi')(\omega)
=
A(\omega)\left(\Phi(\gamma \omega) - \Phi'(\gamma \omega)\right)$ and 
\begin{equation}\label{eq:contraction_norm_integral}
\triplenorm{\cJ\Phi-\cJ\Phi'}_{\Lambda,\blambda}^2
=
\int_{\omega=0}^{\infty}
\left\|W_{\lambda}^{1/2}A(\omega)\left(\Phi(\gamma \omega) - \Phi'(\gamma \omega)\right)\right\|^2
\Lambda(\omega)\td\omega.
\end{equation}
We take a deeper look into $A(\omega)$. For any vector $\bv$, use $\bv[s]$ to denote its $s$-th component. For each $s\in \cS$ and any $\bv\in \mathbb{C}^{|\cS|}$, we have
$$
|(A(\omega)\bv)[s]|= \left|
\sum_{a\in\cA}
\sum_{s'\in\cS}
\pi(a\mid s)
\cP(s'\mid s,a)
\psi_{s,a}(\omega)(\bv[s'])
\right|.
$$
Since $|\psi_{s,a}(\omega)|\leq1$ for each $s\in \cS, a\in \cA$, the following inequality holds immediately:
$$
|(A(\omega)\bv)[s]|\leq 
\sum_{a\in\cA}
\sum_{s'\in\cS}
\pi(a\mid s)
\cP(s'\mid s,a)\left|\bv[s']\right|=
\sum_{s'\in\cS}
P^\pi(s'\mid s)|\bv[s']|.
$$
Consequently, for any $W\in \bbR_+^{|\cS|\times |\cS|}$, the bound $\left|W A(\omega)\bv \right| \leq W P^\pi |\bv|$ holds componentwise. By the definition of the operator norm, we get:
\begin{equation}\label{eq:key_contraction_conversion}
\begin{aligned}
    \left\|W_\lambda^{1/2}
\bigl[(\cJ\Phi)(\omega)-(\cJ\Phi')(\omega)\bigr]\right\| & = \left\|W_{\lambda}^{1/2}A(\omega)\left(\Phi(\gamma \omega) - \Phi'(\gamma \omega)\right)\right\|\\
&\leq \left\|W_{\lambda}^{1/2} P^\pi \left|\Phi(\gamma \omega) - \Phi'(\gamma \omega)\right| \,\right\|\\
& \leq \left\|
W_\lambda^{1/2}
P^\pi
W_\lambda^{-1/2}
\right\|_{\mathrm{op}} \left\| W_\lambda^{1/2}\left(\Phi(\gamma \omega) - \Phi'(\gamma \omega)\right)\right\|.
\end{aligned}
\end{equation}
Plugging \eqref{eq:key_contraction_conversion} into \eqref{eq:contraction_norm_integral} and making the change of variables $u = \gamma \omega$ gives:
$$
\begin{aligned}
\triplenorm{\cJ\Phi-\cJ\Phi'}_{\Lambda,\blambda}^2
&\leq
\left\|
W_\lambda^{1/2}
P^\pi
W_\lambda^{-1/2}
\right\|_{\mathrm{op}}^2 \int_{\omega=0}^{\infty}
\left\|W_{\lambda}^{1/2}\left(\Phi(\gamma \omega) - \Phi'(\gamma \omega)\right)\right\|^2
\Lambda(\omega)\td\omega\\
&=\left\|
W_\lambda^{1/2}
P^\pi
W_\lambda^{-1/2}
\right\|_{\mathrm{op}}^2 \int_{\omega=0}^{\infty}
\left\|W_{\lambda}^{1/2}\left(\Phi(u) - \Phi'(u)\right)\right\|^2 \Lambda(u) \cdot \frac{\Lambda(u/\gamma)}{\gamma \Lambda(u)}\td u\\
&\leq \left\|
W_\lambda^{1/2}
P^\pi
W_\lambda^{-1/2}
\right\|_{\mathrm{op}}^2 \sup_{\omega > 0}\left\{
\frac{\Lambda(\omega)}
{\gamma\Lambda(\gamma\omega)}
\right\} \triplenorm{\Phi - \Phi'}_{\Lambda, \blambda}^2.
\end{aligned}
$$
Finally, we analyze the leading constant terms $\left\|
W_\lambda^{1/2}
P^\pi
W_\lambda^{-1/2}
\right\|_{\mathrm{op}}^2$ and $\sup_{\omega > 0}\left\{
\frac{\Lambda(\omega)}
{\gamma\Lambda(\gamma\omega)}
\right\}$ that are independent of $\Phi$ and $\Phi'$. By the form of $\Lambda(\omega)$ specified in Assumption \ref{assump:spectral_norm_requirements}, we have
$$
\sup_{\omega > 0}\left\{
\frac{\Lambda(\omega)}
{\gamma\Lambda(\gamma\omega)}
\right\} \leq \gamma^{\min\{p, q\} - 1}.
$$
Combining this bound with the assumption
$\left\|
W_\lambda^{1/2} P^\pi W_\lambda^{-1/2}
\right\|_{\mathrm{op}}^2
< \gamma^{1-\min\{p,q\}}$,
we conclude that $\triplenorm{\cJ\Phi-\cJ\Phi'}_{\Lambda,\blambda}
\leq
\kappa\,
\triplenorm{\Phi-\Phi'}_{\Lambda,\blambda}$ with
$\kappa :=
\gamma^{(\min\{p,q\}-1)/2}
\left\|
W_\lambda^{1/2} P^\pi W_\lambda^{-1/2}
\right\|_{\mathrm{op}} < 1$.
\end{proof}

\begin{proof}[Proof of Theorem \ref{thm:finiteness_and_contraction}]
    Combine Lemma \ref{apx_lemma:norm_finite} and Lemma \ref{apx_lemma:contraction}.
\end{proof}

Of the two terms in the expression for $\kappa$, the first term
$\gamma^{(\min\{p,q\}-1)/2}$ follows directly from the specified
form of $\Lambda$. The second term
$\left\|W_\lambda^{1/2} P^\pi W_\lambda^{-1/2}
\right\|_{\mathrm{op}}$
may benefit from a more interpretable characterization.
The following bound serves this purpose.
\begin{lemma}\label{lemma:additional_op_details}
For any $\blambda\in(0,\infty)^{|\cS|}$,
we have
\begin{equation}\label{eq:bounding_Wlambda_term}
1
\leq
\left\|
W_\lambda^{1/2} P^\pi W_\lambda^{-1/2}
\right\|_{\mathrm{op}}^2
\leq
\max_{s'\in\cS}
\frac{
\sum_{s\in\cS}\lambda_s P^\pi(s'\mid s)
}{
\lambda_{s'}
}.
\end{equation}
The first inequality holds with equality if and only if $\blambda$ is proportional to a
stationary distribution of $P^\pi$, in which case the second inequality also holds with equality.
\end{lemma}

\begin{proof}
By Jensen's inequality:
$$
\begin{aligned}
\left\|
W_\lambda^{1/2}
P^\pi
W_\lambda^{-1/2}
\right\|_{\mathrm{op}}^2 &= \sup_{\bv\neq 0}\frac{\left\|W_\lambda^{1/2}
P^\pi
W_\lambda^{-1/2} \bv\right\|^2}{\|\bv\|^2} = \sup_{\bv\neq 0}\frac{\left\|W_\lambda^{1/2}
P^\pi
\bv\right\|^2}{\left\|W_\lambda^{1/2}\bv\right\|^2} \\
& = \sup_{\bv\neq 0} \frac{\sum_{s=1}^{|\cS|} \lambda_s \left(\sum_{s'\in \cS}P^\pi(s' | s) v_{s'} \right)^2}{\sum_{s=1}^{|\cS|}\lambda_s v_s^2  } \quad\qquad (\text{write }\bv = [v_1, \ldots, v_{|\cS|}]^\top)\\
& \leq \sup_{\bv\neq 0} \frac{\sum_{s=1}^{|\cS|} \lambda_s \sum_{s'\in \cS}P^\pi(s' | s) v_{s'}^2}{\sum_{s=1}^{|\cS|}\lambda_s v_s^2  }= \sup_{\bv\neq 0} \frac{\sum_{s'=1}^{|\cS|} v_{s'}^2\cdot \left(\sum_{s\in \cS}P^\pi(s'|s)\lambda_{s} \right)}{\sum_{s=1}^{|\cS|}\lambda_s v_s^2  } \\
& \leq \max_{s'\in \cS} \frac{\sum_{s\in \cS}P^\pi(s'|s)\lambda_{s}}{\lambda_{s'}}.
\end{aligned}
$$
This proves the second inequality of \eqref{eq:bounding_Wlambda_term}. The first inequality holds by realizing:
$$
\left\|
W_\lambda^{1/2}
P^\pi
W_\lambda^{-1/2}
\right\|_{\mathrm{op}}^2 = \sup_{\bv\neq 0}\frac{\left\|W_\lambda^{1/2}
P^\pi
\bv\right\|^2}{\left\|W_\lambda^{1/2}\bv\right\|^2} \geq \frac{\left\|W_\lambda^{1/2}
P^\pi
\mathbf{1}_{|\cS|}\right\|^2}{\left\|W_\lambda^{1/2}\mathbf{1}_{|\cS|}\right\|^2} = 1.
$$

Let $\blambda^\pi$ denote the stationary distribution of $P^\pi$, i.e., $(P^\pi)^\top\blambda^\pi = \blambda^\pi$. When $\blambda$ is proportional to $\blambda^\pi$, we have $\sum_{s\in \cS}P^\pi(s'|s)\lambda_{s} \equiv \lambda_{s'}$ for all $s'\in \cS$, and both inequalities of \eqref{eq:bounding_Wlambda_term} hold with equality. On the other hand, if $\left\|
W_\lambda^{1/2}
P^\pi
W_\lambda^{-1/2}
\right\|_{\mathrm{op}} = 1$, then the symmetric matrix
$$
B := I - W_\lambda^{-1/2}
(P^\pi)^\top
W_\lambda
P^\pi
W_\lambda^{-1/2}
$$
is positive semidefinite and satisfies $\bv_\lambda^\top B \bv_\lambda = 0$, where $\bv_\lambda := \Big[\sqrt{\lambda_1}, \ldots, \sqrt{\lambda_{|\cS|}}\Big]^\top$. This implies $B \bv_\lambda = 0$ and consequently $\blambda = (P^\pi)^\top \blambda$, which establishes that $\blambda$ is proportional to a stationary distribution.
\end{proof}

\subsection{Proof of Proposition \ref{prop:s3:reference_accuracy}}\label{apxsec:proof_reference_family}
\begin{proof}[Proof of Proposition~\ref{prop:s3:reference_accuracy}]
Let $F_s^\pi$ be the CDF of $\eta^\pi[s]$. Under the Cram\'er
weighting, the squared spectral distance between two distributions
supported on $[0,\rbound]$ equals the squared $L^2$
distance between their CDFs.

\noindent\textbf{Categorical approximation.}
For $m=1,\ldots,M-1$, define
\[
I_m^{\mathrm D}=((m-1)h_{\mathrm D},mh_{\mathrm D}),
\qquad
\overline F_{s,m}
=\frac{1}{h_{\mathrm D}}\int_{I_m^{\mathrm D}}F_s^\pi(x)\,\td x.
\]
Every categorical CDF is constant on each $I_m^{\mathrm D}$.
The constant minimizing the squared error on this interval is
$\overline F_{s,m}$. Since $F_s^\pi$ is nondecreasing, $0\leq\overline F_{s,1}\leq\cdots\leq
\overline F_{s,M-1}\leq1.$ These constants therefore define a feasible categorical CDF.
Its atom weights are $\overline F_{s,1}$,
$\overline F_{s,m}-\overline F_{s,m-1}$ for
$2\leq m\leq M-1$, and $1-\overline F_{s,M-1}$.
Consequently,
\begin{equation}
\label{eq:apx:s3:categorical_cell_error}
\bigl(C_{\mathrm{proj}}^{\mathrm D}\bigr)^2
=\sum_{s\in\cS}\lambda_s\sum_{m=1}^{M-1}
\int_{I_m^{\mathrm D}}
|F_s^\pi(x)-\overline F_{s,m}|^2\,\td x.
\end{equation}
Let $c_m=(m-\tfrac12)h_{\mathrm D}$ be the midpoint of
$I_m^{\mathrm D}$. Absolute continuity of $f_s^\pi$ on the compact interval $[0,\rbound]$ implies that it is bounded and uniformly
continuous. So
\[
F_s^\pi(x)-F_s^\pi(c_m)-f_s^\pi(c_m)(x-c_m)
=\int_{c_m}^{x}\bigl(f_s^\pi(u)-f_s^\pi(c_m)\bigr)\,\td u
=o(h_{\mathrm D})
\]
uniformly over $m$ and $x\in I_m^{\mathrm D}$ as $M\to\infty$.
Averaging over the interval removes the linear term, giving
\[
F_s^\pi(x)-\overline F_{s,m}
=f_s^\pi(c_m)(x-c_m)+o(h_{\mathrm D}).
\]
Combined with
$\int_{I_m^{\mathrm D}}(x-c_m)^2\,\td x=h_{\mathrm D}^3/12$,
we obtain
\[
\int_{I_m^{\mathrm D}}|F_s^\pi(x)-\overline F_{s,m}|^2\,\td x
=\frac{h_{\mathrm D}^3}{12}|f_s^\pi(c_m)|^2
+o(h_{\mathrm D}^3),
\]
where the remainder is uniform over the intervals.
Substitution into \eqref{eq:apx:s3:categorical_cell_error} gives
\begin{align*}
\bigl(C_{\mathrm{proj}}^{\mathrm D}\bigr)^2
&=\frac{h_{\mathrm D}^2}{12}
\sum_{s\in\cS}\lambda_s
\sum_{m=1}^{M-1}h_{\mathrm D}|f_s^\pi(c_m)|^2
+o(h_{\mathrm D}^2)\\
&=\frac{h_{\mathrm D}^2}{12}
\sum_{s\in\cS}\lambda_s
\|f_s^\pi\|_{L^2((0,\rbound))}^2
+o(h_{\mathrm D}^2).
\end{align*}
Taking square roots gives
$$
C_{\mathrm{proj}}^{\mathrm D}
=\frac{h_{\mathrm D}}{2\sqrt{3}}
\left(\sum_{s\in\cS}\lambda_s
\|f_s^\pi\|_{L^2((0,\rbound))}^2\right)^{1/2}
+o(h_{\mathrm D}).
$$

\noindent\textbf{Uniform-bin approximation.}
Consider a specific choice of the weights
\[
\theta_{s,m}
=F_s^\pi(mh_{\mathrm U})-F_s^\pi((m-1)h_{\mathrm U}),
\qquad m=1,\ldots,M.
\]
They are nonnegative and sum to one, since the density assumption
gives $F_s^\pi(0)=0$ and $F_s^\pi(\rbound)=1$.
Let $F_{\mathrm U,s}$ be the CDF of the resulting uniform-bin
mixture. It is the piecewise-linear interpolant of $F_s^\pi$ at
the grid endpoints. On
$I_m^{\mathrm U}=((m-1)h_{\mathrm U},mh_{\mathrm U})$, its slope is
$h_{\mathrm U}^{-1}\int_{I_m^{\mathrm U}}f_s^\pi(u)\,\td u$.
Thus $F_s^\pi-F_{\mathrm U,s}$ vanishes at both endpoints of the
interval. The Poincar\'e inequality for a function vanishing at the
endpoints, followed by the Poincar\'e--Wirtinger inequality for a
function with zero interval mean, gives
\begin{align*}
\|F_s^\pi-F_{\mathrm U,s}\|_{L^2(I_m^{\mathrm U})}
\leq\frac{h_{\mathrm U}}{\pi}
\left\|f_s^\pi-
\frac{1}{h_{\mathrm U}}\int_{I_m^{\mathrm U}}f_s^\pi(u)\,\td u
\right\|_{L^2(I_m^{\mathrm U})}\leq\frac{h_{\mathrm U}^2}{\pi^2}
\|(f_s^\pi)'\|_{L^2(I_m^{\mathrm U})}.
\end{align*}
Both inequalities apply to absolutely continuous functions with square-integrable derivatives. The best approximation is no worse than this feasible interpolant.
Squaring the preceding bound and summing over intervals and states, then taking square roots, proves
$$
C_{\mathrm{proj}}^{\mathrm U}
\leq\frac{h_{\mathrm U}^2}{\pi^2}
\left(\sum_{s\in\cS}\lambda_s
\|(f_s^\pi)'\|_{L^2((0,\rbound))}^2\right)^{1/2}.
$$
\end{proof}
The regularity condition in Proposition~\ref{prop:s3:reference_accuracy} is stated in terms of the return densities, rather than the immediate
reward distributions. This can make it difficult to check whether the
condition holds without complex calculations. The following
corollary gives two sufficient conditions that can be checked directly
from the reward distributions.

\begin{corollary}
\label{cor:s3:reward_regularity}
Suppose that at least one of the following conditions holds:
\begin{enumerate}[(i)]
\item Every reward distribution $\cR(\cdot\mid s,a)$ admits a density
$f^R_{s,a}$ of bounded variation on $\mathbb R$. Define $B_R:=\max_{s\in\cS,a\in\cA}\|f^R_{s,a}\|_{L^2(\mathbb R)}$ and $V_R:=\max_{s\in\cS,a\in\cA}\operatorname{TV}(f^R_{s,a})$, where $\operatorname{TV}(f)$ is the total variation of the function
$f$, including any jumps at the endpoints of its support.

\item There exists a bounded random variable $\xi$ with
characteristic function $\phi_\xi$ such that $|\psi_{s,a}(\omega)|
\leq |\phi_\xi(\omega)|$ for all $(s,a)\in\cS\times\cA$ and $\omega\in\mathbb R$. Moreover, for i.i.d. copies $\xi_0,\xi_1,\ldots$ of $\xi$,
suppose that $\sum_{t=0}^\infty\gamma^t\xi_t$ admits a
density $g$ that is absolutely continuous on $\mathbb R$,
with $g'\in L^2(\mathbb R)$.
\end{enumerate}
Under either condition, every return distribution $\eta^\pi[s]$
admits a density $f_s^\pi$ satisfying the assumptions of
Proposition~\ref{prop:s3:reference_accuracy}. Moreover, the
uniform-bin projection error satisfies
\begin{align}
C_{\mathrm{proj}}^{\mathrm U}
&\leq \frac{h_{\mathrm U}^2}{\pi^2\sqrt\gamma}
\sqrt{\|\blambda\|_1}\,B_RV_R
&&\text{under (i)},\label{eq:s3:regularity_BV}\\
C_{\mathrm{proj}}^{\mathrm U}
&\leq \frac{h_{\mathrm U}^2}{\pi^2}
\sqrt{\|\blambda\|_1}\,\|g'\|_{L^2(\mathbb R)}
&&\text{under (ii)}.\label{eq:s3:regularity_common_noise}
\end{align}
\end{corollary}

\begin{proof}[Proof of Corollary~\ref{cor:s3:reward_regularity}]
We start by noticing that adding independent randomness does not increase the $L^2$ norm of a density's derivative: Let $X$ and $Z$ be
independent random variables, and suppose that $X$ admits a density $h$ that is absolutely continuous on $\mathbb R$, with
$h'\in L^2(\mathbb R)$. Then $X+Z$ has density
$u(x)=\E[h(x-Z)]$. For any $x<y$,
\[
u(y)-u(x)=\int_x^y\E[h'(v-Z)]\,\td v.
\]
It follows that $u$ is absolutely continuous and
$u'(x)=\E[h'(x-Z)]$ almost everywhere. By Jensen's inequality
and translation invariance of the $L^2$ norm,
\begin{equation}
\label{eq:apx:s3:convolution_derivative_contraction}
\|u'\|_{L^2(\mathbb R)}^2\leq\int_{\mathbb R}\E\bigl[|h'(x-Z)|^2\bigr] \,\td x =\|h'\|_{L^2(\mathbb R)}^2.
\end{equation}

\noindent\textbf{Condition (i).}
For each pair $(s',b)$, the density of a discounted reward
$\gamma R$ is $\frac1\gamma f^R_{s',b}(x/\gamma)$, and we have
$$
\left\|\frac1\gamma f^R_{s',b}(x/\gamma)\right\|_{L^2(\mathbb R)} = \frac1{\sqrt\gamma}\|f^R_{s',b}\|_{L^2(\mathbb R)}.
$$
For any compactly supported function $f$ of bounded variation and
$v\in L^2(\mathbb R)$, recall the standard inequality
\[
\int_{\mathbb R}|f(x+h)-f(x)|\,\td x
\leq |h|\operatorname{TV}(f).
\]
By Young's convolution inequality,
\begin{align*}
\left\|
\frac{(f*v)(\cdot+h)-(f*v)}{h}
\right\|_{L^2(\mathbb R)}
\leq
\frac{1}{|h|}
\|f(\cdot+h)-f\|_{L^1(\mathbb R)}
\|v\|_{L^2(\mathbb R)}\leq
\operatorname{TV}(f)\|v\|_{L^2(\mathbb R)}.
\end{align*}
Since $f*v$ is continuous, the difference-quotient
criterion implies that it is absolutely continuous, with
\[
\|(f*v)'\|_{L^2(\mathbb R)}
\leq\operatorname{TV}(f)\|v\|_{L^2(\mathbb R)}.
\]
Applying this inequality to the first two discounted rewards gives
\begin{equation}
\label{eq:apx:s3:two_reward_regularization}
\left\|
\left(f^R_{s,a}*\left(\frac1\gamma f^R_{s',b}(x/\gamma)\right)\right)'
\right\|_{L^2(\mathbb R)}
\leq
\frac{B_RV_R}{\sqrt\gamma}.
\end{equation}
Now consider the first two transitions of the MDP. Conditional
on the state-action sequence $(S_0,A_0,S_1,A_1,S_2)$, the
discounted return can be written as
\[
G(s)=R_0+\gamma R_1+\gamma^2G(S_2),
\]
where the three terms on the right are conditionally independent,
and $G(S_2)$ denotes the future return starting from time $2$.
The sum of the first two rewards has an absolutely continuous
density whose derivative satisfies
\eqref{eq:apx:s3:two_reward_regularization}. By
\eqref{eq:apx:s3:convolution_derivative_contraction}, adding the remaining discounted return does not increase this
derivative norm. Averaging over the state-action sequence therefore gives an absolutely continuous return density $f_s^\pi$ satisfying
\[
\|(f_s^\pi)'\|_{L^2(\mathbb R)}
\leq\frac{B_RV_R}{\sqrt\gamma},
\qquad s\in\cS.
\]
And \eqref{eq:s3:regularity_BV} follows by applying Proposition~\ref{prop:s3:reference_accuracy}.

\noindent\textbf{Condition (ii).}
By the spectral Bellman equation, for every $s\in\cS$
and $\omega\in\mathbb R$,
\begin{align*}
|\Phi^\pi[s](\omega)|
&\leq
\sum_{a\in\cA}\sum_{s'\in\cS}
\pi(a\mid s)P(s'\mid s,a)
|\psi_{s,a}(\omega)|
|\Phi^\pi[s'](\gamma\omega)|\\
&\leq
|\phi_\xi(\omega)|
\max_{s'\in\cS}|\Phi^\pi[s'](\gamma\omega)|.
\end{align*}
Applying this inequality recursively gives that, for every
integer $n\geq1$,
\[
|\Phi^\pi[s](\omega)|
\leq
\left(\prod_{t=0}^{n-1}
|\phi_\xi(\gamma^t\omega)|\right)
\max_{s'\in\cS}
|\Phi^\pi[s'](\gamma^n\omega)|.
\]
The last factor
converges to one, and the infinite product
is the absolute value of the characteristic function
of $\sum_{t=0}^\infty\gamma^t\xi_t$.
Consequently,
\[
|\Phi^\pi[s](\omega)|
\leq |\phi_g(\omega)|,
\qquad \forall \omega\in\mathbb R,
\]
where $\phi_g$ denotes the characteristic function
corresponding to the density $g$. Since $\xi$ is bounded, $g$ is compactly supported, therefore $g\in L^2(\mathbb R)$. By Plancherel's theorem,
$$
\int_{\mathbb R}(1+\omega^2)
|\Phi^\pi[s](\omega)|^2\,\td\omega
\leq
\int_{\mathbb R}(1+\omega^2)
|\phi_g(\omega)|^2\,\td\omega=
2\pi\left(
\|g\|_{L^2(\mathbb R)}^2
+\|g'\|_{L^2(\mathbb R)}^2
\right)
<\infty.
$$
The Fourier characterization of the Sobolev space
$H^1(\mathbb R)$ therefore implies that
$\eta^\pi[s]$ admits a density $f_s^\pi$ with
$(f_s^\pi)'\in L^2(\mathbb R)$.
Since the return distribution is compactly supported,
this density is also absolutely continuous on
$\mathbb R$, and Plancherel's theorem gives
\begin{align*}
\|(f_s^\pi)'\|_{L^2(\mathbb R)}^2
=\frac{1}{2\pi}
\int_{\mathbb R}
\omega^2|\Phi^\pi[s](\omega)|^2\,\td\omega\leq\frac{1}{2\pi}
\int_{\mathbb R}
\omega^2|\phi_g(\omega)|^2\,\td\omega=\|g'\|_{L^2(\mathbb R)}^2.
\end{align*}
Applying Proposition~\ref{prop:s3:reference_accuracy}
then gives \eqref{eq:s3:regularity_common_noise}.
\end{proof}

\subsection{Detailed Error Analysis for Section \ref{sec:offline_estimation}}\label{apx:pairwise_error_analysis}
This section provides a systematic analysis of the six pairwise errors among $\Phi^\pi$, $\Phi_{\Theta^*}$, $\Phi_{\tTheta}$, and $\Phi_{\hTheta}$ introduced in Section~\ref{sec:offline_estimation}. The figure below illustrates the structure of the analysis, with each directed edge corresponding to a pairwise error bound established by the indicated lemma. Throughout this section we work under Assumption \ref{assump:spectral_norm_requirements}.

\begin{figure}[htbp]
\centering
\begin{tikzpicture}[
    >=Latex,
    every node/.style={font=\small},
    edge/.style={->, thick},
    lab/.style={
        font=\footnotesize,
        fill=white,
        inner sep=2pt
    }
]

% Four vertices of the trapezoid
\node (pi)     at (0,0)   {$\Phi^\pi$};
\node (oracle) at (2,2.2) {$\Phi_{\Theta^*}$};
\node (tilde)  at (6,2.2) {$\Phi_{\tTheta}$};
\node (hat)    at (8,0)   {$\Phi_{\hTheta}$};

% Three upper edges
\draw[edge] (pi) -- node[lab, left] {Lemma \ref{apx_lemma:error_theta_star}} (oracle);

\draw[edge] (oracle) -- node[lab, above] {Lemma \ref{apx_lemma:error_tTheta}} (tilde);

\draw[edge] (tilde) -- node[lab, right] {Lemma \ref{apx_lemma:error_discretization}} (hat);

% Two diagonals
\draw[edge] (pi) -- 
    node[lab, pos=0.32, below] {Lemma \ref{apx_lemma:error_offline_total}} (tilde);

\draw[edge] (oracle) -- 
    node[lab, pos=0.68, below] {Lemma \ref{apx_lemma:error_combined}} (hat);

% Bottom long edge
\draw[edge] (pi) -- 
    node[lab, below] {Lemma \ref{apx_lemma:error_practical_total}} (hat);

\end{tikzpicture}
%\caption{Roadmap of the pairwise error analysis.}
\end{figure}

Before presenting the main results, we show a useful structural property of the objective functions considered in this section. Most of these objectives are convex in $\Theta$, and their minimization over $\Theta\in\Delta_M^{|\cS|}$ can be formulated as convex quadratic programs. This structure facilitates both theoretical analysis and numerical computation.

\begin{lemma}\label{lem:convex_objectives}
The objective function: $
\triplenorm{\Phi_\Theta-\Phi^\pi}_{\Lambda,\blambda}^2$, $\triplenorm{\cJ\Phi_\Theta-\Phi_\Theta}_{\Lambda,\blambda}^2$, $\triplenorm{\hcJ\Phi_\Theta-\Phi_\Theta}_{\Lambda,\blambda}^2$ and $\triplenorm{\hcJ\Phi_\Theta-\Phi_\Theta}_{\hLambda,\blambda}^2$ are all convex quadratic functions of $\Theta$.
\end{lemma}

\begin{proof}
For any $\Theta,\Theta'\in\Delta_M^{|\cS|}$ and $t\in[0,1]$,
$\Phi_{t\Theta+(1-t)\Theta'}
=t\Phi_\Theta+(1-t)\Phi_{\Theta'}$, thus $\Phi_\Theta$ is linear in $\Theta$. Also recall from \eqref{eq:spectral_Bellman_J} and \eqref{eq:cJ_hat} that both $\cJ$ and $\hcJ$ are linear operators. Thus, the expressions inside all four objectives are affine in $\Theta$. 

Next, each objective is a quadratic function of $\Theta$, since its argument is affine in $\Theta$, and $\triplenorm{\cdot}_{\Lambda, \blambda}^2$, $\triplenorm{\cdot}_{\hLambda, \blambda}^2$ are nonnegative quadratic forms.

Finally, the feasible set $\Delta_M^{|\cS|}$ is defined by linear equality and inequality constraints. Thus each optimization problem can be formulated as a convex quadratic program.

\end{proof}

Define 
$$
C_{\mathrm{proj}} := \min_{\Theta\in \Delta_M^{|\cS|}} \triplenorm{\Phi_{\Theta} - \Phi^\pi}_{\Lambda, \blambda},\qquad C_{\mathrm{Bell}} := \min_{\Theta\in \Delta_M^{|\cS|}} \triplenorm{\cJ\Phi_{\Theta} - \Phi_{\Theta}}_{\Lambda, \blambda}.
$$ 
The following lemma bounds the approximation error between $\Phi_{\Theta^*}$ and $\Phi^\pi$.

\begin{lemma}\label{apx_lemma:error_theta_star}
    We have $(1-\kappa) C_{\mathrm{proj}} \leq C_{\mathrm{Bell}} \leq (1+\kappa) C_{\mathrm{proj}} $, and
    $$\triplenorm{\Phi_{\Theta^*} - \Phi^\pi}_{\Lambda, \blambda}\leq \min\left\{\frac{C_{\mathrm{Bell}}}{1-\kappa}, \frac{1+\kappa^2}{1-\kappa^2}C_{\mathrm{proj}}   \right\}.
    $$
\end{lemma}

\begin{proof}
Since $\cJ\Phi^\pi=\Phi^\pi$ and $\cJ$ is a $\kappa$-contraction, for any $\Theta\in\Delta_M^{|\cS|}$, the triangle inequality gives
\begin{equation}\label{eq:residual_to_error}
(1-\kappa)\triplenorm{\Phi_\Theta-\Phi^\pi}_{\Lambda,\blambda}\leq \triplenorm{\cJ\Phi_\Theta-\Phi_\Theta}_{\Lambda,\blambda}\leq (1+\kappa)\triplenorm{\Phi_\Theta-\Phi^\pi}_{\Lambda,\blambda}.
\end{equation}
Taking the minimum over $\Theta\in\Delta_M^{|\cS|}$ yields
$(1-\kappa)C_{\mathrm{proj}}
\leq C_{\mathrm{Bell}}
\leq (1+\kappa)C_{\mathrm{proj}}.$ In particular, since $\Theta^*$ minimizes the population Bellman residual, we have
$$
\triplenorm{\Phi_{\Theta^*}-\Phi^\pi}_{\Lambda,\blambda}
\leq \frac{C_{\mathrm{Bell}}}{1-\kappa}.
$$

The second bound follows from Lemma \ref{technical_lemma:proj_vs_res} in Appendix \ref{apx:technical_tool}. Specifically, we work in the weighted $L^2$ Hilbert space
\begin{equation}\label{eq:hilbert_specification}
\mathcal H_{\Lambda,\blambda}
:=
\left\{
f:(0,\infty)\to\mathbb C^{|\cS|}
\;\middle|\;
f\text{ is measurable},\;
\sum_{s\in\cS}\lambda_s
\int_0^\infty |f[s](\omega)|^2\Lambda(\omega)d\omega
<\infty
\right\},
\end{equation}
equipped with the norm $\triplenorm{\cdot}_{\Lambda,\blambda}$. Replace $\mathcal C$ and $A$ in the lemma with
$\mathcal C=\big\{\Phi_\Theta-\Phi^\pi:\Theta\in\Delta_M^{|\cS|}\big\}$ and $A=\cJ$. Then the set $\mathcal C$ is closed and convex, since $\Delta_M^{|\cS|}$ is compact and convex, and $\Phi_\Theta$ depends linearly on $\Theta$. The contraction property of $\cJ$ gives $\|\cJ\|_{\mathrm{op}}\leq\kappa<1$ on this Hilbert space. Applying Lemma \ref{technical_lemma:proj_vs_res} therefore yields
$$
\triplenorm{\Phi_{\Theta^*}-\Phi^\pi}_{\Lambda,\blambda}
\leq
\frac{1+\|\cJ\|_{\mathrm{op}}^2}{1-\|\cJ\|_{\mathrm{op}}^2}C_{\mathrm{proj}}
\leq
\frac{1+\kappa^2}{1-\kappa^2}C_{\mathrm{proj}}.
$$

\end{proof}

The two constants $C_{\mathrm{proj}}$ and $C_{\mathrm{Bell}}$ appearing in Lemma \ref{apx_lemma:error_theta_star} can be explicitly upper-bounded in many practical settings, even though $\Phi^\pi$ and $\cJ$ are typically unknown. For example, suppose prior knowledge of the MDP allows us to identify a function class $\mathcal{C}_{\Phi}$ containing $\Phi^\pi$. Then 
$$
C_{\mathrm{proj}} \leq \sup_{\Phi\in \mathcal{C}_{\Phi}} \min_{\Theta\in \Delta_M^{|\cS|}} \triplenorm{\Phi_{\Theta} - \Phi}_{\Lambda, \blambda}.
$$ 
Similarly, if the true Bellman operator $\cJ$ is known to belong to a class $\mathcal{C}_{\cJ}$, we have
$$
C_{\mathrm{Bell}} \leq \sup_{\cJ\in \mathcal{C}_{\cJ}} \min_{\Theta\in \Delta_M^{|\cS|}} \triplenorm{\cJ\Phi_{\Theta} - \Phi_{\Theta}}_{\Lambda, \blambda}.
$$ 
Depending on the structure of these classes, the resulting bounds may be explicitly evaluated to determine which approximation guarantee is tighter. Since such evaluations are problem-dependent and largely separate from our main analysis of estimation error, we retain $C_{\mathrm{proj}}$ and $C_{\mathrm{Bell}}$ as abstract constants throughout the general theory.

The next lemma bounds the stochastic error between $\Phi_{\tTheta}$ and $\Phi_{\Theta^*}$. Define the dictionary diameter
$\delta_\phi
:=\max_{1\leq m,m'\leq M}
\big\|\phi_{\nu_m}-\phi_{\nu_{m'}}\big\|_{\Lambda}$ and the dictionary separation constant
$$
\delta_\nu
:= \min \Bigg\{
\left\|\sum_{m=1}^M v_m\phi_{\nu_m}\right\|_{\Lambda}
:
\bv\in\bbR^M,\;
\sum_{m=1}^M v_m=0,\;
\|\bv\|_1=1
\Bigg\},
$$ 
%which characterizes the minimum spectral separation induced by a unit $\ell_1$ perturbation of the mixture weights. 
Let $\lambda_{\min}:=\min_{s\in\cS}\lambda_s$. Using these constants, we quantify the estimation error in the MDP components by
$$
\widehat C_{\mathrm{MDP}}
:=\Bigg(\sum_{s\in\cS}\lambda_s\Bigg[
\sum_{a\in\cA}\pi(a\mid s)\Bigg(
\|\widehat\psi_{s,a}-\psi_{s,a}\|_\Lambda
+\frac{\gamma_\Lambda\delta_\phi}{2}
\|\widehat P(\cdot\mid s,a)-P(\cdot\mid s,a)\|_1
\Bigg)\Bigg]^2\Bigg)^{1/2}.
$$
Here $\|\cdot\|_1$ denotes the $\ell_1$ norm on the corresponding Euclidean space.

\begin{lemma}\label{apx_lemma:error_tTheta}
We have $\delta_\nu>0$ and
$$
\triplenorm{\Phi_{\tTheta}-\Phi_{\Theta^*}}_{\Lambda,\blambda}
\leq
\frac{\widehat C_{\mathrm{MDP}}}{1-\kappa}
\left(
1+\frac{C_{\mathrm{Bell}}+\widehat C_{\mathrm{MDP}}}
{\delta_\nu\sqrt{\lambda_{\min}}(1-\gamma_\Lambda)}
\right).
$$
\end{lemma}

\begin{proof}
We first verify that $\delta_\nu>0$. For any $\bv\in\bbR^M$ with $\sum_{m=1}^M v_m=0$, we can write
$\sum_{m=1}^M v_m\phi_{\nu_m}
=\sum_{m=1}^M v_m(\phi_{\nu_m}-1)$,
which has finite spectral norm by Theorem \ref{thm:finiteness_and_contraction}. If this norm is zero, continuity and conjugate symmetry imply that $\sum_{m=1}^M v_m\phi_{\nu_m}$ vanishes on $\bbR$. By the uniqueness of Fourier transforms of finite signed measures and the linear independence of $\nu_1,\ldots,\nu_M$, this is possible only if $\bv=0$. Since the zero-sum $\ell_1$ unit sphere is compact, $\delta_\nu>0$. Consequently, for any $\Theta,\Theta'\in\Delta_M^{|\cS|}$,
$$
\triplenorm{\Phi_\Theta-\Phi_{\Theta'}}_{\Lambda,\blambda}^2
\geq \delta_\nu^2\sum_{s\in\cS}\lambda_s
\|\btheta_s-\btheta_s'\|_1^2.
$$
The proof proceeds as follows. We first show that
$\cC:=\big\{(\cJ-I)\Phi_\Theta:
\Theta\in\Delta_M^{|\cS|}\big\}$
is a finite-dimensional convex subset of the weighted Hilbert space $\cH_{\Lambda,\blambda}$ defined in \eqref{eq:hilbert_specification}, and that the population objective is strongly convex over $\cC$. We then derive a bound on the difference between the directional derivatives of the population and estimated objectives. This verifies the condition of Lemma \ref{technical_lemma:minimizer_stability}(2), which directly bounds the distance between the two minimizers in the residual space. Finally, the contraction property of $\cJ$ allows us to translate this residual-space bound into the desired stochastic error bound.

\medskip

\noindent\textbf{Step 1:}
Consider the feasible residual set
$\mathcal C
:=\big\{(\cJ-I)\Phi_\Theta:
\Theta\in\Delta_M^{|\cS|}\big\}
\subseteq\mathcal H_{\Lambda,\blambda}$, where we regard $\mathcal H_{\Lambda,\blambda}$ as a real Hilbert space equipped with the real part of the complex inner product associated with $\triplenorm{\cdot}_{\Lambda,\blambda}$. Since the mixture representation is affine in $\Theta$, $\mathcal C$ is a compact convex set contained in a finite-dimensional affine subspace. Moreover, the contraction property of $\cJ$ and the dictionary separation bound imply that, for any $\Theta,\Theta'\in\Delta_M^{|\cS|}$,
\begin{equation}\label{eq:contraction_improve}
\begin{aligned}
\triplenorm{(\cJ-I)(\Phi_\Theta-\Phi_{\Theta'})}_{\Lambda,\blambda} & \geq \sqrt{\lambda_{\mathrm{min}}}\left(1-\gamma_\Lambda\right) \max_{s\in \cS} \big\|\Phi_\Theta[s] - \Phi_{\Theta'}[s]\big\|_\Lambda\\
&\geq \delta_\nu \sqrt{\lambda_{\mathrm{min}}}(1-\gamma_\Lambda) \max_{s\in \cS} \|\btheta_s - \btheta'_s\|_1.
\end{aligned}
\end{equation}
Thus, the mapping $\Theta\mapsto(\cJ-I)\Phi_\Theta$ is injective, so each element of $\mathcal C$ uniquely determines its corresponding mixture parameter.

We can therefore define the population and estimated objectives on $\mathcal C$ by
$$
\begin{aligned}
L\big((\cJ-I)\Phi_\Theta\big)
&:=\frac12\triplenorm{(\cJ-I)\Phi_\Theta}_{\Lambda,\blambda}^2,\\
L'\big((\cJ-I)\Phi_\Theta\big)
&:=\frac12\triplenorm{(\hcJ-I)\Phi_\Theta}_{\Lambda,\blambda}^2.
\end{aligned}
$$
Both objectives admit continuously differentiable extensions to the affine hull of $\mathcal C$, and their minimizers over $\mathcal C$ correspond to $\Theta^*$ and $\tTheta$, respectively. In particular, the population objective takes the simple form
$L(u)=\frac12\triplenorm{u}_{\Lambda,\blambda}^2$,
which is $1$-strongly convex on $\mathcal C$. Indeed, for any $u,v\in\mathcal C$ and $t\in[0,1]$,
$$
L((1-t)u+tv)
=(1-t)L(u)+tL(v)
-\frac{t(1-t)}{2}
\triplenorm{u-v}_{\Lambda,\blambda}^2.
$$

\noindent\textbf{Step 2:}
To control the derivatives, we begin with the perturbation of the Bellman operator itself. For any $\Theta\in\Delta_M^{|\cS|}$ and $s\in\cS$, the definitions of $\cJ$ and $\hcJ$ give
$$
\begin{aligned}
\big((\hcJ-\cJ)\Phi_\Theta\big)[s](\omega)&=\sum_{a\in\cA}\pi(a\mid s)\Bigg[
\big(\widehat\psi_{s,a}(\omega)-\psi_{s,a}(\omega)\big)
\sum_{s'\in\cS}P(s'\mid s,a)\Phi_\Theta[s'](\gamma\omega)\\
&\qquad\qquad\quad+
\widehat\psi_{s,a}(\omega)
\sum_{s'\in\cS}\big(\widehat P(s'\mid s,a)-P(s'\mid s,a)\big)
\Phi_\Theta[s'](\gamma\omega)\Bigg].
\end{aligned}
$$
The first term inside the brackets has $\Lambda$-norm at most $\|\widehat\psi_{s,a}-\psi_{s,a}\|_\Lambda$, since $|\Phi_\Theta[s'](\omega)|\leq1$ and $P(\cdot\mid s,a)$ is a probability distribution. For the second term, observe that
$\sum_{s'\in\cS}(\widehat P-P)(s'\mid s,a)=0$.
The positive and negative parts of these coefficients therefore have equal total mass, namely
$\|\widehat P(\cdot\mid s,a)-P(\cdot\mid s,a)\|_1/2$.
After normalization, each part is a convex combination of the functions $\phi_{\nu_m}(\gamma\cdot)$, and $\big\|\phi_{\nu_m}(\gamma\cdot)-\phi_{\nu_{m'}}(\gamma\cdot)\big\|_{\Lambda} \leq \gamma_\Lambda \delta_\phi$. Hence,
$$
\left\|\sum_{s'\in\cS}(\widehat P-P)(s'\mid s,a)
\Phi_\Theta[s'](\gamma\cdot)\right\|_\Lambda\leq\frac{\gamma_\Lambda\delta_\phi}2
\|\widehat P(\cdot\mid s,a)-P(\cdot\mid s,a)\|_1.
$$
Since $|\widehat\psi_{s,a}(\omega)|\leq1$, the triangle inequality now yields
$$
\|\big((\hcJ-\cJ)\Phi_\Theta\big)[s]\|_\Lambda\leq\sum_{a\in\cA}\pi(a\mid s)\Bigg(
\|\widehat\psi_{s,a}-\psi_{s,a}\|_\Lambda
+\frac{\gamma_\Lambda\delta_\phi}2
\|\widehat P(\cdot\mid s,a)-P(\cdot\mid s,a)\|_1
\Bigg).
$$
Squaring and summing over states with weights $\lambda_s$ gives the uniform perturbation bound
\begin{equation}\label{eq:uniform_mdp_perturbation}
\max_{\Theta\in\Delta_M^{|\cS|}}
\triplenorm{(\hcJ-\cJ)\Phi_\Theta}_{\Lambda,\blambda}
\leq\widehat C_{\mathrm{MDP}}.
\end{equation}

The difference between the directional derivatives of the population and estimated objectives, evaluated at $u = (\cJ-I)\Phi_{\tTheta}$ along the direction $(\cJ-I)(\Phi_{\tTheta}-\Phi_{\Theta^*})$, takes the following form:
$$
\begin{aligned}
&\big\langle\nabla L(u)-\nabla L'(u),
(\cJ-I)(\Phi_{\tTheta}-\Phi_{\Theta^*})\big\rangle\\
&=\big\langle(\cJ-I)\Phi_{\tTheta},
(\cJ-I)(\Phi_{\tTheta}-\Phi_{\Theta^*})\big\rangle - \big\langle(\hcJ-I)\Phi_{\tTheta},
(\hcJ-I)(\Phi_{\tTheta}-\Phi_{\Theta^*})\big\rangle\\
&=-\big\langle(\hcJ-\cJ)\Phi_{\tTheta},
(\cJ-I)(\Phi_{\tTheta}-\Phi_{\Theta^*})\big\rangle-\big\langle(\hcJ-I)\Phi_{\tTheta},
(\hcJ-\cJ)(\Phi_{\tTheta}-\Phi_{\Theta^*})\big\rangle\\
&\leq
\Ltriplenorm{(\hcJ-\cJ)\Phi_{\tTheta}}
\Ltriplenorm{(\cJ-I)(\Phi_{\tTheta}-\Phi_{\Theta^*})}+
\Ltriplenorm{(\hcJ-\cJ)(\Phi_{\tTheta}-\Phi_{\Theta^*})}
\Ltriplenorm{(\hcJ-I)\Phi_{\tTheta}}.
\end{aligned}
$$
An immediate bound for
$\Ltriplenorm{(\hcJ-I)\Phi_{\tTheta}}$
follows from the optimality of $\tTheta$:
$$
\begin{aligned}
\Ltriplenorm{(\hcJ-I)\Phi_{\tTheta}}\leq \Ltriplenorm{(\hcJ-I)\Phi_{\Theta^*}}\leq \Ltriplenorm{(\cJ-I)\Phi_{\Theta^*}}
+\Ltriplenorm{(\hcJ-\cJ)\Phi_{\Theta^*}}\leq C_{\mathrm{Bell}}+\widehat C_{\mathrm{MDP}}.
\end{aligned}
$$

It remains to show that
$\Ltriplenorm{(\hcJ-\cJ)(\Phi_{\tTheta}-\Phi_{\Theta^*})}$
can be bounded by a constant multiple of
$\Ltriplenorm{(\cJ-I)(\Phi_{\tTheta}-\Phi_{\Theta^*})}$.
To this end, we first control the former in terms of the maximum statewise $\ell_1$ distance between the corresponding mixture parameters. We then use the dictionary separation bound from \textbf{Step 1} to relate this parameter distance to the population Bellman residual difference.

Observe that for any $\bv\in\bbR^M$ satisfying $\sum_{m=1}^M v_m=0$ and $\|\bv\|_1\leq 2$, there exist $\btheta^\dagger,\btheta^{\ddagger}\in\Delta_M$ such that $\bv=\btheta^\dagger-\btheta^{\ddagger}$. Indeed, the positive and negative parts of $\bv$ have equal total mass $\|\bv\|_1/2\leq 1$, and adding the same nonnegative vector of total mass $1-\|\bv\|_1/2$ to both yields the desired pair. Now, for any distinct $\Theta,\Theta'\in\Delta_M^{|\cS|}$, let
$\alpha:=\frac12\max_{s\in\cS}\|\btheta_s-\btheta_s'\|_1>0$.
For each $s\in\cS$, the vector $(\btheta_s-\btheta_s')/\alpha$ has zero sum and $\ell_1$ norm at most $2$. By the preceding observation, we can construct $\btheta_s^\dagger,\btheta_s^{\ddagger}\in\Delta_M$ such that
$\btheta_s^\dagger-\btheta_s^{\ddagger}
=\frac{\btheta_s-\btheta_s'}{\alpha}$.
Collecting these vectors into $\Theta^\dagger,\Theta^{\ddagger}\in\Delta_M^{|\cS|}$ and using the linearity of the mixture representation gives
$\Phi_\Theta-\Phi_{\Theta'}
=\alpha(\Phi_{\Theta^\dagger}-\Phi_{\Theta^{\ddagger}})$.
Consequently,
$$
\begin{aligned}
\Ltriplenorm{(\hcJ-\cJ)(\Phi_\Theta-\Phi_{\Theta'})}&=\alpha\Ltriplenorm{(\hcJ-\cJ)
(\Phi_{\Theta^\dagger}-\Phi_{\Theta^{\ddagger}})}\\
&\leq 2\alpha\widehat C_{\mathrm{MDP}}=\widehat C_{\mathrm{MDP}}
\max_{s\in\cS}\|\btheta_s-\btheta_s'\|_1\\
&\leq
\frac{\widehat C_{\mathrm{MDP}}}
{\delta_\nu\sqrt{\lambda_{\min}}(1-\gamma_\Lambda)}
\Ltriplenorm{(\cJ-I)(\Phi_\Theta-\Phi_{\Theta'})},
\end{aligned}
$$
where the last inequality follows from \eqref{eq:contraction_improve}. 

\medskip
\noindent\textbf{Step 3:}
Combining the preceding bounds on the two terms in the directional derivative difference yields
$$
\begin{aligned}
&\big\langle\nabla L(u)-\nabla L'(u),
(\cJ-I)(\Phi_{\tTheta}-\Phi_{\Theta^*})\big\rangle\\
&\quad\leq
\widehat C_{\mathrm{MDP}}
\left(
1+\frac{C_{\mathrm{Bell}}+\widehat C_{\mathrm{MDP}}}
{\delta_\nu\sqrt{\lambda_{\min}}(1-\gamma_\Lambda)}
\right)
\Ltriplenorm{(\cJ-I)(\Phi_{\tTheta}-\Phi_{\Theta^*})}.
\end{aligned}
$$
Since $L$ is $1$-strongly convex on $\mathcal C$, Lemma \ref{technical_lemma:minimizer_stability}(2) applies and gives
$$
\Ltriplenorm{(\cJ-I)(\Phi_{\tTheta}-\Phi_{\Theta^*})}
\leq
\widehat C_{\mathrm{MDP}}
\left(
1+\frac{C_{\mathrm{Bell}}+\widehat C_{\mathrm{MDP}}}
{\delta_\nu\sqrt{\lambda_{\min}}(1-\gamma_\Lambda)}
\right).
$$
Finally, the contraction property of $\cJ$ implies
$$
\triplenorm{\Phi_{\tTheta}-\Phi_{\Theta^*}}_{\Lambda,\blambda}\leq
\frac{1}{1-\kappa}
\Ltriplenorm{(\cJ-I)(\Phi_{\tTheta}-\Phi_{\Theta^*})}\leq
\frac{\widehat C_{\mathrm{MDP}}}{1-\kappa}
\left(
1+\frac{C_{\mathrm{Bell}}+\widehat C_{\mathrm{MDP}}}
{\delta_\nu\sqrt{\lambda_{\min}}(1-\gamma_\Lambda)}
\right),
$$
which finishes the proof.
\end{proof}

Lemma \ref{apx_lemma:error_tTheta} shows that the stochastic error depends linearly on the MDP component estimation error $\widehat C_{\mathrm{MDP}}$, even when the approximation error $C_{\mathrm{Bell}}$ is nonzero. The bound also highlights the role of the dictionary separation constant $\delta_\nu$: a smaller $\delta_\nu$ indicates that distinct mixture weights may induce similar characteristic functions and make the estimator more sensitive to errors in the estimated MDP components. Since $\widehat C_{\mathrm{MDP}}$ explicitly captures errors in both the transition probabilities and reward distributions, the result applies to different estimation procedures without imposing a particular sampling scheme. In particular, for a fixed approximation family and weighting scheme, the stochastic error converges to zero at rate $O(\widehat C_{\mathrm{MDP}})$ as the estimated MDP components approach the truth.

We next turn to the discretization error induced by approximating the continuous spectral norm using finitely many probing frequencies. Define
$$
\delta_{\hcJ, \hLambda}
:=\sup_{\Theta\in \Delta_M^{|\cS|}} \Big|\,\triplenorm{(\hcJ - I)\Phi_\Theta}_{\hLambda, \blambda}^2 - \triplenorm{(\hcJ - I)\Phi_\Theta}_{\Lambda, \blambda}^2 \Big|
$$
which measures the maximum quadrature error in the squared
continuous residual objective
$\triplenorm{(\hcJ-I)\Phi_\Theta}_{\Lambda,\blambda}^{2}$
over the feasible mixture parameters. Also define
$$
c_0:=\left(1-\gamma_\Lambda\right)
\sqrt{\frac{\lambda_{\min}}{\|\blambda\|_1}}.
$$
The following lemma bounds the discretization error between $\Phi_{\hTheta}$ and $\Phi_{\tTheta}$.

\begin{lemma}\label{apx_lemma:error_discretization}
We have
$$
\triplenorm{\Phi_{\hTheta}-\Phi_{\tTheta}}_{\Lambda,\blambda}
\leq\min\left\{
\frac{5\delta_{\hcJ, \hLambda}}
{2c_0^2\delta_\nu \sqrt{\|\blambda\|_1}}, \;
\frac{\sqrt{2\delta_{\hcJ, \hLambda}}}{c_0}
\right\}.
$$
\end{lemma}

\begin{proof}
The proof follows the same minimizer-stability argument as Lemma \ref{apx_lemma:error_tTheta}. We first verify that the estimated Bellman residual provides a stable parametrization of the feasible set. We then use the quadratic structure of the residual objectives to bound their directional derivative difference, which allows us to apply Lemma \ref{technical_lemma:minimizer_stability}(2).

\medskip

\noindent\textbf{Step 1:}
We begin by showing that for any $\Theta,\Theta'\in\Delta_M^{|\cS|}$,
\begin{equation}\label{eq:estimated_residual_stability}
\triplenorm{(\hcJ-I)(\Phi_\Theta-\Phi_{\Theta'})}_{\Lambda,\blambda}
\geq c_0\triplenorm{\Phi_\Theta-\Phi_{\Theta'}}_{\Lambda,\blambda}.
\end{equation}
To see this, the same frequency-rescaling calculation as in the proof of Lemma \ref{apx_lemma:contraction} gives, for each $s\in\cS$,
$$
\begin{aligned}
\|\big(\hcJ(\Phi_\Theta-\Phi_{\Theta'})\big)[s]\|_\Lambda&\leq
\sum_{a\in\cA}\pi(a\mid s)
\sum_{s'\in\cS}\widehat P(s'\mid s,a)
\|\Phi_\Theta[s'](\gamma\cdot)-\Phi_{\Theta'}[s'](\gamma\cdot)\|_\Lambda\\
&\leq \gamma_\Lambda
\max_{s'\in\cS}\|\Phi_\Theta[s']-\Phi_{\Theta'}[s']\|_\Lambda,
\end{aligned}
$$
where we use $|\widehat\psi_{s,a}(\omega)|\leq1$ and the fact that $\widehat P(\cdot\mid s,a)$ is a probability distribution. Applying the triangle inequality in the maximum statewise spectral norm therefore yields
$$
\begin{aligned}
\triplenorm{(\hcJ-I)(\Phi_\Theta-\Phi_{\Theta'})}_{\Lambda,\blambda}&\geq\sqrt{\lambda_{\min}}
\max_{s\in\cS}\|\big((\hcJ-I)(\Phi_\Theta-\Phi_{\Theta'})\big)[s]\|_\Lambda\\
&\geq\sqrt{\lambda_{\min}}
\left(1-\gamma_\Lambda\right)
\max_{s\in\cS}\|\Phi_\Theta[s]-\Phi_{\Theta'}[s]\|_\Lambda\\
&\geq c_0\triplenorm{\Phi_\Theta-\Phi_{\Theta'}}_{\Lambda,\blambda},
\end{aligned}
$$
which proves \eqref{eq:estimated_residual_stability}. Combining it with the dictionary separation bound from Lemma \ref{apx_lemma:error_tTheta} also gives
\begin{equation}\label{eq:estimated_residual_dictionary}
\begin{aligned}
\triplenorm{(\hcJ-I)(\Phi_\Theta-\Phi_{\Theta'})}_{\Lambda,\blambda}
&\geq \sqrt{\lambda_{\min}}
\left(1-\gamma_\Lambda\right)\delta_\nu
\max_{s\in\cS}\|\btheta_s-\btheta_s'\|_1 \\
&= c_0\delta_\nu\sqrt{\|\blambda\|_1}
\max_{s\in\cS}\|\btheta_s-\btheta_s'\|_1.
\end{aligned}
\end{equation}

We now consider the feasible residual set
$\cC:=\big\{(\hcJ-I)\Phi_\Theta:\Theta\in\Delta_M^{|\cS|}\big\}
\subseteq\cH_{\Lambda,\blambda}$, regarded as a convex subset of the real Hilbert space used in Lemma \ref{apx_lemma:error_tTheta}. The preceding bound ensures that each element of $\cC$ uniquely identifies its mixture parameter. Hence the continuous and discretized objectives are well defined on $\cC$ by
$$
\begin{aligned}
L\big((\hcJ-I)\Phi_\Theta\big)
&:=\frac12\triplenorm{(\hcJ-I)\Phi_\Theta}_{\Lambda,\blambda}^2,\\
L'\big((\hcJ-I)\Phi_\Theta\big)
&:=\frac12\triplenorm{(\hcJ-I)\Phi_\Theta}_{\hLambda,\blambda}^2.
\end{aligned}
$$
Both are continuously differentiable on the affine hull of $\cC$, and their minimizers correspond to $\tTheta$ and $\hTheta$, respectively. As in Lemma \ref{apx_lemma:error_tTheta}, $L(u)=\frac12\triplenorm{u}_{\Lambda,\blambda}^2$ is $1$-strongly convex.

\medskip
\noindent\textbf{Step 2:}
We now bound the difference between the directional derivatives of the two objectives. Recall that their minimizers over $\cC$ correspond to $\tTheta$ and $\hTheta$, respectively. Let
$$
u:=(\hcJ-I)\Phi_{\hTheta},
\qquad
v:=(\hcJ-I)(\Phi_{\hTheta}-\Phi_{\tTheta}).
$$
To apply Lemma \ref{technical_lemma:minimizer_stability}(2), it suffices to bound
$\langle\nabla L(u)-\nabla L'(u),v\rangle$
by a constant multiple of $\Ltriplenorm{v}$. Since the mapping $\Theta\mapsto(\hcJ-I)\Phi_\Theta$ is affine, the directional derivative difference can be expressed as
\begin{equation}\label{eq:L_derivative_of_Theta}
\begin{aligned}
&\langle\nabla L(u)-\nabla L'(u),v\rangle\\
&=
\left.\frac{\td}{\td t}\right|_{t=0}
\big(L(u+tv)-L'(u+tv)\big)\\
&= \left.\frac{\td}{\td t}\right|_{t=0}
\big(L\big((\hcJ-I)\Phi_{\hTheta + t (\hTheta-\tTheta)}\big)-L'\big((\hcJ-I)\Phi_{\hTheta + t (\hTheta-\tTheta)}\big)\big) \\
&=
-\frac12 \Big\langle\nabla_\Theta g_K(\hTheta), \big(\hTheta-\tTheta\big)\Big\rangle_{\mathrm{F}},
\end{aligned}
\end{equation}
where $\langle\cdot, \cdot\rangle_{\mathrm{F}}$ denotes the Frobenius inner product, and 
$$
g_K(\Theta)
:=
\triplenorm{(\hcJ-I)\Phi_\Theta}_{\hLambda,\blambda}^2
-
\triplenorm{(\hcJ-I)\Phi_\Theta}_{\Lambda,\blambda}^2,
$$
with the gradient taken on the affine hull of the feasible parameter space. By similar simplex decomposition from the proof \textbf{Step 2} of Lemma \ref{apx_lemma:error_tTheta}, for any distinct $\Theta,\Theta'\in\Delta_M^{|\cS|}$, there exist $\Theta^\dagger,\Theta^{\ddagger}\in\Delta_M^{|\cS|}$ such that
$\Theta-\Theta'
=\alpha(\Theta^\dagger-\Theta^{\ddagger})$ where $\alpha:=\frac12\max_{s\in\cS}
\|\btheta_s-\btheta_s'\|_1$. Applying this decomposition to
$\Theta=\hTheta$ and $\Theta'=\tTheta$, we obtain
$\hTheta-\tTheta
=\alpha(\Theta^\dagger-\Theta^\ddagger)$ with $
\alpha:=\frac12\max_{s\in\cS}
\|\widehat{\btheta}_s-\widetilde{\btheta}_s\|_1.$ Thus
\begin{equation}\label{eq:Theta_rescale}
\Big\langle\nabla_\Theta g_K(\hTheta), \big(\hTheta-\tTheta\big)\Big\rangle_{\mathrm{F}} = \alpha \Big\langle\nabla_\Theta g_K(\hTheta), \big(\Theta^\dagger-\Theta^\ddagger\big)\Big\rangle_{\mathrm{F}}
\end{equation}

It remains to control the $\nabla_\Theta g_K(\Theta)$ term. By the definition of $\delta_{\hcJ, \hLambda}$, we already have 
\begin{equation}\label{eq:uniform_quadrature_error}
|g_K(\Theta)|
\leq \delta_{\hcJ, \hLambda},
\qquad
\forall \Theta\in\Delta_M^{|\cS|}.
\end{equation}
Moreover, since $g_K$ is a quadratic polynomial in $\Theta$, Lemma \ref{lem:quadratic_finite_difference} gives the following bound on its directional derivative.:
\begin{equation}\label{eq:derivative_Theta}
\left|
\Big\langle\nabla_\Theta g_K(\Theta),
\Theta^\dagger-\Theta^{\ddagger}\Big\rangle_{\mathrm F}
\right|
\leq 10 \delta_{\hcJ, \hLambda}.
\end{equation}
Combining \eqref{eq:L_derivative_of_Theta} with \eqref{eq:estimated_residual_dictionary}, \eqref{eq:Theta_rescale}, \eqref{eq:derivative_Theta} gives:
$$
\begin{aligned}
\langle\nabla L(u)-\nabla L'(u),v\rangle &\leq \frac{1}{2}\left|\Big\langle\nabla_\Theta g_K(\hTheta), \big(\hTheta-\tTheta\big)\Big\rangle_{\mathrm{F}}\right| \\
&\leq 5 \alpha \delta_{\hcJ, \hLambda} = \frac{5}{2}\delta_{\hcJ, \hLambda}
\max_{s\in\cS}\|\widehat{\btheta}_s-\widetilde{\btheta}_s\|_1\\
    &\leq
\frac{5\delta_{\hcJ, \hLambda}}
{2 c_0\delta_\nu \sqrt{\|\blambda\|_1}}
\triplenorm{(\hcJ-I)(\Phi_{\hTheta}-\Phi_{\tTheta})}_{\Lambda,\blambda} = \frac{5\delta_{\hcJ, \hLambda}}
{2 c_0\delta_\nu \sqrt{\|\blambda\|_1}} \Ltriplenorm{v}.
\end{aligned}
$$

\medskip
\noindent\textbf{Step 3:}
We now apply Lemma \ref{technical_lemma:minimizer_stability} to obtain the desired discretization error bounds. Since $L$ is $1$-strongly convex on $\cC$, the directional derivative bound from \textbf{Step 2} satisfies the condition of Lemma \ref{technical_lemma:minimizer_stability}(2). Combined with \eqref{eq:estimated_residual_stability} gives:
$$
\triplenorm{\Phi_{\hTheta}-\Phi_{\tTheta}}_{\Lambda,\blambda} \leq \frac{1}{c_0} \triplenorm{(\hcJ-I)(\Phi_{\hTheta}-\Phi_{\tTheta})}_{\Lambda,\blambda}\leq
\frac{5\delta_{\hcJ, \hLambda}}
{2c_0^2\delta_\nu\sqrt{\|\blambda\|_1}},
$$
which proves the linear bound. For the alternative square-root bound, we directly control the difference between the objective values. By \eqref{eq:uniform_quadrature_error}, for every $u\in\cC$,
$$
|L(u)-L'(u)|
\leq\frac12 \delta_{\hcJ, \hLambda}.
$$
Applying Lemma \ref{technical_lemma:minimizer_stability}(1), again with strong convexity modulus $1$, yields
$$
\triplenorm{\Phi_{\hTheta}-\Phi_{\tTheta}}_{\Lambda,\blambda} \leq \frac{1}{c_0}\triplenorm{(\hcJ-I)(\Phi_{\hTheta}-\Phi_{\tTheta})}_{\Lambda,\blambda}
\leq\frac{\sqrt{2\delta_{\hcJ, \hLambda}}}{c_0}.
$$

\end{proof}

The quantity $\delta_{\hcJ, \hLambda}$ measures the accuracy of a probing scheme in approximating the continuous spectral norm. As $\delta_{\hcJ, \hLambda}\to 0$, the first bound in Lemma \ref{apx_lemma:error_discretization} becomes sharper than the square-root alternative since it depends linearly on $\delta_{\hcJ, \hLambda}$. The linear bound also depends inversely on the dictionary separation constant $\delta_\nu$, indicating that better-separated reference distributions improve the stability of the estimator against spectral discretization errors.

% Insert after the concluding paragraph of Lemma C.7 and before
% \section{Technical Tools}.
% Diagram mapping: old Lemma 4 -> C.8; old Lemma 6 -> C.9;
%                  old Lemma 5 -> C.10.
% All references below use labels from main (58).tex.

Next we bound the remaining three pairwise errors. We first consider the offline estimation error relative to the true return distribution.

\begin{lemma}\label{apx_lemma:error_offline_total}
We have
$$
\triplenorm{\Phi_{\tTheta}-\Phi^\pi}_{\Lambda,\blambda}
\leq
\frac{C_{\mathrm{Bell}}+2\widehat C_{\mathrm{MDP}}}{1-\kappa}.
$$
\end{lemma}

\begin{proof}
The optimality of $\tTheta$ and
\eqref{eq:uniform_mdp_perturbation} give
$$
\triplenorm{(\hcJ-I)\Phi_{\tTheta}}_{\Lambda,\blambda}
\leq
\triplenorm{(\hcJ-I)\Phi_{\Theta^*}}_{\Lambda,\blambda}
\leq C_{\mathrm{Bell}}+\widehat C_{\mathrm{MDP}}.
$$
Another application of \eqref{eq:uniform_mdp_perturbation} yields
$$
\triplenorm{(\cJ-I)\Phi_{\tTheta}}_{\Lambda,\blambda}
\leq C_{\mathrm{Bell}}+2\widehat C_{\mathrm{MDP}}.
$$
Finally, applying \eqref{eq:residual_to_error} gives the proof.
\end{proof}

We next derive bounds for the remaining two pairwise errors.

\begin{lemma}\label{apx_lemma:error_combined}
We have
$$
\begin{aligned}
\triplenorm{\Phi_{\hTheta}-\Phi_{\Theta^*}}_{\Lambda,\blambda}
&\leq
\frac{\widehat C_{\mathrm{MDP}}}{1-\kappa}
\left(
3+\frac{C_{\mathrm{Bell}}}
{c_0\delta_\nu\sqrt{\|\blambda\|_1}}
\right)
+
\frac{5\delta_{\hcJ, \hLambda}}
{2(1-\kappa)c_0\delta_\nu \sqrt{\|\blambda\|_1}}.
\end{aligned}
$$
\end{lemma}

\begin{proof}

By the first-order optimality of $\tTheta$ and $\Theta^*$, we have
$$
\begin{aligned}
&\big\langle
(\hcJ-I)\Phi_{\tTheta},
(\hcJ-I)(\Phi_{\tTheta}-\Phi_{\Theta^*})
\big\rangle\leq0,\\
&\big\langle
(\cJ-I)\Phi_{\Theta^*},
(\cJ-I)(\Phi_{\tTheta}-\Phi_{\Theta^*})
\big\rangle\geq0.
\end{aligned}
$$
Thus, by \eqref{eq:uniform_mdp_perturbation} and \eqref{eq:estimated_residual_dictionary}
$$
\begin{aligned}
&\triplenorm{(\hcJ-I)(\Phi_{\tTheta}-\Phi_{\Theta^*})}_{\Lambda,\blambda}^2\\
&=
\big\langle
(\hcJ-I)\Phi_{\tTheta},
(\hcJ-I)(\Phi_{\tTheta}-\Phi_{\Theta^*})
\big\rangle-
\big\langle
(\hcJ-I)\Phi_{\Theta^*},
(\hcJ-I)(\Phi_{\tTheta}-\Phi_{\Theta^*})
\big\rangle\\
&\leq
-\big\langle
(\hcJ-I)\Phi_{\Theta^*},
(\hcJ-I)(\Phi_{\tTheta}-\Phi_{\Theta^*})
\big\rangle\\
&=
-\big\langle
(\hcJ-\cJ)\Phi_{\Theta^*},
(\hcJ-I)(\Phi_{\tTheta}-\Phi_{\Theta^*})
\big\rangle-
\big\langle
(\cJ-I)\Phi_{\Theta^*},
(\cJ-I)(\Phi_{\tTheta}-\Phi_{\Theta^*})
\big\rangle\\
&\quad-
\big\langle
(\cJ-I)\Phi_{\Theta^*},
(\hcJ-\cJ)(\Phi_{\tTheta}-\Phi_{\Theta^*})
\big\rangle\\
&\leq
-\big\langle
(\hcJ-\cJ)\Phi_{\Theta^*},
(\hcJ-I)(\Phi_{\tTheta}-\Phi_{\Theta^*})
\big\rangle -
\big\langle
(\cJ-I)\Phi_{\Theta^*},
(\hcJ-\cJ)(\Phi_{\tTheta}-\Phi_{\Theta^*})
\big\rangle\\
&\leq
\widehat C_{\mathrm{MDP}}
\triplenorm{(\hcJ-I)(\Phi_{\tTheta}-\Phi_{\Theta^*})}_{\Lambda,\blambda}+
C_{\mathrm{Bell}}
\triplenorm{(\hcJ-\cJ)
(\Phi_{\tTheta}-\Phi_{\Theta^*})}_{\Lambda,\blambda}\\
&\leq
\Bigg(\widehat C_{\mathrm{MDP}} +  \frac{C_{\mathrm{Bell}}\widehat C_{\mathrm{MDP}}}
{c_0\delta_\nu\sqrt{\|\blambda\|_1}} \Bigg)
\triplenorm{(\hcJ-I)(\Phi_{\tTheta}-\Phi_{\Theta^*})}_{\Lambda,\blambda}
\end{aligned}
$$
where the last follows from \eqref{eq:uniform_mdp_perturbation} and the definition of $C_{\mathrm{Bell}}$. Moreover, \textbf{Step 3} of the proof of
Lemma~\ref{apx_lemma:error_discretization} gives
\begin{equation}\label{eq:linear_discretization_residual}
\triplenorm{(\hcJ-I)
(\Phi_{\hTheta}-\Phi_{\tTheta})}_{\Lambda,\blambda}
\leq
\frac{5\delta_{\hcJ, \hLambda}}{2c_0\delta_\nu \sqrt{\|\blambda\|_1}}.
\end{equation}
Combining these bounds with \eqref{eq:uniform_mdp_perturbation} gives
$$
\begin{aligned}
&\triplenorm{(\cJ-I)
(\Phi_{\hTheta}-\Phi_{\Theta^*})}_{\Lambda,\blambda}\\
&\quad\leq
\triplenorm{(\hcJ-I)
(\Phi_{\hTheta}-\Phi_{\tTheta})}_{\Lambda,\blambda}
+\triplenorm{(\hcJ-I)(\Phi_{\tTheta}-\Phi_{\Theta^*})}_{\Lambda,\blambda}
+\triplenorm{(\hcJ-\cJ)
(\Phi_{\hTheta}-\Phi_{\Theta^*})}_{\Lambda,\blambda}\\
&\quad\leq
\frac{5\delta_{\hcJ, \hLambda}}{2c_0\delta_\nu\sqrt{\|\blambda\|_1}}
+
\widehat C_{\mathrm{MDP}}
\left(
3+\frac{C_{\mathrm{Bell}}}
{c_0\delta_\nu\sqrt{\|\blambda\|_1}}
\right).
\end{aligned}
$$
Finally, apply the contraction inequality
$(1-\kappa)
\triplenorm{\Phi_{\hTheta}-\Phi_{\Theta^*}}_{\Lambda,\blambda}
\leq
\triplenorm{(\cJ-I)
(\Phi_{\hTheta}-\Phi_{\Theta^*})}_{\Lambda,\blambda}$ gives the result.
\end{proof}

The bound is linear in both $\widehat C_{\mathrm{MDP}}$ and $\delta_{\hcJ, \hLambda}$
for a fixed approximation family and weighting scheme. Compared with adding the bounds in
Lemmas~\ref{apx_lemma:error_tTheta}
and~\ref{apx_lemma:error_discretization}, it removes the quadratic MDP
term and replaces the factor $c_0^{-2}$ in the linear discretization
term by $((1-\kappa)c_0)^{-1}$, at the cost of increasing the constant
part of the MDP-related coefficient. 
The alternative bound obtained by combining Lemmas~\ref{apx_lemma:error_tTheta} and~\ref{apx_lemma:error_discretization} through the triangle inequality remains available and may be tighter in some settings.

We finally bound the practical estimation error relative to $\Phi^\pi$.

\begin{lemma}\label{apx_lemma:error_practical_total}
We have
$$
\triplenorm{\Phi_{\hTheta}-\Phi^\pi}_{\Lambda,\blambda}
\leq
\frac{C_{\mathrm{Bell}}+2\widehat C_{\mathrm{MDP}}}{1-\kappa}
+
\frac{5\delta_{\hcJ, \hLambda}}
{2(1-\kappa)c_0\delta_\nu\sqrt{\|\blambda\|_1}}.
$$
Alternatively,
$$
\triplenorm{\Phi_{\hTheta}-\Phi^\pi}_{\Lambda,\blambda}\leq
\frac{1+\kappa^2}{1-\kappa^2}C_{\mathrm{proj}}
+
\frac{\widehat C_{\mathrm{MDP}}}{1-\kappa}
\left(
3+\frac{C_{\mathrm{Bell}}}
{c_0\delta_\nu \sqrt{\|\blambda\|_1}}
\right)+
\frac{5\delta_{\hcJ, \hLambda}}
{2(1-\kappa)c_0\delta_\nu\sqrt{\|\blambda\|_1}}.
$$
\end{lemma}

\begin{proof}
The residual comparison in the proof of
Lemma~\ref{apx_lemma:error_offline_total} and
\eqref{eq:linear_discretization_residual} imply
$$
\begin{aligned}
\triplenorm{(\hcJ-I)\Phi_{\hTheta}}_{\Lambda,\blambda}
&\leq
\triplenorm{(\hcJ-I)\Phi_{\tTheta}}_{\Lambda,\blambda}
+
\triplenorm{(\hcJ-I)
(\Phi_{\hTheta}-\Phi_{\tTheta})}_{\Lambda,\blambda}\\
&\leq C_{\mathrm{Bell}}+\widehat C_{\mathrm{MDP}}
+\frac{5\delta_{\hcJ, \hLambda}}{2c_0\delta_\nu\sqrt{\|\blambda\|_1}}.
\end{aligned}
$$
By \eqref{eq:uniform_mdp_perturbation},
$$
\triplenorm{(\cJ-I)\Phi_{\hTheta}}_{\Lambda,\blambda}
\leq
C_{\mathrm{Bell}}+2\widehat C_{\mathrm{MDP}}
+\frac{5\delta_{\hcJ, \hLambda}}{2c_0\delta_\nu\sqrt{\|\blambda\|_1}}.
$$
The residual-to-error inequality from
Lemma~\ref{apx_lemma:error_theta_star} proves the first bound.
The second follows directly from the triangle inequality and
Lemmas~\ref{apx_lemma:error_theta_star}
and~\ref{apx_lemma:error_combined}.
\end{proof}

\subsection{Proof of Proposition \ref{prop:statistical_bound_main_example}}\label{subapx:proof_for_statistical_bound}

% Replacement for the contents of Appendix C.3 (after its existing subsection heading).
% This file contains the three finite-sample auxiliary lemmas and their
% reference-family corollaries; the asymptotic proof is deliberately left for
% a subsequent step, as requested.

We first bound the three quantities $C_{\mathrm{Bell}}$, $\widehat C_{\mathrm{MDP}}$ and $\widehat{C}_{\mathrm{disc}}$ in Theorem~\ref{thm:mainthm_offline_estimation} under Setting \ref{setting:categorical_importance_sampling}.

\begin{lemma}\label{lemma:finite_bound_C_bell}
For any linearly independent reference family $\nu_1,\ldots,\nu_M\in\Delta([0,\rbound])$, we have
\begin{equation}\label{eq:C_bell_origin_bound}
C_{\mathrm{Bell}}\le(1+\kappa)\sqrt{\|\blambda\|_1}\,
\sup_{x\in[0,\rbound]}
\min_{\btheta\in\Delta_M}
\left\|
e^{\iu\omega x}-\sum_{m=1}^M\theta_m\phi_{\nu_m}(\omega)
\right\|_\Lambda.
\end{equation}
In particular, for the categorical family $\nu_m=\delta_{z_m}$ considered in Setting \ref{setting:categorical_importance_sampling},
\begin{equation}\label{eq:C_bell_w_H}
C_{\mathrm{Bell}}\le(1+\kappa)\sqrt{\|\blambda\|_1}\,
H_\Lambda(h_{\max}/2),
\end{equation}
where
$h_{\max}:=\max\left\{
2z_1,
2(\rbound-z_M),
\max_{1\le j\le M-1}(z_{j+1}-z_j)
\right\}$.
\end{lemma}

\begin{proof}
By Lemma \ref{apx_lemma:error_theta_star}, we have
$C_{\mathrm{Bell}}\le (1+\kappa)C_{\mathrm{proj}}$.
We first bound $C_{\mathrm{proj}}$ for a general reference family. For any $\mu\in\Delta([0,\rbound])$, since
$\left\{\sum_{m=1}^M\theta_m(\phi_{\nu_m}-1):\btheta\in\Delta_M\right\}$
is a compact convex subset of the weighted $L^2$ Hilbert space,
Jensen's inequality applied to the distance from this set gives
$$
\begin{aligned}
\min_{\btheta\in\Delta_M}
\left\|
\phi_\mu-\sum_{m=1}^M\theta_m\phi_{\nu_m}
\right\|_\Lambda&\le
\int_0^{\rbound}
\min_{\btheta\in\Delta_M}
\left\|
e^{\iu\omega x}-\sum_{m=1}^M\theta_m\phi_{\nu_m}
\right\|_\Lambda
\mu(\td x)\\
&\le
\sup_{x\in[0,\rbound]}
\min_{\btheta\in\Delta_M}
\left\|
e^{\iu\omega x}-\sum_{m=1}^M\theta_m\phi_{\nu_m}
\right\|_\Lambda.
\end{aligned}
$$
Applying this inequality to $\mu=\eta^\pi[s]$ for each
$s\in\cS$, and recalling the definition of $C_{\mathrm{proj}}$,
we obtain
$$
C_{\mathrm{proj}}
\le
\sqrt{\|\blambda\|_1}
\sup_{x\in[0,\rbound]}
\min_{\btheta\in\Delta_M}
\left\|
e^{\iu\omega x}-\sum_{m=1}^M\theta_m\phi_{\nu_m}
\right\|_\Lambda.
$$
Combining this with Lemma \ref{apx_lemma:error_theta_star}
proves the first bound.

Now consider the categorical family $\nu_m=\delta_{z_m}$.
By the definition of $h_{\max}$, for every
$x\in[0,\rbound]$, there exists some $m\in\{1,\ldots,M\}$
such that $|x-z_m|\le h_{\max}/2$.
Since $\phi_{\nu_m}(\omega)=e^{\iu\omega z_m}$ and
$|e^{\iu t}-1|\le\min\{|t|,2\}$, we have
\begin{equation}\label{eq:minimax_integration_bound}
\begin{aligned}
\min_{\btheta\in\Delta_M}
\left\|
e^{\iu\omega x}-\sum_{m=1}^M\theta_m\phi_{\nu_m}(\omega)
\right\|_\Lambda&\le
\left\|e^{\iu\omega x}-e^{\iu\omega z_m}\right\|_\Lambda\\
&\le
\left(
\int_0^\infty
\min\{|x-z_m|^2\omega^2,4\}
\Lambda(\omega)\,\td\omega
\right)^{1/2}\\
&\le H_\Lambda(h_{\max}/2).
\end{aligned}
\end{equation}
Substituting this into the first bound \eqref{eq:C_bell_origin_bound} gives the second bound \eqref{eq:C_bell_w_H}.
\end{proof}

\begin{remark}
For the Cram\'er weighting, we have
$\|\phi_\mu-\phi_{\mu'}\|_\Lambda^2
=\int_{\bbR}(F_\mu(t)-F_{\mu'}(t))^2\,\td t$.
This identity yields a sharper bound for \eqref{eq:minimax_integration_bound}:
$$
\min_{\btheta\in\Delta_M}
\left\|
e^{\iu\omega x}-\sum_{m=1}^M\theta_m\phi_{\nu_m}(\omega)
\right\|_\Lambda
\le
\left\|e^{\iu\omega x}-e^{\iu\omega z_m}\right\|_\Lambda=\sqrt{|x-z_m|}\le\sqrt{h_{\max}/2}.
$$
Consequently,
$C_{\mathrm{Bell}}
\le(1+\kappa)\sqrt{\|\blambda\|_1 h_{\max}/2}.$
\end{remark}

\begin{lemma}\label{lem:C3:mdp_concentration}
Under Setting~\ref{setting:categorical_importance_sampling},
for any linearly independent reference family and any $\delta\in(0,1)$, with probability at least $1-\delta$,
\begin{equation}\label{eq:HP_bound_CMDP}
\widehat C_{\mathrm{MDP}} \leq H_\Lambda(\rbound)
\Bigg(
\left(\frac{1}{\sqrt{2}}+
\frac{\sqrt{|\cS|}}{2}\right)
\sqrt{
\sum_{s\in\cS}\lambda_s
\left(
\sum_{a\in\cA}
\frac{\pi(a\mid s)}{\sqrt{N_{s,a}}}
\right)^2} + \sqrt{
\log\frac{1}{\delta}
\sum_{s\in\cS}\lambda_s
\sum_{a\in\cA}
\frac{\pi(a\mid s)^2}{N_{s,a}}}
\Bigg).
\end{equation}
\end{lemma}

\begin{proof}
We first bound $\mathbb E [\widehat C_{\mathrm{MDP}}]$. Recall that for any $r,r'\in[0,\rbound]$,
$\|e^{\iu\omega r}-e^{\iu\omega r'}\|_\Lambda
\le H_\Lambda(\rbound).$ Similarly, since each reference distribution is supported
on $[0,\rbound]$, Jensen's inequality gives
$$
\delta_\phi
=\max_{m,m'}
\|\phi_{\nu_m}
-\phi_{\nu_{m'}}\|_\Lambda
\le H_\Lambda(\rbound).
$$
For each $(s,a)$, let $R$ and $R'$ be independent draws
from $\cR(\cdot\mid s,a)$, then
$$
\mathbb E\|\widehat\psi_{s,a}-\psi_{s,a}\|_\Lambda^2=\frac{1}{N_{s,a}}
\int_0^\infty
\big(1-|\psi_{s,a}(\omega)|^2\big)
\Lambda(\omega)\,\td\omega= \frac{1}{2N_{s,a}}
\mathbb E\|e^{\iu\omega R}-e^{\iu\omega R'}\|_\Lambda^2\le\frac{H_\Lambda(\rbound)^2}{2N_{s,a}}.
$$
For the empirical transition probabilities, the
Cauchy--Schwarz inequality gives
$$
\begin{aligned}
\mathbb E
\|\widehat\cP(\cdot\mid s,a)
-\cP(\cdot\mid s,a)\|_1^2&\le
|\cS|\sum_{s'\in\cS}
\mathbb E\left[
\big(\widehat\cP(s'\mid s,a)
-\cP(s'\mid s,a)\big)^2
\right]\\
&=
\frac{|\cS|}{N_{s,a}}
\sum_{s'\in\cS}
\cP(s'\mid s,a)
\big(1-\cP(s'\mid s,a)\big)\le\frac{|\cS|}{N_{s,a}}.
\end{aligned}
$$
Combining these inequalities with the definition of
$\widehat C_{\mathrm{MDP}}$ in
Theorem~\ref{thm:mainthm_offline_estimation} gives
$$
\mathbb E[\widehat C_{\mathrm{MDP}}] \le
\sqrt{\mathbb E[\widehat C_{\mathrm{MDP}}^2]}\le
H_\Lambda(\rbound)
\left(\frac{1}{\sqrt{2}}+
\frac{\sqrt{|\cS|}}{2}\right)
\sqrt{\sum_{s\in\cS}\lambda_s
\left(
\sum_{a\in\cA}
\frac{\pi(a\mid s)}{\sqrt{N_{s,a}}}
\right)^2}.
$$

Next, we apply the bounded-differences inequality.
Replacing one reward observation at $(s,a)$ changes
$\widehat\psi_{s,a}$ in spectral norm by at most
$H_\Lambda(\rbound)/N_{s,a}$, and hence changes
$\widehat C_{\mathrm{MDP}}$ by at most
$$
\frac{\sqrt{\lambda_s}\pi(a\mid s)
H_\Lambda(\rbound)}{N_{s,a}}.
$$
Likewise, replacing one next-state observation changes
$\widehat\cP(\cdot\mid s,a)$ in $\ell_1$ norm by at most
$2/N_{s,a}$. Since $\delta_\phi\le H_\Lambda(\rbound)$,
the corresponding change in $\widehat C_{\mathrm{MDP}}$
is bounded by the same quantity. The sum of squared bounded-difference
constants is at most
$$
2H_\Lambda(\rbound)^2
\sum_{s\in\cS}\lambda_s
\sum_{a\in\cA}
\frac{\pi(a\mid s)^2}{N_{s,a}}.
$$
McDiarmid's inequality therefore implies that, with
probability at least $1-\delta$,
$$
\widehat C_{\mathrm{MDP}} \leq \mathbb E[\widehat C_{\mathrm{MDP}}]+
H_\Lambda(\rbound)
\sqrt{
\log\frac{1}{\delta}
\sum_{s\in\cS}\lambda_s
\sum_{a\in\cA}
\frac{\pi(a\mid s)^2}{N_{s,a}}
}.
$$
Substituting the preceding expectation bound completes
the proof.
\end{proof}
\begin{remark}
For the Cram\'er weighting, the high-probability bound in \eqref{eq:HP_bound_CMDP} can be slightly improved to
$$
\widehat C_{\mathrm{MDP}} \leq \frac{\sqrt{\rbound}}{2}
\Bigg(
\left(\sqrt{1-\gamma}+\sqrt{\gamma |\cS|}\right)
\sqrt{
\sum_{s\in\cS}\lambda_s
\left(
\sum_{a\in\cA}
\frac{\pi(a\mid s)}{\sqrt{N_{s,a}}}
\right)^2} + \sqrt{
2\log\frac{1}{\delta}
\sum_{s\in\cS}\lambda_s
\sum_{a\in\cA}
\frac{\pi(a\mid s)^2}{N_{s,a}}}
\Bigg).
$$
\end{remark}

Next, we derive a high-probability bound for the frequency
discretization error under the estimated Bellman operator.
Let $J_\nu:=|\cA|M^2$.

\begin{lemma}\label{lem:C3:frequency_concentration}
Under the importance-sampling scheme of
Setting~\ref{setting:categorical_importance_sampling},
for any linearly independent reference family and any $\delta\in(0,1)$,
conditional on the observations from the MDP process, with probability
at least $1-\delta$,
\begin{equation}\label{eq:C3:frequency_delta_bound}
\begin{aligned}
\widehat C_{\mathrm{disc}}
\le
\frac{
(1-\frac{1}{2J_\nu})
\|\blambda\|_1
\displaystyle\sup_{\omega>0}
\left\{
\frac{\Lambda(\omega)}{q_\Lambda(\omega)}
\min\{\rbound^2\omega^2,4\}
\right\}
}{
(1-\gamma_\Lambda)
\sqrt{\lambda_{\min}}\,\delta_\nu
}
\sqrt{
\frac{2}{K}
\log\frac{|\cS|J_\nu(J_\nu+1)}{\delta}
}.
\end{aligned}
\end{equation}
In particular, for the categorical family considered in
Setting~\ref{setting:categorical_importance_sampling},
define $\mathbf G_\nu\in\bbR^{(M-1)\times(M-1)}$ by
$$
(\mathbf G_\nu)_{j,k}
:=
\operatorname{Re}\int_0^\infty
\big(e^{\iu\omega z_j}-e^{\iu\omega z_{j+1}}\big)
\overline{
\big(e^{\iu\omega z_k}-e^{\iu\omega z_{k+1}}\big)
}
\Lambda(\omega)\,\td\omega.
$$
Then $\mathbf G_\nu$ is positive definite, and
\begin{equation}\label{eq:delta_nu_lower_bound}
   \delta_\nu
\ge
\frac{1}{
2\sqrt{(M-1)\|\mathbf G_\nu^{-1}\|_{\mathrm{op}}}
}. 
\end{equation}
\end{lemma}

\begin{proof}
Condition throughout on the observations from the MDP process.
For each $(s,a)$ with $\widehat\cP(s\mid s,a)<1$, define
$$
\overline{\btheta}_{s,a}
:=
\frac{
\sum_{s'\ne s}
\widehat\cP(s'\mid s,a)\btheta_{s'}
}{
1-\widehat\cP(s\mid s,a)
}
\in\Delta_M;
$$
otherwise, choose any
$\overline{\btheta}_{s,a}\in\Delta_M$.
Let
$\bvarphi(\omega):=
[\phi_{\nu_1}(\omega),\ldots,\phi_{\nu_M}(\omega)]^\top$
and let $\mathbf 1_M$ denote the $M$-dimensional
all-ones vector. Define
$\mathbf E_{s,a}(\omega)\in\bbC^{M\times M}$ by
$$
\begin{aligned}
\mathbf E_{s,a}(\omega)
:=
\widehat\psi_{s,a}(\omega)
\Big[
\widehat\cP(s\mid s,a)
\bvarphi(\gamma\omega)\mathbf 1_M^\top+
\big(1-\widehat\cP(s\mid s,a)\big)
\mathbf 1_M\bvarphi(\gamma\omega)^\top
\Big]
-\bvarphi(\omega)\mathbf 1_M^\top.
\end{aligned}
$$
Since
$$
\sum_{s'\in\cS}
\widehat\cP(s'\mid s,a)\btheta_{s'}
=
\widehat\cP(s\mid s,a)\btheta_s
+
\big(1-\widehat\cP(s\mid s,a)\big)
\overline{\btheta}_{s,a},
$$
direct expansion gives
$$
((\hcJ-I)\Phi_\Theta)[s](\omega)
=
\sum_{a\in\cA}\pi(a\mid s)
\btheta_s^\top
\mathbf E_{s,a}(\omega)
\overline{\btheta}_{s,a}.
$$
Stack $\operatorname{vec}(\mathbf E_{s,a}(\omega))$
across actions into a column vector
$\mathbf r_s(\omega)\in\bbC^{J_\nu}$, where
$\operatorname{vec}$ stacks matrix columns.
Stack the matching weights
$\pi(a\mid s)
(\overline{\btheta}_{s,a}\otimes\btheta_s)$
into $\mathbf w_s(\Theta)$.
Then
$((\hcJ-I)\Phi_\Theta)[s](\omega)
=
\mathbf w_s(\Theta)^\top\mathbf r_s(\omega).$ Define
$$
\widehat B_q
:=
\sup_{\omega>0}
\left\{\frac{\Lambda(\omega)}{q_\Lambda(\omega)}
\max_{s\in\cS,a\in\cA}
\|\mathbf E_{s,a}(\omega)\|_{\max}^2\right\},
$$
where $\|\cdot\|_{\max}$ denotes the maximum absolute
matrix entry.
Each entry of $\mathbf E_{s,a}$ is the difference
between characteristic functions of two distributions
supported on $[0,\rbound]$:
the first is the convolution of the estimated reward
distribution with a mixture of discounted reference
distributions, and the second is a reference distribution.
Therefore,
$$
\|\mathbf E_{s,a}(\omega)\|_{\max}
\le \min\{\rbound\omega,2\},
$$
and hence
$$
\widehat B_q
\le
\sup_{\omega>0}
\frac{\Lambda(\omega)}{q_\Lambda(\omega)}
\min\{\rbound^2\omega^2,4\}
<\infty.
$$
For each state, define the real symmetric
Gram integration-error matrix
$$
\mathbf Q_s
:=
\frac1K\sum_{k=1}^K
\frac{\Lambda(\omega_k)}{q_\Lambda(\omega_k)}
\operatorname{Re}
\big\{
\mathbf r_s(\omega_k)\mathbf r_s(\omega_k)^\herm
\big\}-
\int_0^\infty
\operatorname{Re}
\big\{
\mathbf r_s(\omega)\mathbf r_s(\omega)^\herm
\big\}
\Lambda(\omega)\,\td\omega,
$$
where $^\herm$ denotes conjugate transpose.
The corresponding importance-weighted integrands lie
in $[-\widehat B_q,\widehat B_q]$ off the diagonal
and in $[0,\widehat B_q]$ on the diagonal. Conditional on the MDP observations, the probing
frequencies are i.i.d.
Hoeffding's inequality bounds the probability of
$|(\mathbf Q_s)_{j\ell}|>\widehat B_q
\sqrt{
\frac2K
\log\frac{|\cS|J_\nu(J_\nu+1)}{\delta}
}$ for $j\ne\ell$ by $\frac{2\delta}{|\cS|J_\nu(J_\nu+1)}.$ A union bound over the
$|\cS|J_\nu(J_\nu+1)/2$ distinct entries therefore
makes all these bounds simultaneous with conditional
probability at least $1-\delta$.

On this event, for every feasible $\Theta$, the
nonnegative weights give
$$
\begin{aligned}
\left|
\mathbf w_s(\Theta)^\top
\mathbf Q_s\mathbf w_s(\Theta)
\right| & \le
\widehat B_q
\sqrt{
\frac2K
\log\frac{|\cS|J_\nu(J_\nu+1)}{\delta}
}\left(
1-\frac12\|\mathbf w_s(\Theta)\|_2^2
\right)\\
&\le
\widehat B_q
\sqrt{
\frac2K
\log\frac{|\cS|J_\nu(J_\nu+1)}{\delta}
}\left(1-\frac1{2J_\nu}\right),
\end{aligned}
$$
Consequently,
$$
\delta_{\hcJ, \hLambda}
=
\sup_{\Theta\in\Delta_M^{|\cS|}}
\left|
\sum_{s\in\cS}\lambda_s
\mathbf w_s(\Theta)^\top
\mathbf Q_s\mathbf w_s(\Theta)
\right|\le
\left(1-\frac1{2J_\nu}\right)
\|\blambda\|_1\widehat B_q
\sqrt{
\frac2K
\log\frac{|\cS|J_\nu(J_\nu+1)}{\delta}
}.
$$
Dividing by
$(1-\gamma_\Lambda)
\sqrt{\lambda_{\min}}\,\delta_\nu$,
as prescribed by the definition of
$\widehat C_{\mathrm{disc}}$ in
Theorem~\ref{thm:mainthm_offline_estimation},
and using the upper bound on $\widehat B_q$
proves \eqref{eq:C3:frequency_delta_bound}.

It remains to bound $\delta_\nu$.
We give the argument for a general reference family,
using its characteristic functions in $\mathbf G_\nu$.
For any $\mathbf v\in\bbR^M$ with $\sum_m v_m=0$,
let $c_j:=\sum_{m=1}^jv_m$ for $1\le j<M$,
write $\mathbf c=(c_1,\ldots,c_{M-1})^\top$,
and set $c_0=c_M=0$.
Then
$$
\sum_{m=1}^M v_m\phi_{\nu_m}
=
\sum_{j=1}^{M-1}
c_j(\phi_{\nu_j}-\phi_{\nu_{j+1}}),
$$
so that
$$
\left\|
\sum_{m=1}^M v_m\phi_{\nu_m}
\right\|_\Lambda^2
=
\mathbf c^\top\mathbf G_\nu\mathbf c.
$$
The entries of $\mathbf G_\nu$ are finite.
If this quadratic form is zero, the uniqueness of
Fourier transforms and the linear independence of
the reference distributions imply $\mathbf v=0$,
and hence $\mathbf c=0$.
Thus $\mathbf G_\nu$ is positive definite.

Finally,
$$
\|\mathbf v\|_1
=
\sum_{j=1}^M|c_j-c_{j-1}|
\le
2\sum_{j=1}^{M-1}|c_j|
\le
2\sqrt{M-1}\|\mathbf c\|_2,
$$
while positive definiteness gives
$$
\mathbf c^\top\mathbf G_\nu\mathbf c
\ge
\frac{\|\mathbf c\|_2^2}
{\|\mathbf G_\nu^{-1}\|_{\mathrm{op}}}.
$$
Combining these inequalities and taking the minimum
over $\sum_m v_m=0$ and $\|\mathbf v\|_1=1$
proves the stated lower bound on $\delta_\nu$.
\end{proof}

\begin{remark}
The lower bound in \eqref{eq:delta_nu_lower_bound} applies to any
linearly independent reference family, with
$e^{\iu\omega z_m}$ replaced by $\phi_{\nu_m}(\omega)$
in the definition of $\mathbf G_\nu$. Moreover, if we adopt the Cram\'er weighting in Setting \ref{setting:categorical_importance_sampling}, then
$$
\mathbf G_\nu
=
\operatorname{diag}
(z_2-z_1,\ldots,z_M-z_{M-1}).
$$
In this case, the operator-norm lower bound can be
sharpened to the exact expression
$$
\delta_\nu
=
\frac12
\left(
\sum_{j=1}^{M-1}
\frac1{z_{j+1}-z_j}
\right)^{-1/2}.
$$
\end{remark}

The following proposition provides a fully explicit version of
Proposition~\ref{prop:statistical_bound_main_example},
with all constants specified. The matrix $\mathbf G_\nu$
is defined as in Lemma~\ref{lem:C3:frequency_concentration}.

\begin{proposition}\label{prop:statistical_bound_main_example_full_version}
Under Setting~\ref{setting:categorical_importance_sampling}, for any $\delta\in(0,1)$, with probability at least $1-\delta$,
\begin{equation}\label{eq:statistical_bound_example_general}
\begin{aligned}
&(1-\kappa)\triplenorm{\Phi_{\hTheta}-\Phi^\pi}_{\Lambda,\blambda}\leq(1+\kappa)\sqrt{\|\blambda\|_1}\,H_\Lambda(h_{\max}/2)\\
&\quad +2H_\Lambda(\rbound)\Bigg[
\left(\frac1{\sqrt2}+\frac{\sqrt{|\cS|}}2\right)
\left\{\sum_{s\in\cS}\lambda_s
\left(\sum_{a\in\cA}\frac{\pi(a\mid s)}{\sqrt{N_{s,a}}}\right)^2\right\}^{1/2}+
\left\{\log\frac2\delta
\sum_{s\in\cS}\lambda_s\sum_{a\in\cA}
\frac{\pi(a\mid s)^2}{N_{s,a}}\right\}^{1/2}
\Bigg]\\
&\quad +\frac{5\|\blambda\|_1 \sup_{\omega>0}
\left\{\frac{\Lambda(\omega)}{q_\Lambda(\omega)}
\min\{\rbound^2\omega^2,4\}\right\}}
{(1-\gamma_\Lambda)\sqrt{\lambda_{\min}}}\sqrt{\frac{2M\|\mathbf G_\nu^{-1}\|_{\mathrm{op}}}{K}
\log\frac{2|\cS||\cA|M^2(|\cA|M^2+1)}\delta}.
\end{aligned}
\end{equation}
\end{proposition}

\begin{proof}[Proof of Proposition \ref{prop:statistical_bound_main_example_full_version}]
Apply Lemmas~\ref{lemma:finite_bound_C_bell},
\ref{lem:C3:mdp_concentration}, and
\ref{lem:C3:frequency_concentration},
with failure probabilities $\delta/2$ for the latter
two. The first bound is deterministic, while the second
and third hold simultaneously with probability at least
$1-\delta$ by the union bound and the conditional
concentration result. Substituting these bounds into
Theorem~\ref{thm:mainthm_offline_estimation},
together with the lower bound on $\delta_\nu$ in
\eqref{eq:delta_nu_lower_bound}, proves
\eqref{eq:statistical_bound_example_general}.
\end{proof}

\begin{corollary}\label{apx_cor:cramer_specification}
Under Setting~\ref{setting:categorical_importance_sampling}, if we take the Cram\'er weighting, then for any $\delta\in(0,1)$, with probability at least $1-\delta$, 
$$
\begin{aligned}
&(1-\kappa)\triplenorm{\Phi_{\hTheta}-\Phi^\pi}_{\Lambda,\blambda}
\le (1+\kappa)\sqrt{\frac{\|\blambda\|_1h_{\max}}2}\\
&\quad +\sqrt{\rbound}\Bigg[
\left(\sqrt{1-\gamma}+\sqrt{\gamma|\cS|}\right)
\left\{\sum_{s\in\cS}\lambda_s
\left(\sum_{a\in\cA}\frac{\pi(a\mid s)}{\sqrt{N_{s,a}}}\right)^2\right\}^{1/2}+
\left\{2\log\frac2\delta
\sum_{s\in\cS}\lambda_s\sum_{a\in\cA}
\frac{\pi(a\mid s)^2}{N_{s,a}}\right\}^{1/2}
\Bigg]\\
&\quad +\frac{5\|\blambda\|_1 \sup_{\omega>0}
\left\{\frac{\min\{\rbound^2\omega^2,4\}}
{\pi\omega^2q_\Lambda(\omega)}\right\}}
{(1-\sqrt\gamma)\sqrt{\lambda_{\min}}}
\sqrt{\frac2K
\left(\sum_{j=1}^{M-1}\frac{1}{z_{j+1}-z_j}\right)
\log\frac{2|\cS||\cA|M^2(|\cA|M^2+1)}\delta}.
\end{aligned}
$$
\end{corollary}

\subsection{Proofs for Section \ref{sec:online_via_TD}}\label{subapx:proofs_for_online_subsec}

\begin{proof}[Proof of Lemma~\ref{lemma:online_approximation_gap}]
Define the inner product associated with $\|\cdot\|_\Lambda$ as
$$
\langle f,g\rangle_\Lambda
:=\operatorname{Re}\int_0^\infty
f(\omega)\overline{g(\omega)}\Lambda(\omega)\,\td\omega.
$$
By Theorem~\ref{thm:finiteness_and_contraction},
the translated mixture family
$\{\phi_{\btheta}-\phi_{\nu_M}:\btheta\in\Delta_M\}$
is compact and convex. The Hilbert-space projection theorem therefore gives a unique
exact projection and
$$
\|\Pi_\nu^\Lambda\phi-\Pi_\nu^\Lambda\phi'\|_\Lambda
\leq\|\phi-\phi'\|_\Lambda,
\qquad \phi,\phi'\in\mathfrak C.
$$
Applying this inequality statewise gives
$$
\triplenorm{\Pi_\nu^\Lambda\cJ\Phi-
\Pi_\nu^\Lambda\cJ\Phi'}_{\Lambda,\blambda}
\leq\triplenorm{\cJ\Phi-\cJ\Phi'}_{\Lambda,\blambda}\leq\kappa\triplenorm{\Phi-\Phi'}_{\Lambda,\blambda}.
$$
The product mixture family is compact, hence complete, in this
metric, and $\Pi_\nu^\Lambda\cJ$ maps it into itself. The Banach fixed-point theorem gives a unique fixed point
$\Phi_{\Theta_{\mathrm{TD}}}$.
The linear independence of the reference distributions also makes
its mixture parameter $\Theta_{\mathrm{TD}}$ unique.

The variational characterization of projection gives, for every
$s\in\cS$ and $\btheta\in\Delta_M$,
$$
\left\langle
\Phi_{\Theta_{\mathrm{TD}}}[s]
-(\cJ\Phi_{\Theta_{\mathrm{TD}}})[s],
\phi_{\btheta}-\Phi_{\Theta_{\mathrm{TD}}}[s]
\right\rangle_\Lambda\geq0.
$$
For $\alpha\in(0,1]$, multiplying this inequality by $\alpha$
gives the projection condition for the target
$(1-\alpha)\Phi_{\Theta_{\mathrm{TD}}}[s]
+\alpha(\cJ\Phi_{\Theta_{\mathrm{TD}}})[s]$.
This proves \eqref{eq:a_fixed_point}.

Finally, for any $\Theta\in\Delta_M^{|\cS|}$, the projection
optimality condition above gives
\[
\begin{aligned}
&\|\Phi_{\Theta_{\mathrm{TD}}}[s]-\Phi^\pi[s]\|_\Lambda^2
-\|\Phi_\Theta[s]-\Phi^\pi[s]\|_\Lambda^2\\
&=2\langle
\Phi_{\Theta_{\mathrm{TD}}}[s]-\Phi^\pi[s],
\Phi_{\Theta_{\mathrm{TD}}}[s]-\Phi_\Theta[s]
\rangle_\Lambda
-\|\Phi_{\Theta_{\mathrm{TD}}}[s]-\Phi_\Theta[s]\|_\Lambda^2\\
&\leq 2\langle
(\cJ\Phi_{\Theta_{\mathrm{TD}}})[s]-\Phi^\pi[s],
\Phi_{\Theta_{\mathrm{TD}}}[s]-\Phi_\Theta[s]
\rangle_\Lambda
-\|\Phi_{\Theta_{\mathrm{TD}}}[s]-\Phi_\Theta[s]\|_\Lambda^2\\
&\leq
\|(\cJ\Phi_{\Theta_{\mathrm{TD}}})[s]-\Phi^\pi[s]\|_\Lambda^2,
\end{aligned}
\]
where the last inequality follows by completing the square.
Summing over states with weights $\lambda_s$, and using
$\cJ\Phi^\pi=\Phi^\pi$ and the contraction property, we obtain
\[
\begin{aligned}
&\triplenorm{\Phi_{\Theta_{\mathrm{TD}}}-\Phi^\pi}_{\Lambda,\blambda}^2\\
&\leq
\triplenorm{\Phi_\Theta-\Phi^\pi}_{\Lambda,\blambda}^2
+\triplenorm{\cJ\Phi_{\Theta_{\mathrm{TD}}}-\cJ\Phi^\pi}_{\Lambda,\blambda}^2\\
&\leq
\triplenorm{\Phi_\Theta-\Phi^\pi}_{\Lambda,\blambda}^2
+\kappa^2\triplenorm{\Phi_{\Theta_{\mathrm{TD}}}-\Phi^\pi}_{\Lambda,\blambda}^2.
\end{aligned}
\]
Rearranging and minimizing over $\Theta\in\Delta_M^{|\cS|}$
completes the proof.
\end{proof}

\begin{proof}[Proof of Lemma~\ref{lem:std:frequency_perturbation}]
We apply Lemma \ref{lem:general_perturbation} as the technical idea behind the proof. For any fixed state $s\in \cS$, consider only the subsequence of iterations at which $s_t=s$, indexed by $t_0,t_1,\ldots$. All other iterations leave the estimate at state $s$ unchanged and can be omitted. At each retained iteration $t_j$, define
the frozen targets
$$
Y_j:=e^{\iu(\cdot)r_{t_j}}
\Phi_{\tTheta^{(t_j)}}[s'_{t_j}](\gamma\cdot),\qquad
\widehat Y_j:=e^{\iu(\cdot)r_{t_j}}
\Phi_{\Theta^{(t_j)}}[s'_{t_j}](\gamma\cdot).
$$
The two statewise update mappings are
$$
f_j(x):=\Pi_\nu^\Lambda
\bigl((1-\alpha_{t_j})x+\alpha_{t_j}Y_j\bigr),\qquad f'_j(x)
:=\Pi_\nu^{\hLambda}
\bigl((1-\alpha_{t_j})x+\alpha_{t_j}\widehat Y_j\bigr).
$$
By nonexpansiveness of the continuous
projection, we already have
$$
\|f_j(x)-f_j(x')\|_\Lambda\leq(1-\alpha_{t_j})\|x-x'\|_\Lambda.
$$
And according to the requirements of Lemma \ref{lem:general_perturbation}, it remains to show that there is some constant $C$ such that
$$
\|f'_j(x)-f_j(x)\|
\leq \alpha_{t_j} C,
\qquad \forall x\in\mathfrak C_{\nu},
$$
where $\mathfrak{C}_{\nu} = \{\phi_{\btheta}:\btheta \in \Delta_M\}$ denotes the convex hull of the reference characteristic functions $\{\phi_{\nu_m}\}_{m=1}^M$. To verify the second condition of
Lemma~\ref{lem:general_perturbation},
we decompose
\begin{equation}\label{eq:discrepancy_first_term_second_term}
\begin{aligned}
\|f'_j(x)-f_j(x)\|_\Lambda
&\leq
\left\|
\Pi_\nu^{\hLambda}
\bigl((1-\alpha_{t_j})x+\alpha_{t_j}\widehat Y_j\bigr)
-
\Pi_\nu^\Lambda
\bigl((1-\alpha_{t_j})x+\alpha_{t_j}\widehat Y_j\bigr)
\right\|_\Lambda\\
&\quad+
\left\|
\Pi_\nu^\Lambda
\bigl((1-\alpha_{t_j})x+\alpha_{t_j}\widehat Y_j\bigr)
-
\Pi_\nu^\Lambda
\bigl((1-\alpha_{t_j})x+\alpha_{t_j}Y_j\bigr)
\right\|_\Lambda.
\end{aligned}
\end{equation}
We first control the projection discrepancy in the first
term of \eqref{eq:discrepancy_first_term_second_term}. Consider any
$x:=\phi_{\btheta_x}\in\mathfrak C_\nu$ and
$y:=e^{\iu(\cdot)r}\phi_{\btheta_y}(\gamma\cdot)$,
where $r\in[0,\rmax]$ and
$\btheta_x, \btheta_y\in\Delta_M$.
For $\alpha\in[0,1]$, let
$$
p:=\Pi_\nu^\Lambda \left((1-\alpha)x+\alpha y\right),\qquad
\widehat p=\Pi_\nu^{\hLambda}\left((1-\alpha)x+\alpha y\right),
$$
by the first-order optimality conditions:
\begin{equation}\label{eq:projection_optimality_first_order}
\langle p-\left((1-\alpha)x+\alpha y\right),\widehat p-p\rangle_\Lambda\geq0,
\qquad
\langle\widehat p-\left((1-\alpha)x+\alpha y\right),p-\widehat p
\rangle_{\hLambda}\geq0,
\end{equation}
where $
\langle f,g\rangle_\Lambda
:=\operatorname{Re}\int_0^\infty
f(\omega)\overline{g(\omega)}\Lambda(\omega)\,\td\omega
$ and $
\langle f,g\rangle_{\hLambda}
:=\sum_{k=1}^K h_k \operatorname{Re}
f(\omega_k)\overline{g(\omega_k)}.
$ Let $z:= \left((1-\alpha)x+\alpha y\right)$, conditions in \eqref{eq:projection_optimality_first_order} imply the following:
\begin{equation}\label{eq:complex_vector_decompose_p}
\begin{aligned}
\|\widehat p-p\|_\Lambda^2
& = \langle \widehat p-z,\widehat p-p
\rangle_{\Lambda} - \langle  p-z,\widehat p-p
\rangle_{\Lambda}\\
& \leq \langle \widehat p-z,\widehat p-p
\rangle_{\Lambda}\\
& \leq  \langle \widehat p-z,p-\widehat{p}
\rangle_{\hLambda}  - \langle \widehat p-z,p-\widehat{p}
\rangle_{\Lambda}\\
&= \langle \widehat p-x,p-\widehat{p}
\rangle_{\hLambda}  - \langle \widehat p-x,p-\widehat{p}
\rangle_{\Lambda} \\
&\quad + \alpha \Big(\langle x-y,p-\widehat{p}
\rangle_{\hLambda}  - \langle x-y,p-\widehat{p}
\rangle_{\Lambda}\Big)
\end{aligned}
\end{equation}
Define for any fixed $y=e^{\iu(\cdot)r}\phi_{\btheta_y}(\gamma\cdot)$ with $\btheta_y\in \Delta_M$,
$$
g_y(\btheta)
:=
\|\phi_{\btheta}-y\|_{\hLambda}^2
-\|\phi_{\btheta}-y\|_\Lambda^2.
$$
then $g_y$ is a quadratic function, and $|g_y(\btheta)|\leq\delta_{\hLambda,\infty}$ for any $\btheta\in \Delta_M$. Apply Lemma~\ref{lem:quadratic_finite_difference}
to $g_y$, and recall that any difference of two points in
$\Delta_M$ can be written as
$\btheta'-\btheta''
=
\frac{\|\btheta'-\btheta''\|_1}{2}
(\btheta^+-\btheta^-)$ for some $\btheta^+,\btheta^-\in\Delta_M$, we get:
$$
\begin{aligned}
Dg_y(\btheta)[\btheta'-\btheta''] &=2\Big(\langle
\phi_{\btheta}-y,
\phi_{\btheta'}-\phi_{\btheta''}
\rangle_{\hLambda} - \langle
\phi_{\btheta}-y,
\phi_{\btheta'}-\phi_{\btheta''}
\rangle_{\Lambda}\Big)\\
&= \frac{\|\btheta'-\btheta''\|_1}{2} Dg_y(\btheta)[\btheta^+ -\btheta^-]\\
&=\|\btheta'-\btheta''\|_1\Big(\langle
\phi_{\btheta}-y,
\phi_{\btheta^+}-\phi_{\btheta^-}
\rangle_{\hLambda} - \langle
\phi_{\btheta}-y,
\phi_{\btheta^+}-\phi_{\btheta^-}
\rangle_{\Lambda}\Big)\\
&\leq 5\|\btheta'-\btheta''\|_1 \delta_{\hLambda,\infty}\\
D^2g_y[\btheta_1-\btheta_2,
\btheta_3-\btheta_4] &= 2\Big(\langle
\phi_{\btheta_1}-\phi_{\btheta_2},
\phi_{\btheta_3}-\phi_{\btheta_4}
\rangle_{\hLambda} - \langle
\phi_{\btheta_1}-\phi_{\btheta_2},
\phi_{\btheta_3}-\phi_{\btheta_4}
\rangle_{\Lambda}\Big)\\
&= \frac{\|\btheta_1-\btheta_2\|_1\|\btheta_3-\btheta_4\|_1}{4}D^2g_y[\btheta_{1,2}^+-\btheta_{1,2}^-,
\btheta_{3,4}^+-\btheta_{3,4}^-]\\
&=\frac{\|\btheta_1-\btheta_2\|_1\|\btheta_3-\btheta_4\|_1}{2}\Big(\langle
\phi_{\btheta_{1,2}^+}-\phi_{\btheta_{1,2}^-},
\phi_{\btheta_{3,4}^+}-\phi_{\btheta_{3,4}^-}
\rangle_{\hLambda} \\
&\qquad\qquad\qquad\qquad\qquad\qquad - \langle
\phi_{\btheta_{1,2}^+}-\phi_{\btheta_{1,2}^-},
\phi_{\btheta_{3,4}^+}-\phi_{\btheta_{3,4}^-}
\rangle_{\Lambda}\Big)\\
&\leq 4 \|\btheta_1-\btheta_2\|_1\|\btheta_3-\btheta_4\|_1\delta_{\hLambda,\infty}
\end{aligned}
$$
Plugging these bounds into \eqref{eq:complex_vector_decompose_p} gives:
$$
\|\widehat p-p\|_\Lambda^2\leq
2\delta_{\hLambda,\infty}
\|\btheta_{\widehat p}-\btheta_x\|_1
\|\btheta_{\widehat p}-\btheta_p\|_1 +
\frac52\alpha\delta_{\hLambda,\infty}
\|\btheta_{\widehat p}-\btheta_p\|_1,
$$
where $\btheta_p$, $\btheta_{\widehat{p}}$ are the mixture coefficients corresponding to $p = \phi_{\btheta_p}$ and $\widehat{p} = \phi_{\btheta_{\widehat{p}}}$. Notice that the term $\|\btheta_{\widehat p}-\btheta_x\|_1$ can be bounded through
$$
\begin{aligned}
\|p-x\|_\Lambda
&=\|\Pi_\nu^\Lambda \left((1-\alpha)x+\alpha y\right)-\Pi_\nu^\Lambda x\|_\Lambda\\
&\leq \alpha\|y-x\|_\Lambda \leq\alpha H_\Lambda(\rbound),
\end{aligned}
$$
and
$$
\|\btheta_{\widehat p}-\btheta_p\|_1\leq
\frac{\|\widehat p-p\|_\Lambda}{\delta_\nu},\qquad
\|\btheta_{\widehat p}-\btheta_x\|_1\leq
\frac{\|\widehat p-p\|_\Lambda
+\alpha H_\Lambda(\rbound)}{\delta_\nu}.
$$
Substituting these inequalities gives
$$
\|\widehat p-p\|_\Lambda^2\leq
\frac{2\delta_{\hLambda,\infty}}{\delta_\nu^2}
\left(
\|\widehat p-p\|_\Lambda
+\alpha H_\Lambda(\rbound)
\right)
\|\widehat p-p\|_\Lambda+
\frac{5\alpha\delta_{\hLambda,\infty}}{2\delta_\nu}
\|\widehat p-p\|_\Lambda.
$$
Rearranging the bound gives:
$$
\|\widehat p-p\|_\Lambda
\leq\alpha\cdot
\frac{
\delta_{\hLambda,\infty}
\left(\frac52\delta_\nu+2H_\Lambda(\rbound)\right)
}{
\delta_\nu^2-2\delta_{\hLambda,\infty}
}.
$$
In particular, taking $y=\widehat Y_j$ and
$\alpha=\alpha_{t_j}$ bounds the first term
in \eqref{eq:discrepancy_first_term_second_term}.

For the second term in \eqref{eq:discrepancy_first_term_second_term}, nonexpansiveness of
$\Pi_\nu^\Lambda$ directly gives
$$
\begin{aligned}
\left\|
\Pi_\nu^\Lambda
\bigl((1-\alpha_{t_j})x+\alpha_{t_j}\widehat Y_j\bigr)
-
\Pi_\nu^\Lambda
\bigl((1-\alpha_{t_j})x+\alpha_{t_j}Y_j\bigr)
\right\|_\Lambda& \leq
\alpha_{t_j}\|\widehat Y_j-Y_j\|_\Lambda \\
&\leq \alpha_{t_j}
\gamma_\Lambda
\max_{u\in\cS}
\left\|
\Phi_{\Theta^{(t_j)}}[u]
-\Phi_{\tTheta^{(t_j)}}[u]
\right\|_\Lambda.
\end{aligned}
$$
The preceding bound still depends on $\max_{u\in\cS}
\left\|
\Phi_{\Theta^{(t_j)}}[u]
-\Phi_{\tTheta^{(t_j)}}[u]
\right\|_\Lambda.$ We close the argument by induction: suppose that 
$$
\max_{u\in\cS}
\left\|
\Phi_{\Theta^{(t)}}[u]
-\Phi_{\tTheta^{(t)}}[u]
\right\|_\Lambda \leq C
$$
for some $t \geq 0$ and
$C := \frac{
\delta_{\hLambda,\infty}
\left(\frac52\delta_\nu+2H_\Lambda(\rbound)\right)
}{(1-\gamma_\Lambda)(
\delta_\nu^2-2\delta_{\hLambda,\infty})
}.$ For the updated state $s=s_t$, let $t=t_j$ be
the corresponding retained iteration.
By the preceding decomposition \eqref{eq:discrepancy_first_term_second_term} and the corresponding bounds on each term, we have
$$
\begin{aligned}
\|f'_j(x)-f_j(x)\|_\Lambda
&\leq\alpha_t\left(\frac{
\delta_{\hLambda,\infty}
\left(\frac52\delta_\nu+2H_\Lambda(\rbound)\right)
}{
\delta_\nu^2-2\delta_{\hLambda,\infty}
}+\gamma_\Lambda C\right)=\alpha_t C,
\end{aligned}
$$
uniformly over $x\in\mathfrak C_\nu$.
Combining this with the contraction bound for $f_j$,
we obtain
$$
\begin{aligned}
\left\|
\Phi_{\Theta^{(t+1)}}[s]
-\Phi_{\tTheta^{(t+1)}}[s]
\right\|_\Lambda
&\leq
\alpha_t C
+(1-\alpha_t)
\left\|
\Phi_{\Theta^{(t)}}[s]
-\Phi_{\tTheta^{(t)}}[s]
\right\|_\Lambda\\
&\leq
\alpha_t C+(1-\alpha_t)C=C.
\end{aligned}
$$
All other states remain unchanged, so
$\max_{u\in\cS}
\left\|
\Phi_{\Theta^{(t+1)}}[u]
-\Phi_{\tTheta^{(t+1)}}[u]
\right\|_\Lambda \leq C$.
By induction, $\max_{u\in\cS}
\left\|
\Phi_{\Theta^{(t)}}[u]
-\Phi_{\tTheta^{(t)}}[u]
\right\|_\Lambda \leq C$ for every $t\geq0$,
which is precisely the perturbation-propagation
principle of Lemma~\ref{lem:general_perturbation}
applied to the statewise update subsequences.

Finally,
$$
\sup_{t\geq0}
\triplenorm{
\Phi_{\Theta^{(t)}}-\Phi_{\tTheta^{(t)}}
}_{\Lambda,\blambda}
\leq \sqrt{\|\blambda\|_1}\,C =
\frac{
\sqrt{\|\blambda\|_1}\delta_{\hLambda,\infty}
\left(\frac52\delta_\nu+2H_\Lambda(\rbound)\right)
}{
(1-\gamma_\Lambda)
(\delta_\nu^2-2\delta_{\hLambda,\infty})
}.
$$
\end{proof}

\begin{proof}[Proof of Lemma~\ref{lem:std:stochastic_iid}]
The proof follows the general framework of Lemma~\ref{lem:stochastic_lyapunov}. Here, we identify the corresponding constants and verify the required conditions. Let $\mathcal F_t$ contain the initialization and observations before
iteration $t$, and write $\E_t[\cdot]:=\E[\cdot\mid\mathcal F_t]$.
Define the Lyapunov function
$$
V_t:=\sum_{s\in\cS}\frac{\lambda_s}{\mu_s}
\big\|\Phi_{\tTheta^{(t)}}[s]-\Phi_{\Theta_{\mathrm{TD}}}[s]\big\|_\Lambda^2.
$$
By the definition of $\delta_\phi$ and the convexity of the reference
mixture family,
$$
V_0\leq\delta_\phi^2\sum_{s\in\cS}\frac{\lambda_s}{\mu_s},
\qquad
\mu_{\min}V_t\leq
\triplenorm{\Phi_{\tTheta^{(t)}}-\Phi_{\Theta_{\mathrm{TD}}}}_{\Lambda,\blambda}^2
\leq\mu_{\max}V_t.
$$
For any fixed $s\in\cS$, conditional on $s_t=s$, we have $Y_t:=e^{\iu(\cdot)r_t}
\Phi_{\tTheta^{(t)}}[s'_t](\gamma\cdot)$ and $\E_t[Y_t\mid s_t=s]
=(\cJ\Phi_{\tTheta^{(t)}})[s].$ Moreover, the relaxed fixed-point identity
\eqref{eq:a_fixed_point} gives $\Phi_{\Theta_{\mathrm{TD}}}[s]
=
\Pi_\nu^\Lambda\left(
(1-\alpha_t)\Phi_{\Theta_{\mathrm{TD}}}[s]
+\alpha_t(\cJ\Phi_{\Theta_{\mathrm{TD}}})[s]
\right).$ By the nonexpansiveness of
$\Pi_\nu^\Lambda$, whenever $s_t=s$,
$$
\big\|
\Phi_{\tTheta^{(t+1)}}[s]
-\Phi_{\Theta_{\mathrm{TD}}}[s]
\big\|_\Lambda^2\leq
\Big\|
(1-\alpha_t)
\big(\Phi_{\tTheta^{(t)}}-
\Phi_{\Theta_{\mathrm{TD}}}\big)[s]+
\alpha_t
\big(Y_t-
(\cJ\Phi_{\Theta_{\mathrm{TD}}})[s]\big)
\Big\|_\Lambda^2.
$$
Taking conditional expectations, the conditional bias--variance decomposition gives
\[
\begin{aligned}
&\E_t\Big[
\big\|\Phi_{\tTheta^{(t+1)}}[s]
-\Phi_{\Theta_{\mathrm{TD}}}[s]\big\|_\Lambda^2
\mid s_t=s
\Big]\\
&\quad\leq
\Big\|
(1-\alpha_t)
\big(\Phi_{\tTheta^{(t)}}-
\Phi_{\Theta_{\mathrm{TD}}}\big)[s]+
\alpha_t
\big(\cJ\Phi_{\tTheta^{(t)}}-
\cJ\Phi_{\Theta_{\mathrm{TD}}}\big)[s]
\Big\|_\Lambda^2\\
&\qquad+
\alpha_t^2
\E_t\Big[
\big\|Y_t-
(\cJ\Phi_{\tTheta^{(t)}})[s]\big\|_\Lambda^2
\mid s_t=s
\Big]\\
&\quad\leq
(1-\alpha_t)
\big\|\big(\Phi_{\tTheta^{(t)}}-
\Phi_{\Theta_{\mathrm{TD}}}\big)[s]\big\|_\Lambda^2+
\alpha_t
\big\|\big(\cJ\Phi_{\tTheta^{(t)}}-
\cJ\Phi_{\Theta_{\mathrm{TD}}}\big)[s]
\big\|_\Lambda^2
+\frac{\alpha_t^2}{2}
H_\Lambda(\rbound)^2.
\end{aligned}
\]
We next aggregate the statewise inequalities.
Since only the sampled state is updated and
$\Pr(s_t=s\mid\mathcal F_t)=\mu_s$,
the definition of $V_t$ yields
\[
\begin{aligned}
\E_t[V_{t+1}]
&\leq V_t
-\alpha_t\triplenorm{
\Phi_{\tTheta^{(t)}}-
\Phi_{\Theta_{\mathrm{TD}}}
}_{\Lambda,\blambda}^2+
\alpha_t\triplenorm{
\cJ\Phi_{\tTheta^{(t)}}-
\cJ\Phi_{\Theta_{\mathrm{TD}}}
}_{\Lambda,\blambda}^2
+\frac{\alpha_t^2}{2}
\|\blambda\|_1H_\Lambda(\rbound)^2\\
&\leq V_t
-\alpha_t(1-\kappa^2)
\triplenorm{
\Phi_{\tTheta^{(t)}}-
\Phi_{\Theta_{\mathrm{TD}}}
}_{\Lambda,\blambda}^2
+\frac{\alpha_t^2}{2}
\|\blambda\|_1H_\Lambda(\rbound)^2\\
&\leq
\bigl(1-\mu_{\min}(1-\kappa^2)\alpha_t\bigr)V_t
+\frac{\alpha_t^2}{2}
\|\blambda\|_1H_\Lambda(\rbound)^2.
\end{aligned}
\]
This verifies the first inequality in \eqref{eq:lyapunov_conditions} of
Lemma~\ref{lem:stochastic_lyapunov}.

Next, by the projection inequality, we have:
\begin{equation}\label{eq:pathwise_V_diff}
\begin{aligned}
V_{t+1}-V_t
&\leq 2\alpha_t\frac{\lambda_{s_t}}{\mu_{s_t}}
\Big\langle
(\Phi_{\tTheta^{(t)}}-\Phi_{\Theta_{\mathrm{TD}}})[s_t],
 e^{\iu(\cdot)r_t}\Phi_{\tTheta^{(t)}}[s'_t](\gamma\cdot)
 -\Phi_{\tTheta^{(t)}}[s_t]
\Big\rangle_\Lambda+\alpha_t^2H_\Lambda(\rbound)^2
\max_{s\in\cS}\frac{\lambda_s}{\mu_s}.
\end{aligned}
\end{equation}
The conditional expectation of the inner-product term is
\[
\begin{aligned}
&\E_t\Bigg[
\frac{\lambda_{s_t}}{\mu_{s_t}}
\Big\langle
(\Phi_{\tTheta^{(t)}}-
\Phi_{\Theta_{\mathrm{TD}}})[s_t],e^{\iu(\cdot)r_t}
\Phi_{\tTheta^{(t)}}[s'_t](\gamma\cdot)
-\Phi_{\tTheta^{(t)}}[s_t]
\Big\rangle_\Lambda
\Bigg]\\
&\quad=
\sum_{s\in\cS}\lambda_s
\Big\langle
(\Phi_{\tTheta^{(t)}}-
\Phi_{\Theta_{\mathrm{TD}}})[s],(\cJ\Phi_{\tTheta^{(t)}})[s]
-\Phi_{\tTheta^{(t)}}[s]
\Big\rangle_\Lambda.
\end{aligned}
\]
By the first-order optimality condition for the
projected fixed point, $\Big\langle
(\Phi_{\tTheta^{(t)}}-
\Phi_{\Theta_{\mathrm{TD}}})[s],
(\cJ\Phi_{\Theta_{\mathrm{TD}}})[s]
-\Phi_{\Theta_{\mathrm{TD}}}[s]
\Big\rangle_\Lambda\leq0.$ Consequently,
\[
\begin{aligned}
&\sum_{s\in\cS}\lambda_s
\Big\langle
(\Phi_{\tTheta^{(t)}}-
\Phi_{\Theta_{\mathrm{TD}}})[s],
(\cJ\Phi_{\tTheta^{(t)}}-
\Phi_{\tTheta^{(t)}})[s]
\Big\rangle_\Lambda\\
&\quad\leq
\sum_{s\in\cS}\lambda_s
\Big\langle
(\Phi_{\tTheta^{(t)}}-
\Phi_{\Theta_{\mathrm{TD}}})[s],
(\cJ\Phi_{\tTheta^{(t)}}-
\cJ\Phi_{\Theta_{\mathrm{TD}}})[s]
\Big\rangle_\Lambda-
\triplenorm{
\Phi_{\tTheta^{(t)}}-
\Phi_{\Theta_{\mathrm{TD}}}
}_{\Lambda,\blambda}^2\\
&\quad\leq
\triplenorm{
\Phi_{\tTheta^{(t)}}-
\Phi_{\Theta_{\mathrm{TD}}}
}_{\Lambda,\blambda}
\triplenorm{
\cJ\Phi_{\tTheta^{(t)}}-
\cJ\Phi_{\Theta_{\mathrm{TD}}}
}_{\Lambda,\blambda}-
\triplenorm{
\Phi_{\tTheta^{(t)}}-
\Phi_{\Theta_{\mathrm{TD}}}
}_{\Lambda,\blambda}^2\\
&\quad\leq
-(1-\kappa)
\triplenorm{
\Phi_{\tTheta^{(t)}}-
\Phi_{\Theta_{\mathrm{TD}}}
}_{\Lambda,\blambda}^2\leq
-\frac{\mu_{\min}(1-\kappa^2)}{2}V_t.
\end{aligned}
\]

We now bound the conditional range of the inner-product term. Conditional on $\mathcal F_t$,
the current estimates are fixed. For any
$r\in[0,R_{\max}]$ and $s'\in\cS$, the sampled
TD target $e^{\iu(\cdot)r}
\Phi_{\tTheta^{(t)}}[s'](\gamma\cdot)$ is the characteristic function of a distribution
supported on $[0,\rbound]$. Consequently,
\[
\big\|
e^{\iu(\cdot)r}
\Phi_{\tTheta^{(t)}}[s'](\gamma\cdot)
-
e^{\iu(\cdot)\bar r}
\Phi_{\tTheta^{(t)}}[\bar s'](\gamma\cdot)
\big\|_\Lambda\leq H_\Lambda(\rbound),
\]
for any two possible targets. The same bound
holds between a sampled target and
$\Phi_{\tTheta^{(t)}}[s]$. For two observations sampling the same
state $s$, with respective rewards $r,\bar r$
and next states $s',\bar s'$. The difference
between their inner-product values satisfies
\[
\begin{aligned}
&\Bigg|
\frac{\lambda_s}{\mu_s}
\Big\langle
(\Phi_{\tTheta^{(t)}}-
\Phi_{\Theta_{\mathrm{TD}}})[s],
e^{\iu(\cdot)r}
\Phi_{\tTheta^{(t)}}[s'](\gamma\cdot)
-\Phi_{\tTheta^{(t)}}[s]
\Big\rangle_\Lambda\\
&\qquad-
\frac{\lambda_s}{\mu_s}
\Big\langle
(\Phi_{\tTheta^{(t)}}-
\Phi_{\Theta_{\mathrm{TD}}})[s],
e^{\iu(\cdot)\bar r}
\Phi_{\tTheta^{(t)}}[\bar s'](\gamma\cdot)
-\Phi_{\tTheta^{(t)}}[s]
\Big\rangle_\Lambda
\Bigg|\\
&\quad=
\frac{\lambda_s}{\mu_s}
\Big|
\Big\langle
(\Phi_{\tTheta^{(t)}}-
\Phi_{\Theta_{\mathrm{TD}}})[s],
e^{\iu(\cdot)r}
\Phi_{\tTheta^{(t)}}[s'](\gamma\cdot)
-
e^{\iu(\cdot)\bar r}
\Phi_{\tTheta^{(t)}}[\bar s'](\gamma\cdot)
\Big\rangle_\Lambda
\Big|\\
&\quad\leq
\frac{\lambda_s}{\mu_s}
\big\|
(\Phi_{\tTheta^{(t)}}-
\Phi_{\Theta_{\mathrm{TD}}})[s]
\big\|_\Lambda
H_\Lambda(\rbound)\leq
H_\Lambda(\rbound)
\left(
\max_{v\in\cS}\frac{\lambda_v}{\mu_v}
\right)^{1/2}
\sqrt{V_t}.
\end{aligned}
\]
And for two observations sampling distinct
states $s\neq u$, with respective rewards
$r,\bar r$ and next states $s',u'$, the difference satisfies
\begin{equation}\label{eq:large_batch_interval_hoeffding}
\begin{aligned}
&\Bigg|
\frac{\lambda_s}{\mu_s}
\Big\langle
(\Phi_{\tTheta^{(t)}}-
\Phi_{\Theta_{\mathrm{TD}}})[s],
e^{\iu(\cdot)r}
\Phi_{\tTheta^{(t)}}[s'](\gamma\cdot)
-\Phi_{\tTheta^{(t)}}[s]
\Big\rangle_\Lambda\\
&\qquad-
\frac{\lambda_u}{\mu_u}
\Big\langle
(\Phi_{\tTheta^{(t)}}-
\Phi_{\Theta_{\mathrm{TD}}})[u],
e^{\iu(\cdot)\bar r}
\Phi_{\tTheta^{(t)}}[u'](\gamma\cdot)
-\Phi_{\tTheta^{(t)}}[u]
\Big\rangle_\Lambda
\Bigg|\\
&\quad\leq
\frac{\lambda_s}{\mu_s}
\big\|
(\Phi_{\tTheta^{(t)}}-
\Phi_{\Theta_{\mathrm{TD}}})[s]
\big\|_\Lambda
\big\|
e^{\iu(\cdot)r}
\Phi_{\tTheta^{(t)}}[s'](\gamma\cdot)
-\Phi_{\tTheta^{(t)}}[s]
\big\|_\Lambda\\
&\qquad+
\frac{\lambda_u}{\mu_u}
\big\|
(\Phi_{\tTheta^{(t)}}-
\Phi_{\Theta_{\mathrm{TD}}})[u]
\big\|_\Lambda
\big\|
e^{\iu(\cdot)\bar r}
\Phi_{\tTheta^{(t)}}[u'](\gamma\cdot)
-\Phi_{\tTheta^{(t)}}[u]
\big\|_\Lambda\\
&\quad\leq
H_\Lambda(\rbound)
\Bigg(
\frac{\lambda_s}{\mu_s}
\big\|
(\Phi_{\tTheta^{(t)}}-
\Phi_{\Theta_{\mathrm{TD}}})[s]
\big\|_\Lambda+
\frac{\lambda_u}{\mu_u}
\big\|
(\Phi_{\tTheta^{(t)}}-
\Phi_{\Theta_{\mathrm{TD}}})[u]
\big\|_\Lambda
\Bigg)\\
&\quad\leq
H_\Lambda(\rbound)
\left(
\frac{\lambda_s}{\mu_s}
+\frac{\lambda_u}{\mu_u}
\right)^{1/2}
\Bigg(
\frac{\lambda_s}{\mu_s}
\big\|
(\Phi_{\tTheta^{(t)}}-
\Phi_{\Theta_{\mathrm{TD}}})[s]
\big\|_\Lambda^2
+
\frac{\lambda_u}{\mu_u}
\big\|
(\Phi_{\tTheta^{(t)}}-
\Phi_{\Theta_{\mathrm{TD}}})[u]
\big\|_\Lambda^2
\Bigg)^{1/2}\\
&\quad\leq
\sqrt{2}H_\Lambda(\rbound)
\left(
\max_{v\in\cS}\frac{\lambda_v}{\mu_v}
\right)^{1/2}
\sqrt{V_t}.
\end{aligned}
\end{equation}
Combining both cases, conditional on
$\mathcal F_t$, the inner-product term takes
values in an interval of length at most
$\sqrt{2}H_\Lambda(\rbound)
\left(
\max_{s\in\cS}\frac{\lambda_s}{\mu_s}
\right)^{1/2}
\sqrt{V_t}.$ By the conditional Hoeffding lemma, for every
$\eta\geq0$,
\[
\begin{aligned}
&\log\E_t\exp\Bigg\{
2\eta\alpha_t\frac{\lambda_{s_t}}{\mu_{s_t}}
\Big\langle
(\Phi_{\tTheta^{(t)}}-
\Phi_{\Theta_{\mathrm{TD}}})[s_t],e^{\iu(\cdot)r_t}
\Phi_{\tTheta^{(t)}}[s'_t](\gamma\cdot)
-\Phi_{\tTheta^{(t)}}[s_t]
\Big\rangle_\Lambda
\Bigg\}\\
&\quad\leq
2\eta\alpha_t
\sum_{s\in\cS}\lambda_s
\Big\langle
(\Phi_{\tTheta^{(t)}}-
\Phi_{\Theta_{\mathrm{TD}}})[s],
(\cJ\Phi_{\tTheta^{(t)}}-
\Phi_{\tTheta^{(t)}})[s]
\Big\rangle_\Lambda+
\eta^2\alpha_t^2H_\Lambda(\rbound)^2
\max_{s\in\cS}\frac{\lambda_s}{\mu_s}\,V_t\\
&\quad\leq
-\eta\alpha_t\mu_{\min}(1-\kappa^2)V_t+
\eta^2\alpha_t^2H_\Lambda(\rbound)^2
\max_{s\in\cS}\frac{\lambda_s}{\mu_s}\,V_t.
\end{aligned}
\]
Finally, combining this bound with \eqref{eq:pathwise_V_diff} gives
\[
\begin{aligned}
&\log\E_t\left[
e^{\eta(V_{t+1}-V_t)}
\right]\\
&\quad\leq
\eta\alpha_t^2H_\Lambda(\rbound)^2
\max_{s\in\cS}\frac{\lambda_s}{\mu_s}\\
&\qquad+
\log\E_t\exp\Bigg\{
2\eta\alpha_t\frac{\lambda_{s_t}}{\mu_{s_t}}
\Big\langle
(\Phi_{\tTheta^{(t)}}-
\Phi_{\Theta_{\mathrm{TD}}})[s_t],
e^{\iu(\cdot)r_t}
\Phi_{\tTheta^{(t)}}[s'_t](\gamma\cdot)
-\Phi_{\tTheta^{(t)}}[s_t]
\Big\rangle_\Lambda
\Bigg\}\\
&\quad\leq
\eta\alpha_t\Bigg[
-\mu_{\min}(1-\kappa^2)V_t+
\alpha_tH_\Lambda(\rbound)^2
\max_{s\in\cS}\frac{\lambda_s}{\mu_s}
(1+\eta V_t)
\Bigg].
\end{aligned}
\]
This verifies the second inequality in \eqref{eq:lyapunov_conditions} of
Lemma~\ref{lem:stochastic_lyapunov}.
\end{proof}

\begin{proof}[Proof of Lemma \ref{lem:trajectory_mixing}]
For a finite irreducible and aperiodic Markov chain,
$(P^\pi)^j(s,\cdot)\to\bmu$ as $j\to\infty$
for every $s\in\cS$
\citep{levin2017markov}. Consequently, $d(j)\to0$ and $t_{\mathrm{mix}}<\infty$.
By the triangle inequality, for any $s,u\in\cS$,
\[
\big\|(P^\pi)^{t_{\mathrm{mix}}}(s,\cdot)
-(P^\pi)^{t_{\mathrm{mix}}}(u,\cdot)\big\|_{\mathrm{TV}}
\leq 2d(t_{\mathrm{mix}})\leq\frac12.
\]
The convexity of total variation, applied to the positive and negative
parts of $\rho-\rho'$, gives
\[
\big\|\rho(P^\pi)^{t_{\mathrm{mix}}}
-\rho'(P^\pi)^{t_{\mathrm{mix}}}\big\|_{\mathrm{TV}}
\leq\frac12\|\rho-\rho'\|_{\mathrm{TV}}
\]
for any probability distributions $\rho,\rho'$ on $\cS$.
Since $\bmu$ is stationary, applying this inequality $q$ times yields
\[
\big\|(P^\pi)^{q\,t_{\mathrm{mix}}+r}(s,\cdot)-\bmu\big\|_{\mathrm{TV}}
\leq 2^{-q}\big\|(P^\pi)^r(s,\cdot)-\bmu\big\|_{\mathrm{TV}}
\leq2^{-q}.
\]
Taking the maximum over $s\in\cS$ proves
\eqref{eq:trajectory_geometric_mixing}.
\end{proof}

\begin{proof}[Proof of Proposition \ref{prop:std:stochastic_trajectory}]
We reuse the filtration $\mathcal F_t$ and Lyapunov function $V_t$
from the proof of Lemma~\ref{lem:std:stochastic_iid}, now including the
current state $s_t$ in $\mathcal F_t$.
For an arbitrary block starting at iteration $t$, write
\[
\beta_t:=\sum_{j=0}^{\tau-1}\alpha_{t+j},
\qquad
\Delta_t:=\Phi_{\tTheta^{(t)}}-\Phi_{\Theta_{\mathrm{TD}}}.
\]
To analyze the cumulative TD drift
over a block of $\tau$ consecutive iterations, a difficulty is that
the estimates evolve within the block and depend on the preceding
observations. This prevents us from directly applying the mixing bound
to the conditional drift. To address this, introduce a
``frozen block'' average, in which all TD inner products are
evaluated at the estimate at the beginning of the block, while
the observations still follow the actual trajectory:
\[
\begin{aligned}
Z_t:=\frac{1}{\beta_t}\sum_{j=0}^{\tau-1}
\alpha_{t+j}\frac{\lambda_{s_{t+j}}}{\mu_{s_{t+j}}}
\Big\langle
\Delta_t[s_{t+j}],\
&e^{\iu(\cdot)r_{t+j}}
\Phi_{\tTheta^{(t)}}[s'_{t+j}](\gamma\cdot)
-\Phi_{\tTheta^{(t)}}[s_{t+j}]
\Big\rangle_\Lambda.
\end{aligned}
\]
Conditional on $\mathcal F_t$, the frozen estimate is fixed,
and the distribution of $s_{t+j}$ is given by
$(P^\pi)^j(s_t,\cdot)$. The remainder of the proof proceeds in three steps. First, we bound the discrepancy between the actual and frozen blockwise drifts. Second, we apply Lemma~\ref{lem:trajectory_mixing} to approximate the conditional expectation of $Z_t$ by its stationary counterpart. Finally, we establish the blockwise Lyapunov inequalities and apply Corollary \ref{cor:stochastic_lyapunov_nearly_harmonic} to obtain the convergence guarantees.

\medskip
\noindent\textbf{Step 1:}
By nonexpansiveness of the statewise projection, each TD update changes
its estimated characteristic function by at most
$\alpha_t H_\Lambda(\rbound)$. Consequently, for every
$0\leq j<\tau$,
\begin{equation}\label{eq:trajectory_freezing_movement}
\max_{s\in\cS}
\big\|\Phi_{\tTheta^{(t+j)}}[s]
-\Phi_{\tTheta^{(t)}}[s]\big\|_\Lambda
\leq H_\Lambda(\rbound)\sum_{i=0}^{j-1}\alpha_{t+i}.
\end{equation}
For any fixed transition $(s,r,s')$, replacing
$\Phi_{\tTheta^{(t+j)}}$ by $\Phi_{\tTheta^{(t)}}$ in the inner
product of \eqref{eq:pathwise_V_diff} changes its first argument
by at most the RHS of
\eqref{eq:trajectory_freezing_movement}, and its second argument
by at most $1+\gamma_\Lambda$ times that amount.
Since both the estimation error and the single-transition TD
discrepancy have spectral norms at most $H_\Lambda(\rbound)$, summing \eqref{eq:pathwise_V_diff} over the block and using
$2\sum_j\alpha_{t+j}\sum_{i<j}\alpha_{t+i}
=\beta_t^2-\sum_j\alpha_{t+j}^2$ gives
\begin{equation}\label{eq:trajectory_block_increment}
V_{t+\tau}-V_t
\leq 2\beta_t Z_t
+3H_\Lambda(\rbound)^2
\max_{s\in\cS}\frac{\lambda_s}{\mu_s}\,\beta_t^2.
\end{equation}

\medskip
\noindent \textbf{Step 2:} Taking the conditional expectation of each frozen TD target yields
\begin{equation}\label{eq:trajectory_frozen_mean}
\begin{aligned}
\E_t[Z_t]
=\sum_{s\in\cS}\lambda_s
\frac{\sum_{j=0}^{\tau-1}\alpha_{t+j}(P^\pi)^j(s_t,s)}
{\beta_t\mu_s}
\big\langle\Delta_t[s],
(\cJ\Phi_{\tTheta^{(t)}}-
\Phi_{\tTheta^{(t)}})[s]
\big\rangle_\Lambda.
\end{aligned}
\end{equation}
Since $b\geq 2\tau/[\mu_{\min}(1-\kappa^2)]\geq\tau$,
the harmonic learning rates satisfy
$\alpha_t/\alpha_{t+\tau-1}\leq2$ and hence
$\alpha_t/\beta_t\leq2/\tau$.
By Lemma~\ref{lem:trajectory_mixing},
\begin{equation}\label{eq:trajectory_weighted_mixing}
\max_{s\in\cS}
\left|
\frac{\sum_{j=0}^{\tau-1}\alpha_{t+j}(P^\pi)^j(s_t,s)}
{\beta_t\mu_s}-1
\right|\leq\frac{\alpha_t}{\beta_t\mu_{\min}}
\sum_{j=0}^{\tau-1}d(j)
\leq\frac{4t_{\mathrm{mix}}}{\tau\mu_{\min}}
\leq\frac{(1-\kappa)^2}{2(1+\kappa)}.
\end{equation}
Let $\varepsilon:=(1-\kappa)^2/[2(1+\kappa)]$.
Thus the state weights in \eqref{eq:trajectory_frozen_mean}
differ from their stationary counterparts by a multiplicative
factor between $1-\varepsilon$ and $1+\varepsilon$.
Moreover, the first-order optimality condition for the projected
fixed point gives
\[
\big\langle\Delta_t[s],
(\cJ\Phi_{\Theta_{\mathrm{TD}}}
-\Phi_{\Theta_{\mathrm{TD}}})[s]
\big\rangle_\Lambda\leq0,
\qquad s\in\cS.
\]
Applying this inequality statewise to
\eqref{eq:trajectory_frozen_mean}, followed by weighted
Cauchy--Schwarz and the $\kappa$-contraction, gives
\[
\begin{aligned}
\E_t[Z_t]
&\leq(1+\varepsilon)
\triplenorm{\Delta_t}_{\Lambda,\blambda}
\triplenorm{\cJ\Phi_{\tTheta^{(t)}}-
\cJ\Phi_{\Theta_{\mathrm{TD}}}}_{\Lambda,\blambda}
-(1-\varepsilon)
\triplenorm{\Delta_t}_{\Lambda,\blambda}^2\\
&\leq-\big[(1-\varepsilon)
-\kappa(1+\varepsilon)\big]
\triplenorm{\Delta_t}_{\Lambda,\blambda}^2\\
&=-\frac{1-\kappa^2}{2}
\triplenorm{\Delta_t}_{\Lambda,\blambda}^2
\leq-\frac{\mu_{\min}(1-\kappa^2)}{2}V_t.
\end{aligned}
\]
This establishes the negative drift of the frozen block average.

\medskip
\noindent \textbf{Step 3:}
Combining the negative drift above with
\eqref{eq:trajectory_block_increment} yields
\begin{equation}\label{eq:trajectory_block_mean_lyapunov}
\E_t[V_{t+\tau}]
\leq
\bigl(1-\mu_{\min}(1-\kappa^2)\beta_t\bigr)V_t
+3H_\Lambda(\rbound)^2
\max_{s\in\cS}\frac{\lambda_s}{\mu_s}\,\beta_t^2.
\end{equation}
To control the conditional exponential moment, we reuse the
conditional-range argument from \eqref{eq:large_batch_interval_hoeffding} in the proof of
Lemma~\ref{lem:std:stochastic_iid}, that given $\mathcal F_t$,
the frozen single-transition inner products lie in a common interval of length at most $\sqrt{2}\,H_\Lambda(\rbound)
\left(\max_{s\in\cS}\frac{\lambda_s}{\mu_s}\right)^{1/2}
\sqrt{V_t}.$ Because $Z_t$ is a convex combination of these inner products,
the same range bound holds for $Z_t$, regardless of the dependence
between observations within the block. Conditional Hoeffding's
lemma and the negative drift derived in the previous step therefore imply,
for every $\eta\geq0$,
\[
\begin{aligned}
\log\E_t[e^{2\eta\beta_tZ_t}]
&\leq2\eta\beta_t\E_t[Z_t]
+\eta^2\beta_t^2H_\Lambda(\rbound)^2
\max_{s\in\cS}\frac{\lambda_s}{\mu_s}\,V_t\\
&\leq-\eta\beta_t\mu_{\min}(1-\kappa^2)V_t
+\eta^2\beta_t^2H_\Lambda(\rbound)^2
\max_{s\in\cS}\frac{\lambda_s}{\mu_s}\,V_t.
\end{aligned}
\]
Together with \eqref{eq:trajectory_block_increment}, this yields
\begin{equation}\label{eq:trajectory_block_mgf_lyapunov}
\begin{aligned}
\log\E_t\big[e^{\eta(V_{t+\tau}-V_t)}\big]\leq\eta\beta_t\Bigg[
-\mu_{\min}(1-\kappa^2)V_t
+3H_\Lambda(\rbound)^2
\max_{s\in\cS}\frac{\lambda_s}{\mu_s}\,\beta_t
(1+\eta V_t)\Bigg].
\end{aligned}
\end{equation}
Equations \eqref{eq:trajectory_block_mean_lyapunov} and
\eqref{eq:trajectory_block_mgf_lyapunov} verify the two
Lyapunov conditions of Lemma~\ref{lem:stochastic_lyapunov} at
the block level, with step size $\beta_t$ and constants $a=\mu_{\min}(1-\kappa^2)$ and $\sigma^2=B^2=3H_\Lambda(\rbound)^2
\max_{s\in\cS}\frac{\lambda_s}{\mu_s}.$

It remains to verify the learning-rate condition of
Corollary~\ref{cor:stochastic_lyapunov_nearly_harmonic}.
For each $r\in\{0,\ldots,\tau-1\}$, consider the blocks starting
at $r+k\tau$, $k\geq0$. By monotonicity of $\alpha_t$,
\[
\frac{2}{a\{k+(b+r)/\tau+1\}}
\leq\beta_{r+k\tau}
\leq\frac{2}{a\{k+(b+r)/\tau\}},
\qquad
\frac{b+r}{\tau}\geq\frac2a.
\]
In particular, $0<\beta_{r+k\tau}\leq1$.
Thus the corollary applies to $\{V_{r+k\tau}\}_{k\geq0}$,
conditionally on $\mathcal F_r$.
For any fixed $T$, choose $r=T\bmod\tau$, so that
$k+(b+r)/\tau=(T+b)/\tau$.
Using $r<\tau$ and the uniform bound on $V_r$, the expectation
and high-probability bounds of the corollary give
\[
\E[V_T]\leq\frac1{T+b}
\max\Bigg\{
(b+\tau)\delta_\phi^2\sum_{s\in\cS}\frac{\lambda_s}{\mu_s},
\frac{24\tau H_\Lambda(\rbound)^2}
{\mu_{\min}^2(1-\kappa^2)^2}
\max_{s\in\cS}\frac{\lambda_s}{\mu_s}
\Bigg\},
\]
and, with probability at least $1-\delta$,
\[
V_T\leq\frac{1+\log(1/\delta)}{T+b}
\max\Bigg\{
(b+\tau)\delta_\phi^2\sum_{s\in\cS}\frac{\lambda_s}{\mu_s},
\frac{48\tau H_\Lambda(\rbound)^2}
{\mu_{\min}^2(1-\kappa^2)^2}
\max_{s\in\cS}\frac{\lambda_s}{\mu_s}
\Bigg\}.
\]
Combining with the inequality
$\triplenorm{\Delta_T}_{\Lambda,\blambda}^2\leq
\mu_{\max}V_T$ finishes the proof.
\end{proof}

\section{Technical Tools}\label{apx:technical_tool}

\begin{lemma}\label{technical_lemma:proj_vs_res}
Let $\mathcal H$ be a separable Hilbert space equipped with the norm $\|\cdot\|$, and let $\mathcal C\subseteq\mathcal H$ be a closed convex set. $A:\mathcal H\to\mathcal H$ is a bounded linear operator satisfying $\|A\|_{\mathrm{op}}<1$. Assume that
$\sigma_{\min}:=\inf_{\|\bv\|=1}\|(I-A)\bv\| > 0$ and $
\sigma_{\max}:=\sup_{\|\bv\|=1}\|(I-A)\bv\| < \infty$. Then for vectors $
\bv_{\mathrm{proj}}
:=\arg\min_{\bv\in\mathcal C}\|\bv\|^2$ and $\bv_{\mathrm{res}}
:=\arg\min_{\bv\in\mathcal C}\|\bv-A\bv\|^2$, we have
$$
\|\bv_{\mathrm{res}}\|
\leq
\frac{\sigma_{\max}^2+\sigma_{\min}^2}
{2\sigma_{\max}\sigma_{\min}}\|\bv_{\mathrm{proj}}\|
\leq
\frac{1+\|A\|_{\mathrm{op}}^2}
{1-\|A\|_{\mathrm{op}}^2}\|\bv_{\mathrm{proj}}\|.
$$
\end{lemma}

\begin{proof}
Write operator $T:=I-A$. Since $\|A\|_{\mathrm{op}}<1$,
$T$ is invertible with a bounded inverse.
By the projection theorem for Hilbert spaces,
$\bv_{\mathrm{proj}}$ is the unique point in
$\mathcal C$ closest to the origin, while
$T\bv_{\mathrm{res}}$ is the unique point in
$T\mathcal C$ closest to the origin. Consider the triangle with vertices
$0,\bv_{\mathrm{proj}},\bv_{\mathrm{res}}$
and its image under $T$. By the optimality of the two projections,
$$
\langle \bv_{\mathrm{proj}},
\bv_{\mathrm{res}}-\bv_{\mathrm{proj}}\rangle
\geq 0,
\qquad
\langle T\bv_{\mathrm{res}},
T(\bv_{\mathrm{proj}}-\bv_{\mathrm{res}})\rangle
\geq 0.
$$
Geometrically, the original triangle has an
angle of at least $90^\circ$ at
$\bv_{\mathrm{proj}}$, while the transformed
triangle has an angle of at least $90^\circ$
at $T\bv_{\mathrm{res}}$.
The second condition, together with the regularity of $T$ (i.e., the limited extent to which it can distort the geometry of the triangle), will yield the desired inequality. 

By the definitions of $\sigma_{\min}$ and
$\sigma_{\max}$, for every $\bv\in\mathcal H$,
$\sigma_{\min}^2\|\bv\|^2
\leq \|T\bv\|^2
\leq \sigma_{\max}^2\|\bv\|^2.$ Applying the polarization identity gives:
$$
\begin{aligned}
0
&\leq
\langle T\bv_{\mathrm{res}},
T(\bv_{\mathrm{proj}}-\bv_{\mathrm{res}})\rangle\\
&=
\frac{1}{4t}
\left(
\|T(\bv_{\mathrm{res}}+t(\bv_{\mathrm{proj}}-\bv_{\mathrm{res}}))\|^2
-
\|T(\bv_{\mathrm{res}}-t(\bv_{\mathrm{proj}}-\bv_{\mathrm{res}}))\|^2
\right)\\
&\leq
\frac{\sigma_{\max}^2}{4t}
\|\bv_{\mathrm{res}}+t(\bv_{\mathrm{proj}}-\bv_{\mathrm{res}})\|^2
-
\frac{\sigma_{\min}^2}{4t}
\|\bv_{\mathrm{res}}-t(\bv_{\mathrm{proj}}-\bv_{\mathrm{res}})\|^2\\
&=
\frac{\sigma_{\max}^2+\sigma_{\min}^2}{2}
\langle\bv_{\mathrm{res}},
\bv_{\mathrm{proj}}-\bv_{\mathrm{res}}\rangle +
\frac{\sigma_{\max}^2-\sigma_{\min}^2}{4t}
\left(
\|\bv_{\mathrm{res}}\|^2+
t^2\|\bv_{\mathrm{proj}}-\bv_{\mathrm{res}}\|^2
\right).
\end{aligned}
$$
Choosing
$t=\|\bv_{\mathrm{res}}\|/
\|\bv_{\mathrm{proj}}-\bv_{\mathrm{res}}\|$
yields
$$
\begin{aligned}
\langle\bv_{\mathrm{res}},
\bv_{\mathrm{proj}}-\bv_{\mathrm{res}}\rangle
\geq
-\frac{\sigma_{\max}^2-\sigma_{\min}^2}
{\sigma_{\max}^2+\sigma_{\min}^2}
\|\bv_{\mathrm{res}}\|
\|\bv_{\mathrm{proj}}-\bv_{\mathrm{res}}\|.
\end{aligned}
$$
Consequently,
$$
\begin{aligned}
\|\bv_{\mathrm{proj}}\|^2
&=
\|\bv_{\mathrm{res}}\|^2
+\|\bv_{\mathrm{proj}}-\bv_{\mathrm{res}}\|^2
+2\langle\bv_{\mathrm{res}},
\bv_{\mathrm{proj}}-\bv_{\mathrm{res}}\rangle\\
&\geq
\|\bv_{\mathrm{res}}\|^2
+\|\bv_{\mathrm{proj}}-\bv_{\mathrm{res}}\|^2-
2\frac{\sigma_{\max}^2-\sigma_{\min}^2}
{\sigma_{\max}^2+\sigma_{\min}^2}
\|\bv_{\mathrm{res}}\|
\|\bv_{\mathrm{proj}}-\bv_{\mathrm{res}}\|\\
&\geq
\left(
1-
\left(
\frac{\sigma_{\max}^2-\sigma_{\min}^2}
{\sigma_{\max}^2+\sigma_{\min}^2}
\right)^2
\right)\|\bv_{\mathrm{res}}\|^2\\
&=
\frac{4\sigma_{\max}^2\sigma_{\min}^2}
{(\sigma_{\max}^2+\sigma_{\min}^2)^2}
\|\bv_{\mathrm{res}}\|^2,
\end{aligned}
$$
rearranging which gives
$\|\bv_{\mathrm{res}}\|
\leq
\frac{\sigma_{\max}^2+\sigma_{\min}^2}
{2\sigma_{\max}\sigma_{\min}}
\|\bv_{\mathrm{proj}}\|.$

Finally, the triangle
inequality implies
$1-\|A\|_{\mathrm{op}}
\leq \sigma_{\min}
\leq \sigma_{\max}
\leq 1+\|A\|_{\mathrm{op}}.$ Thus
$$
\frac{\sigma_{\max}^2+\sigma_{\min}^2}
{2\sigma_{\max}\sigma_{\min}}=
\frac12\left(
\frac{\sigma_{\max}}{\sigma_{\min}}
+\frac{\sigma_{\min}}{\sigma_{\max}}
\right)\leq
\frac12\left(
\frac{1+\|A\|_{\mathrm{op}}}
{1-\|A\|_{\mathrm{op}}}
+
\frac{1-\|A\|_{\mathrm{op}}}
{1+\|A\|_{\mathrm{op}}}
\right)=
\frac{1+\|A\|_{\mathrm{op}}^2}
{1-\|A\|_{\mathrm{op}}^2}.
$$
\end{proof}

\begin{lemma}\label{technical_lemma:minimizer_stability}
Let $\cC$ be a convex subset of a real Hilbert space, and let
$L,\tL:\cC\to\bbR$ be continuously differentiable mappings. Suppose that $L$ is $\mu$-strongly convex for some $\mu>0$,
and that both objectives attain their minima over $\cC$, with
$\theta_1\in\argmin_{\theta\in\cC}L(\theta)$ and
$\theta_2\in\argmin_{\theta\in\cC}\tL(\theta)$.
\begin{itemize}
    \item[(1)] If
    $\max_{\theta\in \{\theta_1, \theta_2\}}\left\{\left|L(\theta)-\tL(\theta)\right|\right\}\leq\epsilon_0$, then:
    $$
    \|\theta_1-\theta_2\|
    \leq 2\sqrt{\frac{\epsilon_0}{\mu}}.
    $$

    \item[(2)] If
    $\langle
    \nabla L(\theta_2)-\nabla \tL(\theta_2),
    \theta_2-\theta_1
    \rangle
    \leq \epsilon_1\|\theta_2-\theta_1\|$, then:
    $$
    \|\theta_1-\theta_2\|
    \leq\frac{\epsilon_1}{\mu}.
    $$
\end{itemize}
In particular, the condition in (2) holds if
$\|\nabla L(\theta_2)-\nabla \tL(\theta_2)\|
\leq\epsilon_1$. When $\epsilon_0$ and $\epsilon_1$ vanish at the same rate, the bound in (2) yields a sharper convergence rate.
\end{lemma}

\begin{proof}
By strong convexity and the optimality of $\theta_1$,
$$
\frac{\mu}{2}\|\theta_2-\theta_1\|^2
\leq L(\theta_2)-L(\theta_1).
$$
For (1), the optimality of $\theta_2$ for $\tL$ gives
$$
L(\theta_2)-L(\theta_1)\leq L(\theta_2)-\tL(\theta_2)
+\tL(\theta_1)-L(\theta_1)\leq 2\epsilon_0,
$$
which proves the first bound. 

For (2), strong convexity and the first-order optimality
conditions yield
$$
\begin{aligned}
\mu\|\theta_2-\theta_1\|^2
&\leq
\langle\nabla L(\theta_2)-\nabla L(\theta_1),
\theta_2-\theta_1\rangle\\
&\leq
\langle\nabla L(\theta_2),
\theta_2-\theta_1\rangle\\
&\leq
\langle\nabla L(\theta_2)-\nabla \tL(\theta_2),
\theta_2-\theta_1\rangle\\
&\leq
\epsilon_1\|\theta_2-\theta_1\|.
\end{aligned}
$$
Dividing by $\|\theta_2-\theta_1\|$ then gives $\|\theta_1-\theta_2\|\leq\frac{\epsilon_1}{\mu}$.
\end{proof}

\begin{lemma}
\label{lem:general_perturbation}
Let $(\mathcal H,\|\cdot\|)$ be a normed space and
$\mathcal C\subseteq\mathcal H$.
Consider two sequences $\{x_t\}_{t\geq0}$ and
$\{x'_t\}_{t\geq0}$ in $\mathcal C$, updated according to
$$x_{t+1}=f_t(x_t),
\qquad
x'_{t+1}=f'_t(x'_t),
$$
where $f_t,f'_t:\mathcal C\to\mathcal C$. Suppose that there exist $\rho_t\in[0,1]$ and constant $C\geq0$
such that, for every $t\geq0$,
\[
\|f_t(x)-f_t(y)\|
\leq\rho_t\|x-y\|,
\qquad \|f'_t(x)-f_t(x)\|
\leq(1-\rho_t)C, \qquad \forall x,y\in\mathcal C.
\]
Then for every $t\geq0$,
\begin{equation}
\|x'_t-x_t\|
\leq \left(\prod_{j=0}^{t-1}\rho_j\right)\|x'_0-x_0\| + \left(1-\prod_{j=0}^{t-1}\rho_j\right) C.
\end{equation}
Consequently, $\sup_{t\geq0}\|x'_t-x_t\|\leq\max\{\|x'_0-x_0\|,C\}.$
\end{lemma}

\begin{proof}
By the triangle inequality,
$$
\begin{aligned}
\|x'_{t+1}-x_{t+1}\|
&=\|f'_t(x'_t)-f_t(x_t)\|\\
&\leq \|f'_t(x'_t)-f_t(x'_t)\|
+\|f_t(x'_t)-f_t(x_t)\|\\
&\leq (1-\rho_t)C+\rho_t\|x'_t-x_t\|.
\end{aligned}
$$
Rearranging gives
$$
\begin{aligned}
\|x'_{t+1}-x_{t+1}\|-C
&\leq \rho_t\bigl(\|x'_t-x_t\|-C\bigr)\\
&\leq \cdots\\
&\leq \Bigg(\prod_{j=0}^{t}\rho_j\Bigg)
\bigl(\|x'_0-x_0\|-C\bigr).
\end{aligned}
$$
Since $\rho_j\in[0,1]$ for every $j$, we conclude
$\|x'_t-x_t\|
\leq
\max\left\{\|x'_0-x_0\|,C\right\}$ of any $t>0$.
\end{proof}

\begin{definition}
Let $\mathcal C$ be a nonempty subset of a real vector space.
$\operatorname{aff}(\mathcal C)$ denotes the affine hull of $\mathcal C$, and $\operatorname{aff}(\mathcal C)-\operatorname{aff}(\mathcal C):=\{x-y:x,y\in \operatorname{aff}(\mathcal C)\}$ denotes the linear space associated with $\operatorname{aff}(\mathcal C)$. For a function $g:\operatorname{aff}(\mathcal C)\to\mathbb R$, a point $x\in \operatorname{aff}(\mathcal C)$,
and directions $h,k\in \operatorname{aff}(\mathcal C)-\operatorname{aff}(\mathcal C)$, define
\[
Dg(x)[h]
:=\left.\frac{\mathrm d}{\mathrm dt}
g(x+th)\right|_{t=0},\qquad D^2g(x)[h,k]
:=\left.\frac{\partial^2}{\partial s\,\partial t}
g(x+sh+tk)\right|_{s=t=0}.
\]
When $g$ is quadratic, $D^2g(x)[h,k]$ is independent of $x$,
and we simply write $D^2g[h,k]$.
\end{definition}

\begin{lemma}
\label{lem:quadratic_finite_difference}
Given a nonempty convex subset $\mathcal C$ of a real vector space, let $g:\operatorname{aff}(\mathcal C)\to\mathbb R$
be a quadratic function satisfying
$\sup_{x\in\mathcal C}|g(x)|\leq\delta$.
Then, for any $x,u,v,w,z\in\mathcal C$,
\[
|Dg(x)[u-v]|\leq 10\delta,\qquad
|D^2g[u-v,w-z]|\leq 16\delta.
\]
\end{lemma}

\begin{proof}
Since $g$ is quadratic, for any $x,y\in\mathcal C$,
\[
Dg(x)[y-x]
=4g\left(\frac{x+y}{2}\right)-3g(x)-g(y).
\]
Applying this identity with $y=u$ and $y=v$ and using
the linearity of $Dg(x)$ yields
\[
Dg(x)[u-v]
=4g\left(\frac{x+u}{2}\right)
-4g\left(\frac{x+v}{2}\right)-g(u)+g(v).
\]
By convexity of $\mathcal C$, all arguments of $g$
belong to $\mathcal C$. Hence
$|Dg(x)[u-v]|\leq 10\delta$.

Similarly, since $g$ is quadratic, we have
\[
D^2g[u-v,w-z]
=4g\left(\frac{u+w}{2}\right)
-4g\left(\frac{u+z}{2}\right)-4g\left(\frac{v+w}{2}\right)
+4g\left(\frac{v+z}{2}\right).
\]
By the same argument,
$|D^2g[u-v,w-z]|\leq 16\delta$.
\end{proof}

\begin{lemma}
\label{lem:stochastic_lyapunov}
Let $(\mathcal F_t)_{t\geq0}$ be a filtration and
$\{V_t\}_{t\geq0}$ be a nonnegative adapted process with deterministic $V_0<\infty$.
Write $\E_t[\cdot]:=\E[\cdot\mid\mathcal F_t]$. Suppose that there exists $a\in(0,1]$, $\sigma,B>0$,
deterministic learning rates $\alpha_t\in(0,1]$, such that
for every $t\geq0$,
\begin{equation}\label{eq:lyapunov_conditions}
\begin{aligned}
\E_t[V_{t+1}]
&\leq (1-a\alpha_t)V_t+\sigma^2\alpha_t^2,\\
\log\E_t\!\left[e^{\eta(V_{t+1}-V_t)}\right]
&\leq \eta\alpha_t
\left[-aV_t+B^2\alpha_t(1+\eta V_t)\right],
\qquad \forall \eta\geq0.
\end{aligned}
\end{equation}
Then $V_t\to0$ almost surely whenever
$\sum_t\alpha_t=\infty$ and $\sum_t\alpha_t^2<\infty$.
Specifically, for any $b\geq\frac{2}{a}$, take 
$\alpha_t=\frac{2}{a(t+b)}$, we have
\begin{equation}\label{eq:lyapunov_expected}
\E[V_T]\leq\frac{1}{T+b}
\max\left\{bV_0,\frac{4\sigma^2}{a^2}\right\}.
\end{equation}
Moreover, for every $\delta\in(0,1)$, with probability at least $1-\delta$,
\begin{equation}\label{eq:lyapunov_hp}
V_T\leq\frac{1+\log(1/\delta)}{T+b}
\max\left\{bV_0,\frac{8B^2}{a^2}\right\}.
\end{equation}
\end{lemma}

\begin{proof} The proof follows a standard stochastic Lyapunov recursion argument. By the Robbins--Siegmund theorem \citep{robbins1971convergence}, if
$\sum_t\alpha_t^2<\infty$, then $V_t$ converges
almost surely and $\sum_t\alpha_tV_t<\infty$
almost surely. Then the condition $\sum_t\alpha_t=\infty$ forces the limit of $V_t$ to be zero as $t\to\infty$.

In particular, for the specified learning rate $\alpha_t=\frac{2}{a(t+b)}$, taking expectations gives
$$
\E[V_{t+1}]
\leq\left(1-\frac{2}{t+b}\right)\E[V_t]
+\frac{4\sigma^2}{a^2(t+b)^2}.
$$
Starting from $V_0$ and using
$(t+b-1)/(t+b)^2\leq1/(t+b+1)$ directly yields \eqref{eq:lyapunov_expected}.

The second inequality in \eqref{eq:lyapunov_conditions}
implies the high-probability bound. For any $\eta\geq0$,
\begin{equation}\label{eq:lyapunov_exponential}
\E_t[e^{\eta V_{t+1}}]=e^{\eta V_t}\E_t[e^{\eta(V_{t+1}-V_t)}]\leq\exp\left\{
\eta B^2\alpha_t^2
+\eta\left(1-a\alpha_t+\eta B^2\alpha_t^2\right)V_t
\right\}.
\end{equation}
Set $C:=\max\{bV_0,8B^2/a^2\}>0$.
We show by induction that
$$
\E\exp\left\{\frac{(t+b)V_t}{C}\right\}\leq e,
\qquad t\geq0.
$$
The claim holds at $t=0$ because $bV_0\leq C$.
For the induction step, define $n:=t+b\geq2$ and choose
$\eta=(n+1)/C$ in \eqref{eq:lyapunov_exponential}.
Since $B^2/(Ca^2)\leq1/8$,
\begin{equation}\label{eq:lyapunov_induction}
\E_t\!\left[e^{(n+1)V_{t+1}/C}\right]
\leq
\exp\left\{\frac{n+1}{2n^2}\right\}
\exp\left\{
\frac{n+1}{n}\left(1-\frac{2}{n}+\frac{n+1}{2n^2}\right)
\frac{nV_t}{C}\right\}.
\end{equation}
For $n\geq2$, the coefficient of $nV_t/C$ lies in $[0,1]$, and
$$
\frac{n+1}{2n^2}
+\frac{n+1}{n}\left(1-\frac{2}{n}+\frac{n+1}{2n^2}\right)
=1-\frac{n-1}{2n^3}\leq1.
$$
By Jensen's inequality, \eqref{eq:lyapunov_induction}, and the induction
hypothesis that $\E\exp\left\{n V_t/C\right\}\leq e$, we have $\E\exp\{(n+1)V_{t+1}/C\}\leq e$, which completes the induction.
Finally, Markov's inequality yields
$$
\mathbb P\left\{V_T>
\frac{C\{1+\log(1/\delta)\}}{T+b}\right\}
\leq\delta,
$$
therefore \eqref{eq:lyapunov_hp} holds.
\end{proof}

\begin{corollary}[Extension of Lemma \ref{lem:stochastic_lyapunov}]\label{cor:stochastic_lyapunov_nearly_harmonic}
Under the conditions of Lemma~\ref{lem:stochastic_lyapunov},
suppose that for some $b\geq 2/a$, the learning rates satisfy $\frac{2}{a(t+b+1)}\leq\alpha_t\leq\frac{2}{a(t+b)}$, then $V_t\to0$ almost surely, and
\begin{equation}\label{eq:lyapunov_nearly_expected}
\E[V_T]\leq\frac{1}{T+b}
\max\left\{bV_0,\frac{8\sigma^2}{a^2}\right\}.
\end{equation}
Moreover, for every $\delta\in(0,1)$ and fixed $T\geq0$, with
probability at least $1-\delta$,
\begin{equation}\label{eq:lyapunov_nearly_hp}
V_T\leq\frac{1+\log(1/\delta)}{T+b}
\max\left\{bV_0,\frac{16B^2}{a^2}\right\}.
\end{equation}
\end{corollary}

\begin{proof}
Compared with Lemma~\ref{lem:stochastic_lyapunov}, the only relaxation in this corollary is that the learning rates need not follow an exact harmonic sequence, but instead satisfy the two-sided bounds. The proof follows the same argument with slightly enlarged constants. Define $n:=t+b\geq2$, if $\E[V_t]\leq \max\{bV_0,8\sigma^2/a^2\}/n$, then the first inequality in
\eqref{eq:lyapunov_conditions} gives
\[
\begin{aligned}
\E[V_{t+1}]
&\leq\left(1-\frac{2}{n+1}\right)\E[V_t]
+\frac{4\sigma^2}{a^2n^2}\\
&\leq\frac{n-1}{n+1}\frac{\max\{bV_0,8\sigma^2/a^2\}}{n}
+\frac{4\sigma^2}{a^2n^2}
\leq\frac{\max\{bV_0,8\sigma^2/a^2\}}{n+1},
\end{aligned}
\]
which proves \eqref{eq:lyapunov_nearly_expected} by induction.

For the high-probability bound, set
$C:=\max\{bV_0,16B^2/a^2\}$. Taking $\eta=(n+1)/C$ in
\eqref{eq:lyapunov_exponential} yields
\[
\E_t\!\left[e^{(n+1)V_{t+1}/C}\right]
\leq
\exp\left\{\frac{n+1}{4n^2}\right\}
\exp\left\{
\left(\frac{n-1}{n}+\frac{(n+1)^2}{4n^3}\right)
\frac{nV_t}{C}\right\}.
\]
For $n\geq2$, the coefficient of $nV_t/C$ lies in $[0,1]$, and
\[
\frac{n+1}{4n^2}+\frac{n-1}{n}+\frac{(n+1)^2}{4n^3}
=1-\frac{2n^2-3n-1}{4n^3}\leq1.
\]
The same Jensen induction as in Lemma~\ref{lem:stochastic_lyapunov}
therefore gives $\E\exp\{(t+b)V_t/C\}\leq e$ for every $t\geq0$.
Markov's inequality proves \eqref{eq:lyapunov_nearly_hp}.
\end{proof}

% References
\begin{comment}
\newpage
\bibliographystyleapp{agsm}
\bibliographyapp{main}
\end{comment}
\end{document}